%% file: main.tex
\documentclass[11pt,letterpaper]{article}
\usepackage{macros}

\title{The Sample Complexity of Multi-Class Omniprediction}
\author{
  Joey Rivkin\\
  {\normalsize Cornell University}\\
  {\normalsize\texttt{jbrivkin@cs.cornell.edu}}
  \and
  Princewill Okoroafor\\
  {\normalsize Harvard University}\\
  {\normalsize\texttt{princewill\_okoroafor@seas.harvard.edu}}
  \and
  Michael P. Kim\\
  {\normalsize Cornell University}\\
  {\normalsize\texttt{mpk@cs.cornell.edu}}
}
\date{}

\begin{document}
\maketitle

\begin{abstract}
\input{abstract}

\end{abstract}
\clearpage
\tableofcontents
\pagenumbering{gobble}

\clearpage
\pagenumbering{arabic}

\input{sections/01-introduction}

\clearpage

\input{sections/02-preliminaries}
\input{sections/03upper}
\input{sections/04-lower}

\clearpage
\appendix
\input{sections/smoothing-appendix}
\input{sections/coverappendix}
\input{sections/online-appendix}
\input{sections/population-appendix}
\input{sections/fat-appendix}
\input{sections/glm-appendix}
\input{sections/04blowerappendix}
\input{sections/06-lowercappendix}

\clearpage
\begingroup
\footnotesize
\printbibliography
\endgroup

\input{sections/09AI}
\end{document}

%% file: abstract.tex
An omnipredictor is a single prediction function that competes with the optimal hypothesis from a class $\cH$ for every loss $\ell$ within a broad collection of loss functions, e.g., all Lipschitz losses $\cL_\mathrm{Lip}$ or all proper losses $\cL_\mathrm{prop}$.
Recent works establish, in the binary prediction setting, omniprediction for broad loss classes (including $\cL_\mathrm{Lip}$ and $\cL_\mathrm{prop}$) can be achieved at essentially the same rate as minimizing a single loss function.
This work investigates the complexity of omniprediction in the multi-class prediction setting.
We show, in stark contrast to the binary case, for all $K \ge 3$, $K$-class omniprediction requires strictly more samples than loss minimization.
Specifically, we characterize the sample complexity of omniprediction with respect to $\cL_\mathrm{Lip}$, showing upper and lower bounds that are tight in $\eps$ up to logarithmic factors, with an $\eps$-dependence scaling exponentially in $K$:
$$
    n_K \sim
    \begin{cases}
        \tilde{\Theta}\left(\eps^{-5/2}\right) & K = 3\\
        \tilde{\Theta}\left(\eps^{-(K-1)}\right) & K \ge 4
    \end{cases}
$$
These bounds follow from a new online learning algorithm for multi-class omniprediction, improving the prior upper bound of $O
(\eps^{-(K+1)})$ \cite{hutianyang2026}, and new constructions of lower bounds for omniprediction, giving qualitative and quantitative improvements to prior constructions \cite{hu2025generalized}.
Our techniques are general and imply a number of other related results.
In particular, we show that multi-class omniprediction with respect to proper losses $\cL_\mathrm{prop}$ is statistically \emph{impossible}, no matter how many samples are provided, drawing a sharp line between binary and $K\ge 3$ classes.

%% file: sections/01-introduction.tex
\clearpage
\section{Introduction}
\label{sec:introduction}

Omniprediction \citep{gopalanetal2022} is a powerful framework for supervised learning.
Rather than optimizing a decision rule according to a single loss function, an omnipredictor is a predictor that encodes the optimal decision rule for a huge collection of loss functions.
\begin{definition}[Omnipredictor]
Fix a distribution $\cD$ on $\cX\times\cY$, a class of loss functions $\cL \subseteq \{\ell:\cA \times \cY \to [-1,1]\}$, and a
hypothesis class $\cH\subseteq \{h : \cX \to \cA\}$.
A predictor $p:\cX \to \Delta_{K}$ is an $(\cL,\cH,\eps)$-omnipredictor if for every $\ell \in \cL$,
\[
  \E\left[
    \ell(\mathrm{BR}_\ell \circ p(x),y)\right]
  \le \min_{h\in\cH}\E\left[\ell(h(x),y)\right]+\eps.
\]
\end{definition}
In other words, $\mathrm{BR}_\ell \circ p$ is a loss minimizer with respect to the hypothesis class $\cH$, for every loss in the class $\cL$.
Here, $\mathrm{BR}_\ell:\Delta_{K} \to \cA$ is the ``best-response'' function, which takes in an estimate of the probability on outcomes $q \in \Delta_{K}$, and outputs the action that minimizes the expected loss under $q$.
That is,
\[
    \mathrm{BR}_\ell(q) = \argmin_{a \in \cA} \E_{\tilde{y} \sim q}[\ell(a,\tilde{y})].
\]
In this way, omniprediction separates the tasks of learning to predict (i.e., estimating the probabilities of $y \vert x$) and making decisions (i.e., given a loss function and probability for $y \vert x$, choose an optimal action).
The appeal of omniprediction is apparent:  rather than learning separate predictors for many different loss functions, we can execute learning once---to learn an omnipredictor $p$---then post-process $p$ with $\mathrm{BR}_\ell$ to obtain an optimal predictor according to any desired loss $\ell \in \cL$.

After comprehending the definition of omniprediction, it is straightforward to see that omnipredictors exist, because the Bayes optimal predictor $p^*(x) = \Pr[y \mid x]$ satisfies the guarantee for every $\cL$ and $\cH$.
In particular, for every loss $\ell$, $\mathrm{BR}_\ell \circ p^*$ is the statistically optimal predictor of $y$ given $x$.
Thus, the salient question is not whether omniprediction is possible, but whether \emph{efficient} omniprediction is possible.
\emph{Can omnipredictors be identified in finite samples?}
\emph{If so, can we get our hands on an omnipredictor of bounded complexity (independent of the complexity of $p^*$)?}

Starting with the work of \citet{gopalanetal2022}, there has been a flurry of results establishing the efficiency of omniprediction, focused primarily on the binary prediction setting where $\cY = \{0,1\}$.
Much of the progress stems from a follow-up work of \citet{gopalanetal2023loss}, which reframed the goal of omniprediction through the lens of Outcome Indistinguishability \citep{dwork2021outcome}.
Outcome indistinguishability (OI) compares statistical tests in the ``real'' world $(x,y) \sim \cD$ and a ``modeled'' world $(x,\tilde{y}) \sim \cD(p)$ where outcomes $\tilde{y} \sim p(x)$ are resampled according to the predictor $p$.
The OI framing provides a general recipe for achieving omniprediction for any class of losses, through the following two types of indistinguishability tests.
\begin{alignat*}{3}
    \textbf{Hypothesis OI:}&\qquad &\E[\ell(h(x),y)] &\approx_{\eps} \E[\ell(h(x),\tilde{y})] &\forall \ell \in \cL, h \in \cH\\
    \textbf{Decision OI:}&\qquad &\E[\ell(\mathrm{BR}_\ell\circ p(x),y)] &\approx_{\eps} \E[\ell(\mathrm{BR}_\ell\circ p(x),\tilde{y})] \qquad&\forall \ell \in \cL
\end{alignat*}
A predictor $p:\cX \to \Delta_K$ that satisfies both OI conditions is an $(\cL,\cH,2\eps)$-omnipredictor, because
\begin{gather}
\label{eqn:LossOI2Omni}
\E[\ell(\mathrm{BR}_\ell \circ p(x),y)]
\approx_\eps\
\E[\ell(\mathrm{BR}_\ell \circ p(x),\tilde y)]
 \le\
\E[\ell(h(x),\tilde y)]
 \approx_\eps\
\E[\ell(h(x),y)]
\end{gather}
where the two approximate equalities hold by Decision OI and Hypothesis OI, respectively, and the inequality holds because $\mathrm{BR}_\ell \circ p$ is the Bayes optimal predictor \emph{in the modeled world} where outcomes are sampled according to $\tilde{y} \sim p(x)$.

Given the connections between OI and Multicalibration \citep{hebertjohnsonetal2018}, the OI framework immediately suggests an algorithm for learning omnipredictors for rich classes of loss functions.
In particular, \citet{gopalanetal2023loss} demonstrated how to implement Hypothesis OI as a Multiaccuracy condition \cite{kim2019multiaccuracy} and used $\ell_1$-calibration to implement Decision OI.
Subsequent works have investigated how to achieve these OI conditions more efficiently, particularly focused on eliminating the need for full $\ell_1$-calibration.
This line has culminated in a number of independent works \citep{garg2024oracle,okoroaforetal2025,pmlr-v291-dwork25a,hu2025omnipredicting} establishing that, in the binary setting, omniprediction is possible at essentially the same rate\footnote{In the introduction, we focus on the dependence on $\eps$, and drop terms related to the hypothesis class $\cH$.} $\widetilde{O}(1/\eps^2)$ as loss minimization for a single loss function.
In particular, this near-optimal rate is attainable even for omniprediction with respect to the essentially any learnable class of loss functions \cite{okoroaforetal2025},
including, e.g., the class $\cL_\mathrm{Lip}$ of bounded losses that are $1$-Lipschitz in the action, and the class $\cL_\mathrm{prop}$ of all bounded proper losses.

\paragraph{Proper Calibration.}
The omnipredictors of \citet{okoroaforetal2025} achieve near-optimal rates by improving over the use of $\ell_1$-calibration to implement Decision OI with respect to all loss functions $\cL_{\mathrm{All}}$.
They observed that, even though Decision OI is defined in terms of arbitrary losses, it suffices to focus on tests defined by proper\footnote{A loss function $\ell$ whose actions are predictions is \emph{proper} if $p \in \mathrm{BR}_\ell(p)$ for all $p \in [0,1]$, that is, if reporting the true label distribution minimizes expected loss. In the $K$-class setting, the same definition applies with $p\in\Delta_K$.} losses. 
Specifically, for any loss $\ell$, we can define a ``properized'' version $\ell^{\rm pr}(q,y) = \ell(\mathrm{BR}_\ell(q),y)$ for all $q \in [0,1]$ and $y \in \{0,1\}$.
This observation motivated their definition of \emph{proper calibration} (which they show is equivalent to Decision OI) in terms of tests defined by the discrete derivatives of proper losses.
That is, for any loss $\ell:\cA\times\{0,1\}\to[-1,1]$,
\begin{align*}
    \E[\ell(\mathrm{BR}_\ell\circ p(x),y)] - \E[\ell(\mathrm{BR}_\ell\circ p(x),\tilde{y})]
    &= \E[\ell^{\rm pr}(p(x),y)] - \E[\ell^{\rm pr}(p(x),\tilde{y})]\\
    &= \E[\Delta \ell^{\rm pr}(p(x)) \cdot (y-p(x))]
\end{align*}
where $\Delta \ell(p) := \ell(p,1) - \ell(p,0)$.
Leveraging known structure of proper losses (specifically, the V-shaped loss basis \citep{li2022optimization,kleinberg2023u}), \citet{okoroaforetal2025} developed a strategy for achieving Decision OI---certifying that $\E[\Delta \ell(p(x)) \cdot (y-p(x))]$ is small for all proper losses $\ell \in \cL_\mathrm{prop}$---along with Hypothesis OI, to obtain the near-optimal statistical rate $\widetilde{O}(1/\eps^2)$ for omniprediction.

With such a clear picture of omniprediction in the binary prediction setting, research in the area has turned towards the multi-class prediction setting, where $\cY = \{0,\ldots,K-1\}$ for $K \in \mathbb{N}$.
Recent work of \citet{hutianyang2026} demonstrated that, in principle, it is possible to generalize the algorithmic framework of \citet{okoroaforetal2025} to the multi-class setting.
In particular, they observe that the argument that the discrete derivatives of properized losses capture decision calibration carries through in the multi-class setting.
They give an omnipredictor construction for linear hypotheses for losses derived from Generalized Linear Models $\cL_\mathrm{GLM}$, at a statistical rate of $O(1/\eps^{K+1})$.

\paragraph{Our Question.}
Optimizing a multi-class predictor for a single loss function is achievable at rate $O(1/\eps^2)$.
In contrast, the best upper bound for multi-class omniprediction with respect to any rich loss class achieves rate scaling as $O(1/\eps^{K+1})$.
In this work, we further investigate the complexity of multi-class omniprediction, aiming to pin down the right statistical rate as a function of $1/\eps$ and $K$.

\subsection{Main Results}

We obtain novel upper and lower bounds for the statistical rates of omniprediction in the multi-class setting.
In particular, we show that---in stark contrast to the binary prediction setting---\emph{multi-class omniprediction cannot generically be achieved at the rate of optimizing a single loss function}.

\paragraph{Lipschitz Omnipredictors.}
Our primary result is a bound, tight in $\eps$ up to logarithmic factors, on the statistical complexity of Omniprediction with respect to all Lipschitz loss functions.
    
\begin{theorem}[Sample Complexity of Lipschitz Omniprediction, Informal]
\label{thm:main-informal}
    Fix the class $\cL_\mathrm{Lip}$
    of bounded loss functions $\ell:\Delta_K\times\cY\to[-1,1]$ that are $1$-Lipschitz in the action with respect to the Euclidean norm.
    For all $K \ge 2$, there is an algorithm for $K$-class prediction that for any hypothesis class $\cH$
    and $\eps > 0$,
    learns an $(\cL_\mathrm{Lip},\cH,\eps)$-omnipredictor using sample complexity
    $$
    n_K \le \tilde{O}\left(\frac{C_K}{\eps^{\max\{K-1,(K+2)/2\}}} + \frac{d_{\cH}}{\eps^2}\right)
    $$
    where $C_K > 0$ is a constant depending only on $K$ and $d_{\cH}$ is the fat-shattering dimension of $\cH$ at scale $\eps/C_K$.
    Further, there exists a hypothesis class $\cH$, such that for sufficiently small $\eps > 0$, any algorithm that learns a $(\cL_\mathrm{Lip},\cH,\eps)$-omnipredictor requires nearly matching sample complexity
    $$
    n_K \ge \Omega\left(\frac{c_K}{\eps^{\max\{K-1,(K+2)/2\}}}\right)
    $$
    where $c_K > 0$ is a constant depending only on $K$.
\end{theorem}
Note that the fat-shattering dimension $d_\cH$ (at scale $\eps/C_K$) of a multi-class hypothesis class $\cH$ is at most its pseudo-dimension and at most $\log|\cH|$ for finite $\cH$.
The sample complexity of our algorithm depends explicitly on $d_\cH/\eps^2$, in particular, to enforce Hypothesis OI.
The lower bound already holds when the benchmark class consists of the single identity hypothesis. Thus, supporting all bounded Lipschitz losses can require learning substantial information about the conditional label distribution even when the benchmark decision rule is known in advance.
The hypothesis-dependent term is also necessary in the worst case, already for classes of binary classifiers, that is, hypotheses with values in $\{e_0,e_1\}$ (Section~\ref{sec:fat-shattering}).
As such, neither term of our upper bound can be improved beyond logarithmic factors.

In all, we characterize the sample complexity of omniprediction for Lipschitz losses, for all discrete outcome sizes:
for binary ($K = 2$), we recover the $\sim 1/\eps^2$ dependence on $\eps$, for $K \ge 4$, we establish a tight rate of $\sim 1/\eps^{K-1}$, and curiously, for $K = 3$, the rate goes as $\sim 1/\eps^{5/2}$.

\paragraph{Impossibility of Proper Omnipredictors.}
Our second main result establishes that our focus on omniprediction for Lipschitz losses is essential.
Specifically, we show that learning omnipredictors for the class of (possibly non-Lipschitz) proper losses $\cL_\mathrm{prop}$ is simply impossible.

\begin{theorem}[No finite sample complexity for Proper Omniprediction, Informal]
\label{thm:unlearnableinformal}
For every $K\ge 3$, there exists a hypothesis class $\cH$ such that,
for every learner with a finite sample budget, there is a distribution
$\cD$ on which the learner's output has expected
$(\cL_\mathrm{prop},\cH)$-omniprediction error at least $1/4$.
\end{theorem}

This impossibility is especially surprising given that, in the binary prediction setting, omniprediction for all proper losses can be achieved at essentially the same rate as minimizing a single loss function \cite{okoroaforetal2025}.
In this sense, our construction crucially leverages the $K \ge 3$ label space.

\paragraph{Our contributions.}
Our main results follow from the development of new algorithmic tools for multi-class omniprediction, as well as a new family of lower bound constructions.
On the algorithmic side, we build on the frameworks of \citet{gopalanetal2023loss} and \citet{okoroaforetal2025}, where we leverage two parallel online learners to bound the Decision OI and Hypothesis OI regret simultaneously.
The resulting upper bound is generic (e.g., does not require the loss class to be Lipschitz), and scales with the complexity of each learner.
Our key innovation is a novel randomized prediction strategy that allows us to achieve Decision OI for all losses surprisingly efficiently.
Under the hood, we use calibration weights derived from the geometry of  proper losses in high dimensions, paired with a chaining argument to achieve the $\tilde{O}(1/\eps^{K-1})$ upper bound.

On the lower bound side, we develop a set of tools for showing how, given a sufficiently expressive loss class, omniprediction (or, relatedly, Decision plus Hypothesis OI) requires memorizing a large number of data points, even with a very limited hypothesis class.
Note that Decision OI on its own can be achieved efficiently by simply predicting the marginal distribution on labels.
Our constructions show, however, that a very simple Hypothesis OI condition is enough to eliminate the trivial strategy reporting a fixed prediction for all $x \in \cX$.
Intuitively, our constructions exploit the enormity of ``simple'' loss classes in high-dimensions:  to give a guarantee for all losses in the class requires memorizing one of many different label patterns (each corresponding to a loss).
Our results are similar in spirit to a lower bound of \citet{hu2025generalized}, though we use different techniques and arrive at quantitatively improved bounds.

\paragraph{Organization of Manuscript.}
Next, in Section~\ref{sec:technical-overview}, we give a technical overview of our contributions.
This overview contains more detailed statements of our results and provides intuitive overviews of our techniques and proofs.
The overview can be read independently of the remainder of the manuscript.
It is written for a reader who already has some familiarity with the Loss OI framework \cite{gopalanetal2023loss} in the binary setting, and algorithms for attaining Loss OI via Blackwell Approachability \cite{okoroaforetal2025,hutianyang2026}.
Starting in Section~\ref{sec:preliminaries}, we give formal preliminaries, Section~\ref{sec:upper-bounds} presents our algorithmic results, and Section~\ref{sec:lower-bounds} presents our lower bounds.

\input{sections/01btechnical}

\subsection{Related Works}

\paragraph{Omniprediction.}
Omniprediction was introduced by \citet{gopalanetal2022}, who derived results for $\cL_\mathrm{cvx}$ the class of all Lipschitz convex loss functions.
They derived the initial omniprediction result through a direct connection to Multicalibration \cite{hebertjohnsonetal2018}.
The connection to multicalibration was developed further by \citet{gopalankimreingold2023}, who introduced the notion of Swap Omniprediction.
Subsequent work has investigated swap omniprediction in the online setting \cite{luosenapatisharan2025swap}.

A parallel line of work, initiated by \citet{gopalanetal2023loss}, builds omnipredictors through Outcome Indistinguishability
\cite{dwork2021outcome,dwork2022beyond}, in both the distributional and online settings \cite{garg2024oracle,okoroaforetal2025, hu2025omnipredicting,pmlr-v291-dwork25a,gibbstibshirani2026}.
To date, omniprediction has been considered across many prediction settings, including under constraints \cite{hu2023omnipredictors,bechavod2025online}, under performativity \cite{kim2023making}, and under selective prediction \cite{casacuberta2026selective}.

\paragraph{Beyond binary omniprediction.}
An early notable departure from binary prediction is the work on omniprediction for regression of \citet{gopalan2024omnipredictors}, followed closely by the work of \citet{lu2025sample} on multi-dimensional regression.
Multi-class omniprediction has been considered in a few recent works
\cite{farina2026efficient,hutianyang2026}.
\citet{farina2026efficient} give an oracle reduction from multi-class omniprediction to online learning over the associated loss and hypothesis tests, with finite classes as one instantiation whereas \citet{hutianyang2026} obtain multi-class omniprediction with respect to the infinite collection of GLM losses. 

\paragraph{Calibration and Decision OI.}
Decision OI was initially introduced by \citet{zhao2021calibrating}, as ``decision calibration,'' in the context of multi-class prediction.
They provided formal definitions and heuristic, practical algorithms for achieving decision calibration.
Subsequent work of \citet{gopalan2024computationally} demonstrated rigorous approaches and hardness results related to decision calibration.
Recognizing the connection to OI, \citet{gopalanetal2023loss} renamed the condition in the binary prediction setting to Decision OI.

As discussed, \citet{okoroaforetal2025} provided the first tight characterization of Decision OI in the binary prediction setting, as proper calibration.
Their characterization revealed a number of equivalent ways to enforce the notion.
In particular, decision OI is equivalent to a notion of calibration based on threshold test functions.
Equivalent variants of this threshold-based calibration were explored in \cite{mingda25truthfulness,rossellini25can}.

While not directly comparable to decision calibration, U-Calibration \cite{kleinberg2023u}, which is essentially a non-contextual, online variant of omniprediction, is a closely related concept and line of work.
Since its introduction by \citet{kleinberg2023u}, there have been
follow-up investigations, including into the multi-class setting
\cite{luo2024optimal}.

\paragraph{Lower bounds for calibration and multiaccuracy.}
Hu and Vadhan~\cite{hu2025generalized} study essentially the same
combination of proper calibration and multiaccuracy, formulated through
convex subgradients. We complement their $2^{\Omega(K)}$ circuit lower
bound at constant accuracy with an
$\Omega_K(\varepsilon^{-(K+2)/2})$ sample lower bound, which makes the
accuracy dependence explicit and holds even for randomized predictors.
Whereas Gibbs and Tibshirani's~\cite{gibbstibshirani2026} binary
$\Omega(\varepsilon^{-5/2})$ sample lower bound concerns full ECE
calibration and multiaccuracy, our
multiclass bound already holds under the weaker proper-calibration
requirement.

\paragraph{Smoothing Predictions.}
The idea of adding noise to predictions to obtain omniprediction
guarantees has been explored in the binary setting by
\citet{hartlinewuyang2025smooth,gopalanetal2026smooth}.
A distinguishing feature of our approach is that we use the noise
distribution to define the calibration conditions learned during
training. Learning these conditions directly and exploiting their
structure is a key ingredient in our improved learning rates for
multiclass omniprediction.

\paragraph{Concurrent work.}

A version of the present manuscript was submitted for review to STOC 2027.
Two other concurrent works, also submitted to STOC, are closely related to our work.
\begin{itemize}
    \item Liu, Luo, and Ratliff \cite{liu2026omniprediction} show that in the online binary prediction setting, it is impossible to achieve Omniprediction with respect to all bounded proper losses.  This result is analogous to our impossibility of multi-class omniprediction for proper losses, though our result holds even in the offline setting.
    \item Even more closely related to our investigation, Hu, Luo, Schneider, and Yang \cite{hu2026sample-stoc} also study the sample complexity of multi-class omniprediction.
    Qualitatively, many of our results are very similar.
    Both manuscripts show an impossibility result for multi-class proper loss omniprediction, as well as exponential lower bounds on the sample complexity of learning omnipredictors with respect to other well-motivated classes.
    Their work has a more extensive collection of loss classes and notions of omniprediction (including GLM losses and lower bounds for the notion of ``pseudo-omniprediction'').
    On the other hand, quantitatively, our work establishes tight exponential bounds for the class of Lipschitz losses, by improving both the algorithmic approach of \cite{okoroaforetal2025,hutianyang2026} and providing stronger lower bounds.
    While many of our techniques are similar, many of the constructions seem to use different ingredients.
    Understanding the connections and differences between these works seems like a fruitful direction for future research.
\end{itemize}

%% file: sections/01btechnical.tex
\subsection{Technical Overview of Contributions}\label{sec:technical-overview}

We work in the Loss OI framework of \citet{gopalanetal2023loss}: a
predictor that satisfies both Decision OI and Hypothesis OI is an
omnipredictor, as derived in (\ref{eqn:LossOI2Omni}).
Analogous to the binary prediction setting, each of these indistinguishability conditions equivalently asks for the prediction residual to have low correlation with a class of test functions, derived from $\cL$ and $\cH$.
\begin{alignat*}{3}
    \textbf{Hypothesis OI:}~ \textit{(Residual Form)}&\qquad &|\E[\langle \Delta\ell(h(x)), e_y - p(x) \rangle]| \le \eps\qquad&&\forall \ell \in \cL, h \in \cH\\
    \textbf{Decision OI:}~ \textit{(Residual Form)}&\qquad &|\E[\langle \Delta\ell^{\mathrm{pr}}(p(x)), e_y - p(x) \rangle]| \le \eps\qquad&&\forall \ell \in \cL
\end{alignat*}
Here, $e_y$ is a one-hot encoding of the outcome $y$.
We use
$\Delta\ell(a)=(\ell(a,y)-\ell(a,0))_{y=0}^{K-1}$ to represent the discrete derivative of $\ell$.
Importantly, $\ell^\mathrm{pr}(p,y) = \ell(\mathrm{BR}(p),y)$ is the properized form of $\ell$, which applies the omniprediction best-response post-processing internally.
Hypothesis OI, which uses the tests $\Delta\ell(h(x))$
evaluated at a benchmark action, is a form of multiaccuracy \cite{kim2019multiaccuracy}.
Decision OI, which uses the \emph{decision weights}
$\Delta\ell^{\rm pr}(p(x))=\Delta\ell(\mathrm{BR}_\ell(p(x)))$
evaluated at the action chosen from the prediction itself, is a form of weighted multi-class calibration, akin to proper calibration \cite{okoroaforetal2025}.

\subsubsection{The algorithm}

Following \citet{okoroaforetal2025} and \citet{hutianyang2026}, we build an online learning algorithm based on Blackwell Approachability \cite{blackwell,abernethy2011blackwell}, which simultaneously controls the maximum regret for each OI condition.
Specifically, we use a separate online learner for the Hypothesis and Decision OI test families and choose predictions so that the
tests have non-positive combined correlation with the residual.
The combined regrets of the learners then bound the OI errors, and in sum, the Omniprediction regret.
The statistical rates follow from an online-to-batch conversion.

Establishing an upper bound in this framework, then, reduces to bounding the complexity of the learners for Hypothesis OI and Decision OI.
It turns out that standard approaches (akin to the weak agnostic learning approaches of prior works) suffice to achieve Hypothesis OI efficiently, so much of our work is focused on achieving Decision OI at the same time.

\paragraph{Covering the Decision Weights.}
The most direct way to handle the decision weights $\{\Delta \ell : \ell \in \cL_\mathrm{prop}\}$ is to discretize
predictions $p(x)$ to a grid $G_\eps\subseteq\Delta_K$,
whose probabilities are all multiples of $\eps$, as is standard in algorithms for
calibration and omniprediction
\citep{abernethy2011blackwell,garg2024oracle,
okoroaforetal2025,hutianyang2026}.
Then, to guarantee that
$|\E[\langle \Delta \ell(p(x)), e_y - p(x)\rangle]|$ is small, we can ensure that
$|\E[\langle w(p(x)), e_y - p(x)\rangle]|$ is small for every function $w:G_\eps\to[-2,2]^K$.
Rounding the value of $w$ at each grid point to an $\eps$-net of $[-2,2]^K$ gives a uniform $\eps$-cover of these functions, with log covering number $O_K(|G_\eps|\log(1/\eps))=\tilde O_K(\eps^{-(K-1)})$.
Running exponential weights with this cover attains regret scaling as 
$\tilde O_K(\sqrt{\eps^{-(K-1)}/n})$, so
$n=\tilde O_K(\eps^{-(K+1)})$ rounds suffice, roughly matching the
$O(\eps^{-(K+1)})$ bound of \citet{hutianyang2026}.

Note, however, that this approach ignores any structure in the collection of decision weights.
Our approach exploits this structure.
The decision weight functions arise from the discrete derivatives of properized loss functions.
An alternative view (developed in Section~\ref{sec:bayes-risk-geometry}) casts the weight functions as the (super)gradients of the \emph{Bayes risk} of a given $\ell$.
For a proper loss $\ell \in \cL_\mathrm{prop}$, the Bayes risk $\underline{L}_\ell(p)$ characterizes the best possible loss achievable under a fixed label distribution $p \in \Delta_K$; that is,
$$\underline{L}_\ell(p) = \E_{y \sim p}[\ell(p,y)].$$
Importantly, the Bayes risk is a concave function on the simplex, so we can appeal to known covers for concave functions in building a cover for the decision weights.
Concave functions have small uniform covers at
coarse accuracy (Lemma~\ref{lem:concave-cover}), suggesting that we
could cover the decision weights by first covering the risks.

A problem with this approach, however, presents itself immediately:
two Bayes risks can be uniformly close without having close gradients. The risks in
Figure~\ref{fig:smoothing-unsmoothed}(a) differ by at most $\delta$
everywhere, but their gradients differ by $2$ at the marked
prediction in~(b).
Thus, using a cover of the Bayes risks to get to the decision weights feels doomed: a cover of the risks
gives no cover of the weights at any nontrivial accuracy.
Similarly, 
even for a single loss, an arbitrarily small change in the prediction can
cause a large change in the gradient, so some randomization strategy is necessary to guarantee low regret.

\input{figures/actual-figure}

\paragraph{Smoothing through randomized predictions.}

We mitigate both difficulties by committing, before learning, to
randomize every reported prediction over a small window of width $r$.
The learner chooses a base prediction $q=q(x)$, but always reports 
\[
  p=(1-r)q+rz,
  \qquad z\sim\operatorname{Unif}(\Delta_K),
\]
using fresh randomness independent of the example and base prediction.
For two labels, this reports a uniformly random prediction from an
interval of length $r$. Decision OI averages over this
reporting randomness. This is what allows us to work with the averaged
weights shown in Figure~\ref{fig:smoothing-averaged}(b), rather than the
pointwise weights in Figure~\ref{fig:smoothing-unsmoothed}(b), at
the cost of an $O(r)$ error.

\input{figures/expected-figure}

To see this, first replace the reported prediction $p$ by the base
prediction $q$ in the calibration residual. Since losses are bounded
and $\|p-q\|_1\le 2r$, this costs only $O(r)$. For fixed $q$ and label $y$,
\begin{align*}
  \E_z\!\left[
    \left\langle\Delta\ell^{\rm pr}(p),e_y-p\right\rangle
  \right]
  &=\E_z\!\left[
    \left\langle\Delta\ell^{\rm pr}(p),e_y-q\right\rangle
  \right]+O(r)\\
  &=\left\langle
    \E_z\!\left[\Delta\ell^{\rm pr}(p)\right],e_y-q
  \right\rangle+O(r).
\end{align*}
Once the residual is fixed at $q$, the expectation acts only on the
decision weight. Thus the learner can use the \emph{smoothed decision
weights}
\[
  w_{\ell,r}(q)
  :=\E_z\!\left[
    \Delta\ell^{\rm pr}\bigl((1-r)q+rz\bigr)
  \right].
\]
Controlling their correlations at the base predictions $q(x)$ controls
decision OI at the predictions $p(x)$ that we actually report, up to
$O(r)$ additional error.
Critically, our commitment to this reporting rule lets us \emph{train the base predictor against these averaged tests} from the outset.

Our randomization strategy addresses the two difficulties above.
\begin{itemize}
\item \emph{Nearby Bayes risks give nearby smoothed weights.}
For two labels, write $\underline{L}_\ell(p)$ for the Bayes risk of $\ell$ when label $1$ has probability $p$. At base prediction $q$,
the reporting interval is $[a,a+r]$, where $a=(1-r)q_1$. The label-$1$ decision weight agrees with $\underline{L}_\ell'(t)$ almost everywhere, so its average is
\[
  \bigl(w_{\ell,r}(q)\bigr)_1
  =\frac1r\int_a^{a+r}\underline{L}_\ell'(t)\,dt
  =\frac{\underline{L}_\ell(a+r)-\underline{L}_\ell(a)}r.
\]
The average slope is the rise across the window divided by its width.
Changing the Bayes risk by at most $\delta$ changes each endpoint height
by at most $\delta$, so the average changes by at most $2\delta/r$.
This explains the smaller separation in
Figure~\ref{fig:smoothing-averaged}(b). 

For $K$ labels, the corresponding bound is $2(K-1)\delta/r$.
Consequently, a uniform cover of the Bayes risks at accuracy
$r\eps/[2(K-1)]$ gives an $\eps$-cover of the smoothed decision weights.
With $r$ proportional to $\eps$, the required accuracy is a constant
multiple of $\eps^2$ for fixed $K$. We can therefore construct covers
using the concavity of the Bayes risks, rather than trying to
approximate their discontinuous derivatives directly.
\item \emph{The smoothed weight of each loss is Lipschitz in the base
prediction.} Moving $q$ changes the averaging window, rather than
evaluating a discontinuous weight at a single new point. Quantitatively,
$w_{\ell,r}$ is $O_K(1/r)$-Lipschitz from $\ell_1$ to $\ell_\infty$.
The jumps in Figure~\ref{fig:smoothing-unsmoothed}(b) become the
continuous ramps in Figure~\ref{fig:smoothing-averaged}(b). We use this
continuity when choosing the base prediction, which, unlike on the
grid, need not be randomized.

A wider window strengthens both stability bounds, but increases the $O(r)$ cost of replacing $p$ by $q$ in the residual. We choose $r$ to be a sufficiently small multiple of $\eps$ to keep this cost within
the target accuracy.
\end{itemize}

\paragraph{Covering and chaining.}
Smoothing alone does not improve the rate. By the concave-function
covering bound (Lemma~\ref{lem:concave-cover} adapted from \cite{guntuboyinasen2013covering}), the $\eps^2$-accurate
cover of the Bayes risks above has size $M$ with
$\log(2M)=O_K(\eps^{-(K-1)})$, and it gives an $\eps$-cover of the smoothed decision weights. A standard online-learning algorithm competing with these $M$ bounded functions has average regret $O(\sqrt{\log(2M)/n})$, so this analysis needs $n$ of order $\eps^{-(K+1)}$ rounds, the same rate as on the grid, so it would seem we've made no progress.

On the grid $G_\eps\subseteq\Delta_K$ discussed earlier, rounding the weight values at these points to accuracy $u$ gives a cover with logarithmic size $O_K(\eps^{-(K-1)}\log(2/u))$, so this bound retains the factor $\eps^{-(K-1)}$ even at constant accuracy. 

In contrast, the smoothed decision weights admit \emph{much smaller covers at coarser scales}.
A cover at accuracy $u$ follows from a cover of the Bayes risks at accuracy proportional to $\eps u$. At constant accuracy, the logarithmic cover size is only $O_K(\eps^{-(K-1)/2})$.
The regret bound is proportional to the magnitude of the functions being learned. We can therefore learn a coarse approximation from a smaller cover and use the larger fine covers only for small corrections. This approach is known as \emph{chaining} \citep{dudley1967sizes}. 

For each decision weight, choose approximations from fixed covers
at accuracies $2\eps$ and $\eps$. Their difference has uniform norm
$O(\eps)$.

Learning these small corrections reduces the average regret from
\[
  O_K\!\left(\sqrt{\frac{\eps^{-(K-1)}}{n}}\right)
  \qquad\text{to}\qquad
  O_K\!\left(\eps\sqrt{\frac{\eps^{-(K-1)}}{n}}\right).
\]
For this correction, the number of rounds needed to make the regret
$O(\eps)$ drops from order $\eps^{-(K+1)}$ to order
$\eps^{-(K-1)}$.

The $2\eps$-cover is still large, so using it in place of the
$\eps$-cover would give essentially the same bound as before.
We instead compare these approximations with those at accuracy
$4\eps$, then $8\eps$, and continue to constant accuracy.
Each fine approximation is then its coarsest approximation plus
the successive small differences. The covers get smaller at coarser
accuracies, and only the coarsest approximations are learned at
constant magnitude. The correlation with a fine approximation is
the sum of the correlations with these pieces, so we can learn the
pieces separately and add the resulting functions. Their regret
bounds add as well. Writing $M(u)$ for the cover size at accuracy $u$, the resulting average regret is bounded by
\[
  O\!\left(
    r
    +\underbrace{\sqrt{\frac{\log(2M(1))}{n}}}_{\text{coarse approximation}}
    +\underbrace{\sum_{\substack{u\in\{ r, 2r, 4r, \ldots, 1/2\}}}
      u\sqrt{\frac{\log(2M(u))}{n}}}_{\text{fine corrections}}
  \right).
\]
The $O(r)$ term is the error of the final approximation.

The concave-function covering bound gives
$\log(2M(u))=O_K((\eps u)^{-(K-1)/2})$, so the contribution
at accuracy $u$ is
\[
  O_K\!\left(
    \frac{\eps^{-(K-1)/4}}{\sqrt n}\,u^{(5-K)/4}
  \right).
\]
For $K>5$, the finest scale $u\asymp\eps$ dominates, giving the desired
$\eps^{-(K-1)}$ dependence. For $K=5$, all scales contribute equally,
while for $K=3,4$ the coarser scales dominate.

In Section~\ref{sec:cover-constructions} we show how to obtain a smaller cover at coarse scales by reducing the problem to covering concave functions in $K-2$ variables. For $K\ge3$, Lemma~\ref{lem:weight-cover} gives
\[
  \log(2M(u))
  =O_K\!\left(\frac1u(\eps u)^{-(K-2)/2}\right).
\]
This has the same order as the first bound at the finest scale
$u\asymp\eps$, but is smaller at coarser scales. The corresponding
contribution to average regret is
\[
  O_K\!\left(
    \frac{\eps^{-(K-2)/4}}{\sqrt n}\,u^{(4-K)/4}
  \right).
\]
Now the finest scale dominates for every $K\ge5$, giving
$O_K(\eps^{-(K-1)})$ rounds. For $K=4$, all scales contribute equally,
giving $\widetilde O(\eps^{-3})$ rounds. For $K=3$, the coarsest scales
dominate, with total average regret $O(\eps^{-1/4}/\sqrt n)$,
giving $O(\eps^{-5/2})$ rounds. 
Together with the binary rate $\widetilde O(\eps^{-2})$, these bounds give the first term of Theorem~\ref{thm:main-informal}.

\begin{theorem}[Decision learner, informal version of Lemma~\ref{lem:decision-regret}]
\label{thm:intro-decision}
Fix $K\ge2$ and $0<\eps<1$.
With smoothing width $r=c_K\eps$ for a sufficiently small constant
$c_K>0$ depending only on $K$, the smoothed decision weights
$\{w_{\ell,r}:\ell\in\cL_{\mathrm{All}}\}$ admit an online learner
with average regret at most $\eps$ after
\[
  \widetilde O_K\!\left(
    \eps^{-\max\{K-1,(K+2)/2\}}
  \right)
\]
rounds, for any sequence of base predictions and labels.
\end{theorem}

Combined with a suitable hypothesis learner and the online-to-batch
conversion, this gives the first term of
Theorem~\ref{thm:main-informal}.
We next construct the hypothesis learner for Lipschitz losses.

\paragraph{Hypothesis learners for Lipschitz losses.}
Our most general theorem (Theorem~\ref{thm:general-population}) takes
as input a hypothesis learner for the loss and hypothesis classes.
To obtain our bound for Lipschitz losses, we construct an explicit
learner for $\Delta\cL_\mathrm{Lip}\circ\cH$. 
\begin{theorem}[Hypothesis learner for Lipschitz losses, informal version of Lemma~\ref{lem:lipschitz-hypothesis-regret}]\label{thm:intro-hypothesis}
For finite $\cH$, the tests $\Delta\cL_{\mathrm{Lip}}\circ\cH$ admit an online learner with average regret at most $\eps$ after
\[
  \widetilde O_K\!\left(
    \eps^{-\max\{2,K-1\}}+\frac{\log(2|\cH|)}{\eps^2}
  \right)
\]
rounds.
\end{theorem}
The functions in $\Delta\cL_\mathrm{Lip}$ are
themselves Lipschitz, so a small change in $h$ causes only a small
change in $\Delta\ell\circ h$. This allows us to cover $\Delta\cL_\mathrm{Lip}$
and $\cH$ separately: composing the two covers gives a cover of
$\Delta\cL_\mathrm{Lip}\circ\cH$.

We cover $\Delta\cL_\mathrm{Lip}$ using standard covers of Lipschitz functions on
the action simplex at successive accuracies. We then apply chaining
to the composed covers, as we did for the decision weights. The
contribution from $\Delta\cL_\mathrm{Lip}$ is no larger, up to constants depending
on $K$, than the decision learner's regret. For finite $\cH$, we
therefore obtain the decision learner's sample rates with an additional
$O_K(\log(2|\cH|)/\eps^2)$ sample term. For infinite $\cH$, we first use a sample to build a finite cover of $\cH$ (Section~\ref{sec:fat-shattering}). The hypothesis term then becomes $\widetilde O_K(d_\cH/\eps^2)$, where $d_\cH$ is the fat-shattering dimension of $\cH$ at a scale proportional to $\eps$.

\paragraph{GLM losses.}
To isolate the improvement from our decision learner, we also consider
the GLM losses and linear benchmarks studied by
\citet{hutianyang2026}. Combining their hypothesis learner with
our decision learner improves the sample bound, for fixed $K$, from
$\widetilde O_K(\eps^{-(K+1)})$ to
$\widetilde O_K(\eps^{-\max\{K-1,(K+2)/2\}})$.
In particular, for $K\ge4$, the exponent drops from $K+1$ to $K-1$.
We give this application in Section~\ref{sec:glm-application}.

\subsubsection{Lower bounds}
\label{subsec:technical-lower-bounds}

We complement our algorithm with lower bounds that show these rates are necessary in the worst case. We prove lower bounds both for omniprediction itself, for Lipschitz losses, all proper losses and Lipschitz proper losses, and for our sufficient condition, Loss OI. All of our constructions force the predictor to memorize hidden label information at many contexts.

Recall Theorem~\ref{thm:main-informal} gives an $\Omega_K(\eps^{-\max\{K-1,(K+2)/2\}})$ sample lower bound for omniprediction under bounded Lipschitz losses, even against the single identity hypothesis. This matches the hypothesis-independent term of our upper bound up to logarithmic factors. Theorem~\ref{thm:proper-unlearnability} shows that omniprediction over all proper losses can be statistically impossible for $K \geq 3$, already for two hypotheses.

We also prove two further lower bounds: one for our sufficient condition for omniprediction, proper calibration together with multiaccuracy, and one for omniprediction with the narrower class of Lipschitz proper losses.
\begin{theorem}[Lower bound for proper calibration and multiaccuracy, informal version of Theorem~\ref{thm:iid-lower-draft}]
\label{thm:intro-joint-lower}
Fix $K\ge2$. For every sufficiently small $\eps>0$, achieving
expected error at most $\eps$ for both proper calibration and the
identity multiaccuracy condition, using the same possibly randomized
predictor, requires
\[
  \Omega_K\!\left(\eps^{-(K+2)/2}\right)
\]
independent samples in the worst case.
\end{theorem}

Theorem~\ref{thm:intro-joint-lower} isolates a statistical cost of
requiring the two Loss OI conditions to hold simultaneously.
For each fixed $K$, proper calibration alone can be achieved with
$O_K(\eps^{-2})$ samples by predicting the empirical marginal label
distribution at every context. The identity multiaccuracy condition
alone can also be achieved with $O(\eps^{-2})$ samples.
Yet for every $K\ge3$, requiring the same predictor to satisfy both
conditions needs $\Omega_K(\eps^{-(K+2)/2})$ samples in the worst case.
Thus, even adding a single fixed multiaccuracy test can make proper
calibration statistically more expensive. This shows why achieving
Decision OI and Hypothesis OI separately at the binary statistical
rate does not suffice to extend that rate to multiclass
omniprediction through Loss OI: the additional cost can arise from
requiring both guarantees of the same predictor.

\begin{theorem}[Lower bound for Lipschitz proper losses, informal version of Theorem~\ref{thm:proper-two-comparator-lower}]
\label{thm:intro-proper-lower}
Fix $K\ge2$. For every sufficiently small $\eps>0$, there are a
finite context space and two hypotheses such that omniprediction
for all bounded, $1$-Lipschitz proper losses, with expected error
at most $\eps$, requires
\[
  \Omega_K\!\left(\eps^{-(K+1)/2}\right)
\]
independent samples in the worst case, even for possibly randomized
predictors.
\end{theorem}

Both proper-loss results hold even if the learner returns a separate, possibly randomized decision rule for each loss, all learned from the same sample.
The guarantee must still hold simultaneously over all losses.
Thus, the statistical cost persists even without a common predictor or its best-response postprocessing.

In the binary prediction setting, \citet{okoroaforetal2025} show that for a fixed finite benchmark class, $\widetilde O(1/\eps^2)$ samples suffice simultaneously for all bounded Lipschitz losses, regardless of the complexity of the true distribution $p^*$. A nearly matching lower bound $\Omega(1/\eps^2)$ already arises at a single context whose conditional label mean is either $1/2 + \eps$ or $1/2 - \eps$.

Our multiclass lower bounds show that an omnipredictor can be
forced to memorize far more information about $p^*$, even when
competing with only one or two hypotheses.
In all of our constructions, we take a packing of the simplex
(or a lower-dimensional slice) at scale $\eps$ or $\sqrt{\eps}$
as our context space and sample uniformly from it.
We encode independent hidden signs $\sigma$ in the conditional
label distributions at these contexts.
At each context $x$, the hidden sign either specifies a
deterministic binary label or determines the direction of a small
perturbation of $x$ that gives the true conditional label
distribution $p^*(x)$.
We show that any sufficiently accurate omnipredictor $p$ yields
an estimate $\widehat\sigma$ that agrees with most of the hidden
signs in $\sigma$ on average.

Because $p$ only learns about $\sigma$ through the sample, the sample must contain enough information for this recovery. This requires observing most contexts, with repeated observations needed when the two possible label distributions are close. 
The main challenge (and the art of our lower bounds) is exhibiting a family of ``simple'' losses (that lie in the corresponding loss class) that force this recovery. 

\paragraph{Lipschitz losses.}
We exhibit two families giving lower bounds of
$\Omega_K(\eps^{-(K-1)})$ and $\Omega_K(\eps^{-(K+2)/2})$.
In fact, we prove these lower bounds leveraging a hypothesis class $\cH = \{h_\mathrm{id}\}$ with a single hypothesis, the identity function $h_{\mathrm{id}}(x)=x$.
The lower bounds crucially exploit the best-response post-processing
in the definition of omniprediction, and thus, non-proper Lipschitz losses.
Of course, if the omnipredictor could elect to output its action directly, it could simply copy identity.

These lower bounds, in some sense, pathologically exploit the definition of omniprediction, but our constructions expose how in high dimensions, ``simple'' classes of losses like $\cL_\mathrm{Lip}$ can be very expressive.
Our first construction will exploit the following property: the Lipschitz losses $\cL_\mathrm{Lip}$ contain a huge collection of losses $\cL \subseteq \cL_\mathrm{Lip}$, where every loss $\ell \in \cL$ has the same properized loss.
That is, for all $\ell,\ell' \in \cL$, and for all $y \in \cY$, the properized losses $\ell(\mathrm{BR}_\ell( \cdot ),y) = \ell'(\mathrm{BR}_{\ell'}( \cdot ),y)$ are the same.
The exact construction of this $\cL$ is technical, but it builds a collection of losses $\cL$ which all have the same loss ``profiles'' $\{\ell(p,y)_{y \in \cY} : p \in \Delta_K\}$, where each specific profile arises from a different loss-prediction pair.
Further, each of these losses in $\cL$ will be associated with some hidden labeling $\sigma$ of some contexts packed into $\Delta_K$.

\begin{center}
\resizebox{.78\linewidth}{!}{\input{figures/first_lipschitz}}
\captionof{figure}{The purple and blue curves show the common properized losses $\ell^{\mathrm{pr}}(p,0)$ and $\ell^{\mathrm{pr}}(p,1)$, and the red curve shows their uniform average.
The green points and dashed line mark the identity benchmark's loss, equal to both label-specific minima.
The uniform average stays $\Omega(\eps)$ above the benchmark for every prediction $p$.}
\label{fig:overview-first-lipschitz}
\end{center}

We assign each context an independent fair label in $\{0,1\}$, fixed across samples.
At an unseen context, the label remains uniform and independent of the learned prediction.
The blue and purple curves show $\ell^{\mathrm{pr}}(p,1)$ and $\ell^{\mathrm{pr}}(p, 0)$. 
The red curve records the expected properized loss of the predictor on a uniform random label: it is simply the average of the blue and purple curves. 
The predictor cannot hope to do better than this red curve on unseen contexts, but even at its lowest point the red curve is $\Omega(\eps)$ worse than optimal. 

For every hidden labeling $\sigma$, the identity hypothesis attains the label-specific minimum under $\ell_\sigma$ at every context.
This benchmark is shown in green.
Even the lowest point of the red curve lies $\Omega(\eps)$ above it, so every unseen context contributes $\Omega(\eps)$ expected excess loss.
We choose the constant in this gap sufficiently large.
Since identity is optimal at every context, these errors cannot be canceled by gains elsewhere.
Achieving expected regret at most $\eps$ therefore requires observing a constant fraction of the contexts.

The sample complexity is thus determined by the number of contexts. To keep the loss Lipschitz under our construction, the contexts must be spaced out by at least a multiple of $\eps$. 
We can pack $\Theta_K(\eps^{-(K-1)})$ contexts into $\Delta_K$ at this spacing.
With contexts sampled uniformly, expected omniprediction error at most $\eps$ requires observing a constant fraction of them on average, giving the first lower bound.

\paragraph{Unlearnability of Proper Losses.}
The preceding construction uses nonproper losses to separate the benchmark action from the action selected by best responding.
For proper losses, the identity map is a valid best response, so choosing these best responses lets us copy a single benchmark
with zero error. With two hypotheses, however, properness alone does not ensure learnability. If we drop the Lipschitz requirement, omniprediction for all bounded proper losses is unlearnable already for three labels, even against two fixed affine hypotheses.
The key to our construction is a family of proper losses that allow for independent choices of loss across all hypothesis predictions.

\input{figures/unlearnable}

The freedom in Figure~\ref{fig:overview-proper-unlearnability} comes from the ties permitted by properness.
Each report assigns loss zero to one of labels $0$ and $1$ and loss one to the other, while label $2$ always has loss zero.
Hence $\ell(a,0)+\ell(a,1)=1$ for every report $a$.
For a true distribution $p$ with $p_0=p_1$,
\[
\begin{aligned}
  \mathbb{E}_{y\sim p}[\ell(a,y)]
  &=p_0\ell(a,0)+p_1\ell(a,1)\\
  &=p_0\bigl(\ell(a,0)+\ell(a,1)\bigr)=p_0.
\end{aligned}
\]
Every report in the simplex has this same expected loss, so truthful reporting is optimal.

Away from the line, truthful reporting assigns loss zero to the more likely of labels $0$ and $1$.
An arbitrary report has expected loss either $p_0$ or $p_1$, while the truthful report attains the smaller:
\[
  \mathbb{E}_{y\sim p}[\ell(a,y)]
  \ge \min\{p_0,p_1\}
  =\mathbb{E}_{y\sim p}[\ell(p,y)].
\]
Properness thus leaves the choices at different tie points completely independent.
Each point may receive either $(0,1,0)$ or $(1,0,0)$, regardless of the choices at every other point; every such assignment defines a proper loss.

If all the hypothesis predictions $h_0(x_i),h_1(x_i)$ are distinct points on the tie line, their loss vectors can be assigned independently.
For any fixed binary labels at the contexts, a single proper loss can therefore realize \emph{any prescribed pattern of zero and one losses}, independently for each hypothesis at each context.
For example, when the label at $x_i$ is $1$, the vectors $(1,0,0)$ and $(0,1,0)$ give $h_0(x_i)$ losses zero and one, respectively.
Because all the predictions are distinct, this choice constrains none of the other hypothesis losses.

The third label supplies arbitrarily many points for these independent choices: $p_0=p_1$ is a whole line segment in $\Delta_3$, whereas in the binary simplex it is only $(1/2,1/2)$.
Two fixed affine hypotheses can place all their reports at distinct points on this line, for arbitrarily many contexts.

To see why a benchmark can do well while the learner cannot, choose
the context labels independently and uniformly from $\{0,1\}$,
fixed across samples.
After seeing a small sample, most labels remain unknown.
Consider one possible completion of these labels.
Using the independent choices at the benchmark reports, choose
a proper loss for which $h_0$ has loss zero and $h_1$ has loss one
at every context under this completion.

Now flip all the unseen labels, leaving the observed labels unchanged
and keeping the same loss.
At every unseen context, $h_1$ now has loss zero and $h_0$ has loss one.
Thus $h_0$ is perfect in the first case, while $h_1$ is perfect on all
the unseen contexts in the second case.

The learner sees the same sample and is evaluated using the same
loss in both cases, so it uses the same decision rule.
At each unseen context, the two labels are opposite, and
$\ell(a,0)+\ell(a,1)=1$ for every report $a$.
Its loss averaged over the two cases is therefore $1/2$,
regardless of where it reports, also after randomizing over reports.
In particular, copying $h_0$ succeeds in the first case and fails
in the second; copying $h_1$ reverses the problem.

These paired completions are equally likely conditional on the sample.
When almost all the probability mass is unseen, a benchmark is nearly
perfect in each case, but the learner's loss averaged over the two
cases remains close to $1/2$.
Since omniprediction must compete with both hypotheses for every loss,
this gives a constant expected regret lower bound.

\paragraph{The stronger Lipschitz bound for three labels.}
Returning to Lipschitz losses, our first construction gives only an $\Omega(\eps^{-2})$ lower bound when $K=3$.
To obtain the $\Omega(\eps^{-5/2})$ bound, we replace deterministic labels with small perturbations of the conditional label distribution, so that recovering each hidden sign requires repeated observations.

The contexts lie on the slice $x_0=x_1$ of the simplex, which is a line segment when $K=3$.
At context $x_i$, the true distribution $p^*(x_i)$ is $x_i$ perturbed by $\Theta(\eps)$ in one of the two directions perpendicular to the slice.
Distinguishing these two possibilities requires $\Omega(\eps^{-2})$ observations at that context.
We construct losses for which small omniprediction error against the identity hypothesis forces the predictor to identify the perturbation direction at most contexts.

We keep the identity action $x_i$ optimal under $p^*(x_i)$ but add a decoy that prevents predictions on the wrong side from selecting it.
The decoy beats $x_i$ whenever the predicted distribution lies on the slice or on the wrong side of it, but costs $\Omega(\eps)$ more under the true distribution.
Figure~\ref{fig:overview-perpendicular} shows the expected losses of the identity action in green and the decoy in red.

The remaining issue is to prevent a decoy from another context from providing a cheap alternative to $x_i$.
We score the identity actions by squared loss (Brier loss), so using $x_j$ instead of $x_i$ under $p^*(x_i)$ costs an amount proportional to $\|x_j-x_i\|_2^2$.
The decoy at $x_j$ can reduce this expected loss by only $O(\eps)$, even when the two contexts have opposite perturbations.
Spacing contexts by a sufficiently large constant multiple of $\sqrt{\eps}$ makes the quadratic penalty dominate this reduction, so both $x_j$ and its decoy remain $\Omega(\eps)$ worse than $x_i$.
Figure~\ref{fig:overview-along-slice} illustrates this quadratic penalty.

\begin{figure}[H]
\centering
\begin{minipage}[t]{.48\linewidth}
\centering
{\small\bfseries Perpendicular to the slice}\par
\vspace{2pt}
\resizebox{\linewidth}{!}{\input{figures/perpendicular_to_slice}}
\captionof{figure}{The red action beats the green identity action at $x_i$ and on the shaded side.
At the true distribution $p^*(x_i)$, only $\Theta(\eps)$ away, the red action is $\Omega(\eps)$ suboptimal.}
\label{fig:overview-perpendicular}
\end{minipage}\hfill
\begin{minipage}[t]{.48\linewidth}
\centering
{\small\bfseries Along the slice}\par
\vspace{2pt}
\resizebox{\linewidth}{!}{\input{figures/along_slice}}
\captionof{figure}{The black curve is optimal expected Brier loss.
The green tangent gives the loss of action $x_i$.
At another context, $\Theta(\sqrt{\eps})$ away, this action is $\Omega(\eps)$ suboptimal.}
\label{fig:overview-along-slice}
\end{minipage}
\end{figure}

The full construction extends these loss assignments to all actions and rescales the losses to make them bounded and $1$-Lipschitz while preserving the comparisons above.
Small omniprediction error therefore forces recovery of most hidden signs on average.
For $K=3$, the line contains $\Theta(\eps^{-1/2})$ contexts at the required spacing, and the $\Omega(\eps^{-2})$ observations needed per context give the lower bound $\Omega(\eps^{-5/2})$.
More generally, the slice has dimension $K-2$ and contains $\Theta_K(\eps^{-(K-2)/2})$ contexts, giving the second Lipschitz lower bound $\Omega_K(\eps^{-(K+2)/2})$.

\paragraph{Proper calibration and one multiaccuracy condition.}
The previous construction almost yields
Theorem~\ref{thm:intro-joint-lower}, showing that proper calibration
together with a single identity multiaccuracy condition forces
recovery of the hidden signs.

The key property of the second Lipschitz family is that every loss agrees with the same scaled Brier loss at the identity benchmark.
Consequently, all of its hypothesis-OI tests reduce, up to a common constant factor, to the single identity correlation
\[
  \MA_{\mathrm{id}}(p)
  =\left|\E\bigl[\langle x,e_y-p(x)\rangle\bigr]\right|.
\]
By~\eqref{eq:omni-pcal-ma}, a predictor whose proper calibration and identity multiaccuracy errors are both at most $\eps$ has $O(\eps)$ omniprediction error for this entire loss family.
The same implication holds in expectation over the training sample and learner randomness.
The second Lipschitz lower bound therefore implies that achieving expected error at most $\eps$ for both requirements needs $\Omega_K(\eps^{-(K+2)/2})$ samples.

\paragraph{Lipschitz proper losses.}
The proper-loss unlearnability construction permits unit changes in loss at arbitrarily close reports.
Requiring the losses to be $1$-Lipschitz restores finite-sample learnability for finite benchmark classes, but the sample complexity can still have an exponent growing with $K$.
We first explain the construction for a single shared predictor using a discontinuous proper loss, then describe the modification that makes the loss Lipschitz.
The full proof in Appendix~\ref{app:proper-two-comparator-lower} also covers a separate decision rule for each loss.

At each of many well-separated contexts $x_i$ in the simplex, the true conditional label distribution is $x_i$ plus or minus a small perturbation.
The two hypotheses $h_+$ and $h_-$ always guess the positive and negative perturbations, respectively.
At each context, exactly one of the two hypotheses equals the true conditional label distribution.

We construct a loss $\ell_+$ for which $h_+$ is optimal at every context.
Where $h_+$ equals the true distribution, predicting the wrong perturbation incurs an $\Omega(\eps)$ excess loss; at the remaining contexts, the two hypotheses tie.
A second loss $\ell_-$ reverses the roles of the hypotheses.
Because the corresponding benchmark is optimal everywhere under each loss, excess losses cannot cancel between contexts.
Together, the two regret guarantees therefore force the shared predictor to recover most hidden perturbations on average.

We define each loss by choosing a set of reference predictions and evaluating squared loss at the reference nearest to the reported prediction.
The loss is proper because reporting the true distribution selects the reference with the smallest expected squared loss.

The reference set for $\ell_+$ contains every midpoint $x_i$ of the two hypothesis predictions.
Where $h_+$ is correct, we also include $h_+(x_i)$ and $h_-(x_i)$, so each hypothesis prediction is scored at itself.
Where $h_+$ is wrong, the midpoint is the only reference point for that context, so both predictions are scored at $x_i$.
Figure~\ref{fig:overview-proper-losses} shows these two cases for $\ell_+$.

\input{figures/proper_loss_figure}

At a context where we distinguish the hypotheses, the expected-loss gap between their predictions is proportional to their squared separation.
To obtain an $\Omega(\eps)$ gap, we separate $h_+(x_i)$ and $h_-(x_i)$ by a sufficiently large constant multiple of $\sqrt{\eps}$.
We separate the contexts by a larger constant multiple of the same scale, so each hypothesis prediction is scored using a reference point from its own context.

The simplex contains $\Theta_K(\eps^{-(K-1)/2})$ contexts at this spacing, and distinguishing the two possible truths at one context requires $\Omega(\eps^{-1})$ observations.
Multiplying these quantities gives the lower bound $\Omega_K(\eps^{-(K+1)/2})$.

To obtain Lipschitz proper losses, we replace the selection of a single reference by a weighted mixture.
Appendix~\ref{app:proper-two-comparator-lower} gives this construction and proves that it is bounded, proper, and $1$-Lipschitz, and preserves the required loss values up to a common constant factor.
This yields the same sample lower bound for Lipschitz proper losses, establishing Theorem~\ref{thm:proper-two-comparator-lower}, including its stronger formulation allowing separate decision rules for individual losses.

%% file: figures/actual-figure.tex
\begin{figure}[t!]
  \centering
  \resizebox{\linewidth}{!}{\input{figures/actual-risks-and-derivatives}}
  \caption{Bayes risks and decision weights in a binary example.
    The horizontal coordinate is the predicted probability $p_1(x)$ of
    label $1$. Blue solid and orange dashed curves correspond to
    $\ell$ and $\ell'$, respectively, in both panels.
    (a) The two Bayes risks are uniformly $\delta$-close.
    (b) Their label-$1$ decision weights differ by $2$ at the marked
    prediction. The shaded band lies between the two risk peaks;
    colored dotted segments mark the jumps in the decision weights.}
  \label{fig:smoothing-unsmoothed}
\end{figure}

%% file: figures/actual-risks-and-derivatives.tex
\begin{tikzpicture}[font=\small,line cap=round,line join=round,>=Stealth]
  \definecolor{smoothblue}{RGB}{36,95,145}
  \definecolor{smoothorange}{RGB}{185,81,42}
  \tikzset{smoothA/.style={draw=smoothblue,line width=1.35pt},
           smoothB/.style={draw=smoothorange,line width=1.35pt,dash pattern=on 5pt off 3.5pt}}
  \input{figures/smoothing-parameters.tex}
  \begin{scope}[x=6.2cm,y=1.7cm]
    \draw (0,.22) -- (1.02,.22);
    \draw (0,.22) -- (0,2.58);
    \node[rotate=90] at (-.145,1.40) {$\underline{L}_\ell(p(x))$};
    \draw (0,.22) -- (0,.16) node[below] {$0$};
    \draw (1,.22) -- (1,.16) node[below] {$1$};
    \draw (-.012,2.40) -- (.012,2.40);
    \node[left] at (0,2.40) {$0$};
    \draw[smoothA] (0,1.098) -- (\peakA,2.40) -- (1,.602);
    \draw[smoothB] (0,.788) -- (\peakB,2.40) -- (1,.912);
    \pgfmathsetmacro{\markLow}{2.40-3.1*(.81-\peakA)}
    \pgfmathsetmacro{\markHigh}{2.40-3.1*(.81-\peakB)}
    \draw[line width=.55pt] (.765,\markLow) -- (.855,\markLow);
    \draw[line width=.55pt] (.765,\markHigh) -- (.855,\markHigh);
    \draw[<->,line width=.6pt] (.842,\markLow) -- (.842,\markHigh);
    \node[anchor=west] at (.89,{(\markLow+\markHigh)/2}) {$\delta$};
    \node[font=\normalsize,anchor=south] at (.5,2.85) {(a) Bayes risks};
    \node[anchor=north] at (.5,-.17) {prediction coordinate $p_1(x)$};
  \end{scope}
  \begin{scope}[shift={(8.2cm,0)},x=6.2cm,y=1.7cm]
    \fill[gray!11] (\peakA,.30) rectangle (\peakB,2.40);
    \draw (0,.22) -- (1.02,.22);
    \draw (0,.22) -- (0,2.58);
    \node[rotate=90] at (-.145,1.40) {$\Delta_1\ell^{\mathrm{pr}}(p(x))$};
    \draw (0,.22) -- (0,.16) node[below] {$0$};
    \draw (1,.22) -- (1,.16) node[below] {$1$};
    \draw (-.018,\high) -- (.018,\high) node[left,xshift=-1.7mm] {$1$};
    \draw (-.018,\low) -- (.018,\low) node[left,xshift=-1.7mm] {$-1$};
    \draw[smoothA] (0,\high) -- (\peakA,\high);
    \draw[smoothA] (\peakA,\low) -- (1,\low);
    \draw[smoothblue,densely dotted,line width=.9pt] (\peakA,\low) -- (\peakA,\high);
    \draw[smoothB] (0,\high) -- (\peakB,\high);
    \draw[smoothB] (\peakB,\low) -- (1,\low);
    \draw[smoothorange,densely dotted,line width=.9pt] (\peakB,\low) -- (\peakB,\high);
    \draw[gray,densely dotted,line width=.55pt] (\xMark,\low) -- (\xMark,\high);
    \filldraw[fill=smoothblue,draw=white,line width=.5pt] (\xMark,\low) circle[radius=1.7pt];
    \filldraw[fill=smoothorange,draw=white,line width=.5pt] (\xMark,\high) circle[radius=1.7pt];
    \draw[<->,line width=.65pt] (.545,\low) -- (.545,\high);
    \node[anchor=west] at (.57,{(\low+\high)/2}) {$2$};
    \node[font=\normalsize,anchor=south] at (.5,2.85) {(b) Discrete derivatives};
    \node[anchor=north] at (.5,-.17) {prediction coordinate $p_1(x)$};
  \end{scope}
\end{tikzpicture}

%% file: figures/expected-figure.tex
\begin{figure}[t]
  \centering
  \resizebox{\linewidth}{!}{\input{figures/expected-risks-and-derivatives}}
  \caption{Expected Bayes risks and smoothed decision weights for the
    two binary losses in Figure~\ref{fig:smoothing-unsmoothed}.
    The horizontal coordinate is the base probability $q_1(x)$ of
    label $1$. The reported prediction is
    $p(x)=(1-r)q(x)+rz$, where
    $z\sim\operatorname{Unif}(\Delta_2)$.
    Blue solid and orange dashed curves correspond to
    $\ell$ and $\ell'$, respectively.
    (a) The expected Bayes risks remain uniformly $\delta$-close.
    (b) The averaged label-$1$ decision weights are continuous and
    have maximum separation $2\delta/r$ in this example, where
    $\delta\le r$.}
  \label{fig:smoothing-averaged}
\end{figure}

%% file: figures/expected-risks-and-derivatives.tex
\begin{tikzpicture}[font=\small,line cap=round,line join=round,>=Stealth]
  \definecolor{smoothblue}{RGB}{36,95,145}
  \definecolor{smoothorange}{RGB}{185,81,42}
  \tikzset{smoothA/.style={draw=smoothblue,line width=1.35pt},
           smoothB/.style={draw=smoothorange,line width=1.35pt,dash pattern=on 5pt off 3.5pt}}
  \input{figures/smoothing-parameters.tex}

  \begin{scope}[x=6.2cm,y=1.7cm]
    \draw (0,.22) -- (1.02,.22);
    \draw (0,.22) -- (0,2.58);
    \node[rotate=90] at (-.145,1.40) {$\mathbb{E}_z[\underline{L}_\ell(p(x))]$};
    \draw (0,.22) -- (0,.16) node[below] {$0$};
    \draw (1,.22) -- (1,.16) node[below] {$1$};
    \draw (-.012,2.40) -- (.012,2.40);
    \node[left] at (0,2.40) {$0$};
    \foreach \peak/\sty in {\peakA/smoothA,\peakB/smoothB}{
      \pgfmathsetmacro{\leftend}{(\peak-\rad)/(1-\rad)}
      \pgfmathsetmacro{\rightend}{\peak/(1-\rad)}
      \draw[\sty] (0,{2.4+3.1*(\rad/2-\peak)})
        -- (\leftend,{2.4-3.1*\rad/2});
      \draw[\sty,domain=\leftend:\rightend,samples=101,variable=\t]
        plot ({\t},{2.4-3.1*((\peak-(1-\rad)*\t)^2+((1-\rad)*\t+\rad-\peak)^2)/(2*\rad)});
      \draw[\sty] (\rightend,{2.4-3.1*\rad/2})
        -- (1,{2.4+3.1*(\peak-(1-\rad)-\rad/2)});
    }
    \pgfmathsetmacro{\expectedLow}{2.4+3.1*(\peakA-(1-\rad)*.90-\rad/2)}
    \pgfmathsetmacro{\expectedHigh}{2.4+3.1*(\peakB-(1-\rad)*.90-\rad/2)}
    \draw[line width=.55pt] (.865,\expectedLow) -- (.945,\expectedLow);
    \draw[line width=.55pt] (.865,\expectedHigh) -- (.945,\expectedHigh);
    \draw[<->,line width=.6pt] (.927,\expectedLow) -- (.927,\expectedHigh);
    \node[anchor=west] at (.955,{(\expectedLow+\expectedHigh)/2}) {$\delta$};
    \node[font=\normalsize,anchor=south] at (.5,2.85) {(a) Expected Bayes risks};
    \node[anchor=north] at (.5,-.17) {base prediction coordinate $q_1(x)$};
  \end{scope}
  \begin{scope}[shift={(8.2cm,0)},x=6.2cm,y=1.7cm]
    \draw (0,.22) -- (1.02,.22);
    \draw (0,.22) -- (0,2.58);
    \node[rotate=90] at (-.145,1.40) {$\mathbb{E}_z[\Delta_1\ell^{\mathrm{pr}}(p(x))]$};
    \draw (0,.22) -- (0,.16) node[below] {$0$};
    \draw (1,.22) -- (1,.16) node[below] {$1$};
    \draw (-.018,\high) -- (.018,\high) node[left,xshift=-1.7mm] {$1$};
    \draw (-.018,\low) -- (.018,\low) node[left,xshift=-1.7mm] {$-1$};
    \pgfmathsetmacro{\startA}{(\peakA-\rad)/(1-\rad)}
    \pgfmathsetmacro{\endA}{\peakA/(1-\rad)}
    \pgfmathsetmacro{\startB}{(\peakB-\rad)/(1-\rad)}
    \pgfmathsetmacro{\endB}{\peakB/(1-\rad)}
    \draw[smoothA] (0,\high) -- (\startA,\high) -- (\endA,\low) -- (1,\low);
    \draw[smoothB] (0,\high) -- (\startB,\high) -- (\endB,\low) -- (1,\low);
    \pgfmathsetmacro{\gapA}{(\high+\low)/2+((\high-\low)/2)*(2*(\peakA-(1-\rad)*\xMark)/\rad-1)}
    \pgfmathsetmacro{\gapB}{(\high+\low)/2+((\high-\low)/2)*(2*(\peakB-(1-\rad)*\xMark)/\rad-1)}
    \draw[line width=.55pt] ({\xMark-.015},\gapA) -- ({\xMark+.025},\gapA);
    \draw[line width=.55pt] ({\xMark-.015},\gapB) -- ({\xMark+.025},\gapB);
    \draw[<->,line width=.6pt] (\xMark,\gapA) -- (\xMark,\gapB);
    \node[anchor=west] at (.75,1.95) {$2\delta/r$};
    \draw[gray,line width=.5pt] (.74,1.88) -- ({\xMark+.028},{(\gapA+\gapB)/2});
    \node[font=\normalsize,anchor=south] at (.5,2.85) {(b) Smoothed discrete derivatives};
    \node[anchor=north] at (.5,-.17) {base prediction coordinate $q_1(x)$};
  \end{scope}
\end{tikzpicture}

%% file: figures/first_lipschitz.tex
\begin{tikzpicture}[lb figure]
\path[use as bounding box] (-.40,0) rectangle (14.8,7.1);
\draw[lb axis] (.75,1.10) -- (10.10,1.10);
\draw[lb axis] (.75,1.10) -- (.75,6.65);
\node[rotate=90] at (.00,4.00) {Loss};
\begin{scope}[shift={(1.20,1.40)},x=7.80cm,y=4.90cm]
  \draw[lb curve,lbblue,domain=0:1,samples=101]
    plot (\x,{(1-\x)^2});
  \draw[lb curve,lbpurple,domain=0:1,samples=101]
    plot (\x,{\x^2});
  \draw[lb curve,lbred,line width=2.1pt,domain=0:1,samples=101]
    plot (\x,{(\x-.5)^2+.25});
\end{scope}
\node[anchor=west,text=lbblue] at (2.25,5.85) {$\ell^{\rm pr}(p,1)$};
\node[anchor=west,text=lbpurple] at (9.35,6.23) {$\ell^{\rm pr}(p,0)$};
\node[anchor=west,text=lbred] at (9.35,4.07)
  {$\mathbb E_{y\sim\operatorname{Unif}\{0,1\}}\!\left[\ell^{\rm pr}(p,y)\right]$};

\draw[lbgreen,line width=1.2pt,dash pattern=on 5pt off 4pt]
  (1.20,1.40) -- (9.00,1.40);
\fill[lbgreen] (1.20,1.40) circle[radius=2.7pt];
\fill[lbgreen] (9.00,1.40) circle[radius=2.7pt];
\node[anchor=west,text=lbgreen] at (9.35,1.40) {identity benchmark};

\draw[lb bracket,lbred] (5.10,1.40) -- (5.10,2.625);
\draw[lb bracket,lbred] (4.96,1.40) -- (5.24,1.40);
\draw[lb bracket,lbred] (4.96,2.625) -- (5.24,2.625);
\fill[lbred] (5.10,2.625) circle[radius=2.2pt];
\node[anchor=west,text=lbred] at (5.30,1.72) {$\Omega(\varepsilon)$};

\foreach \x/\lab in {1.20/0,5.10/{1/2},9.00/1} {
  \draw[lb axis] (\x,1.02) -- (\x,1.18);
  \node[anchor=north] at (\x,.95) {$\lab$};
}
\node[anchor=north west] at (9.65,.95) {$1- p_0$};
\end{tikzpicture}

%% file: figures/unlearnable.tex
\begin{figure}[htbp]
\centering
\resizebox{.54\linewidth}{!}{%
\begin{tikzpicture}[x=1cm,y=1cm,line cap=round,line join=round,
  every node/.style={font=\small,inner sep=2pt}]
  \definecolor{tieblue}{HTML}{007AFF}
  \definecolor{tiegreen}{HTML}{087B42}
  \path[use as bounding box] (-.70,-.68) rectangle (6.42,6.45);
  \fill[tiegreen!14] (0,0)--(0,6.25)--(3.125,3.125)--cycle;
  \fill[tieblue!13] (0,0)--(3.125,3.125)--(6.25,0)--cycle;
  \draw[black!75,line width=.85pt] (0,6.25)--(0,0)--(6.25,0)--cycle;

  \node at (3.125,-.40) {$p_0$};
  \node at (-.43,3.125) {$p_1$};

  \node[align=center,font=\large,text=tiegreen!70!black] at (1.30,3.125)
    {$\ell(p,0)=1$\\[4pt] $\ell(p,1)=0$};
  \node[align=center,font=\large,text=tieblue!55!black] at (3.125,1.30)
    {$\ell(p,0)=0$\\[4pt] $\ell(p,1)=1$};

  \foreach \pos/\col in {.3125/tieblue,.625/tiegreen,.9375/tiegreen,
                         1.25/tieblue,1.5625/tiegreen}{
    \fill[white] (\pos,\pos) circle[radius=.105];
    \draw[draw=\col!80!black,fill=\col,line width=.4pt]
      (\pos,\pos) circle[radius=.073];
  }
  \foreach \pos/\col in {1.875/tiegreen,2.1875/tieblue,2.5/tieblue,
                         2.8125/tiegreen,3.125/tieblue}{
    \fill[white] (\pos-.107,\pos-.107) rectangle (\pos+.107,\pos+.107);
    \draw[draw=\col!80!black,fill=\col,line width=.4pt]
      (\pos-.070,\pos-.070) rectangle (\pos+.070,\pos+.070);
  }

  \node[anchor=south west] at (3.20,3.35) {$p_0=p_1$};
\end{tikzpicture}

}%
\caption{The simplex $\Delta_3$ in coordinates $(p_0,p_1)$, with $p_2=1-p_0-p_1$ and $\ell(p,2)=0$ throughout.
On $p_0=p_1$, either region's loss vector can be chosen independently at each report while preserving properness.
Circles mark $h_0(x_i)$ and squares mark $h_1(x_i)$.
All marked reports are distinct, so each marker's color can be chosen independently.}
\label{fig:overview-proper-unlearnability}

\end{figure}

%% file: figures/perpendicular_to_slice.tex
\begin{tikzpicture}[lb figure]
\path[use as bounding box] (-.40,-.65) rectangle (13.4,6.95);
\fill[lbredwash] (.65,1.20) rectangle (5.35,6.75);
\draw[lb axis] (.65,1.20) -- (10.40,1.20);
\draw[lb axis] (.65,1.20) -- (.65,6.75);
\node[rotate=90] at (.00,4.00) {Expected loss};
\draw[lb curve,lbgreen] (.85,3.65) -- (10.40,3.65);
\draw[lb curve,lbred] (2.35,1.20) -- (10.40,6.835);

\draw[lb guide] (5.35,1.25) -- (5.35,3.60);
\fill[lbred] (5.35,3.30) circle[radius=2.5pt];
\draw[lb axis] (5.35,1.11) -- (5.35,1.29);
\draw[lb axis] (8.65,1.11) -- (8.65,1.29);
\node[anchor=north] at (5.35,1.00) {$x_i$};
\node[anchor=north] at (8.65,1.00) {$p^*(x_i)$};
\node[anchor=north west] at (10.55,1.00) {$p$};
\node[anchor=west,text=lbgreen] at (10.55,3.65) {action $x_i$};
\node[anchor=west,text=lbred] at (10.55,6.35) {decoy};

\draw[lb bracket,lbred] (8.82,3.65) -- (8.82,5.61);
\draw[lb bracket,lbred] (8.67,3.65) -- (8.97,3.65);
\draw[lb bracket,lbred] (8.67,5.61) -- (8.97,5.61);
\node[anchor=west,text=lbred] at (9.08,4.55) {$\Omega(\varepsilon)$};

\draw[lb bracket] (5.35,.35) -- (8.65,.35);
\draw[lb bracket] (5.35,.23) -- (5.35,.47);
\draw[lb bracket] (8.65,.23) -- (8.65,.47);
\node[anchor=north] at (7.00,.18) {$\Theta(\varepsilon)$};
\end{tikzpicture}

%% file: figures/along_slice.tex
\begin{tikzpicture}[lb figure]
\path[use as bounding box] (-.40,-.65) rectangle (13.4,6.95);
\draw[lb axis] (.65,1.20) -- (12.75,1.20);
\draw[lb axis] (.65,1.20) -- (.65,6.75);
\node[rotate=90] at (.00,4.00) {Expected loss};
\node[anchor=north west] at (12.90,1.00) {$p$};
\draw[lb curve,black,domain=1.45:11.35,samples=151]
  plot (\x,{5.30-.16*(\x-6.40)^2});
\draw[lbgreen,line width=1.8pt] (2.35,2.7432) -- (5.32,5.97456);

\foreach \x in {3.00,5.20,7.40,9.60} {
  \fill[lbgreen] (\x,{5.30-.16*(\x-6.40)^2}) circle[radius=3.3pt];
}
\foreach \x/\lab in {3.00/x_i,5.20/x_j} {
  \draw[lb axis] (\x,1.11) -- (\x,1.29);
  \node[anchor=north] at (\x,1.00) {$\lab$};
}

\draw[lb bracket] (5.35,5.0696) -- (5.35,5.844);
\draw[lb bracket] (5.20,5.0696) -- (5.50,5.0696);
\draw[lb bracket] (5.20,5.844) -- (5.50,5.844);
\node[anchor=west] at (5.60,5.68) {$\Omega(\varepsilon)$};

\draw[lb bracket] (3.00,.35) -- (5.20,.35);
\draw[lb bracket] (3.00,.23) -- (3.00,.47);
\draw[lb bracket] (5.20,.23) -- (5.20,.47);
\node[anchor=north] at (4.10,.18) {$\Theta(\sqrt{\varepsilon})$};
\end{tikzpicture}

%% file: figures/proper_loss_figure.tex
\begin{figure}[H]
  \centering
  \begin{minipage}[t]{.48\linewidth}
    \centering
    {\small\bfseries $\ell_+$ where $h_+$ is correct}\par
    \vspace{2pt}
    \resizebox{\linewidth}{!}{\input{figures/proper_distinguish}}
  \end{minipage}\hfill
  \begin{minipage}[t]{.48\linewidth}
    \centering
    {\small\bfseries $\ell_+$ where $h_+$ is wrong}\par
    \vspace{2pt}
    \resizebox{\linewidth}{!}{\input{figures/proper_tie}}
  \end{minipage}

  \par\smallskip
  \begingroup
    \small
    \renewcommand{\arraystretch}{1.25}
    \setlength{\tabcolsep}{12pt}
    \begin{tabular}{rcc}
      & $h_+$ correct & $h_-$ correct \\
      \hline
      $\ell_+$ & $h_+$ strictly better & Same loss \\
      $\ell_-$ & Same loss & $h_-$ strictly better
    \end{tabular}
  \endgroup

  \caption{The nearest-reference proper-loss construction near a
    context $x_i$. The horizontal axis varies the label distribution
    $p$ along the line through $h_-(x_i)$ and $h_+(x_i)$.
    The solid lower envelope is the Bayes risk.
    Left: the truth is $p^*(x_i)=h_+(x_i)$, and the red, black, and
    green pieces use the references $h_-(x_i)$, $x_i$, and $h_+(x_i)$,
    respectively. The dashed red line is
    $\mathbb E_{y\sim p}[\ell_+(h_-(x_i),y)]$, which exceeds the
    Bayes risk by $\Omega(\varepsilon)$ at the truth.
    Right: the truth is $p^*(x_i)=h_-(x_i)$; both reports are scored
    at the reference $x_i$ and tie. Thus $h_+$ is optimal at every
    context under $\ell_+$. Red and green identify $h_-$ and $h_+$,
    respectively. The table compares their losses under the actual
    truth; $\ell_-$ reverses the roles. Each panel suppresses a common
    affine term and uses schematic drawing scales.}
  \label{fig:overview-proper-losses}
\end{figure}

%% file: figures/proper_distinguish.tex
\begin{tikzpicture}[lb figure]
\path[use as bounding box] (-.40,-.85) rectangle (13.40,6.75);
\draw[lb axis] (.65,1.20) -- (11.30,1.20);
\draw[lb axis] (.65,1.20) -- (.65,6.35);
\node[rotate=90] at (.00,3.90) {Expected loss};
\node[anchor=north west] at (11.35,1.00) {$\Pr[y=1]$};

\draw[lb curve,lbred] (2.15,2.25) -- (4.40,3.30);
\draw[lb curve,black] (4.40,3.30) -- (7.40,3.30);
\draw[lb curve,lbgreen] (7.40,3.30) -- (9.65,2.25);
\draw[lbred,line width=1.4pt,dash pattern=on 5pt off 4pt]
  (4.40,3.30) -- (8.90,5.40);
\node[anchor=west,text=lbred] at (9.08,5.60) {$h_-$};
\node[anchor=west,text=lbgreen] at (9.80,2.25) {$h_+$};

\draw[lb guide] (8.90,1.26) -- (8.90,2.55);
\fill[lbred] (2.90,2.60) circle[radius=2.7pt];
\fill[lbgreen] (8.90,2.60) circle[radius=2.7pt];
\fill[lbred] (8.90,5.40) circle[radius=2.2pt];

\draw[lb bracket,lbred] (9.12,2.60) -- (9.12,5.40);
\draw[lb bracket,lbred] (8.96,2.60) -- (9.28,2.60);
\draw[lb bracket,lbred] (8.96,5.40) -- (9.28,5.40);
\node[anchor=west,text=lbred] at (9.43,4.00) {$\Omega(\varepsilon)$};

\foreach \x in {2.90,5.90,8.90} {
  \draw[lb axis] (\x,1.11) -- (\x,1.29);
}
\node[anchor=north,text=lbred] at (2.90,1.00) {$(h_-(x_i))_1$};
\node[anchor=north] at (5.90,1.00) {$(x_i)_1$};
\node[anchor=north,text=lbgreen] at (8.90,1.00) {$(h_+(x_i))_1$};
\draw[lb bracket] (2.90,.22) -- (8.90,.22);
\draw[lb bracket] (2.90,.10) -- (2.90,.34);
\draw[lb bracket] (8.90,.10) -- (8.90,.34);
\node[anchor=north] at (5.90,.05) {$\Theta(\sqrt{\varepsilon})$};
\end{tikzpicture}

%% file: figures/proper_tie.tex
\begin{tikzpicture}[lb figure]
\path[use as bounding box] (-.40,-.85) rectangle (13.40,6.75);
\draw[lb axis] (.65,1.20) -- (11.30,1.20);
\draw[lb axis] (.65,1.20) -- (.65,6.35);
\node[rotate=90] at (.00,3.90) {Expected loss};
\node[anchor=north west] at (11.35,1.00) {$\Pr[y=1]$};

\draw[lb curve,black] (2.15,3.30) -- (9.65,3.30);
\node at (5.90,4.15) {both reports scored at $x_i$};
\draw[lb guide] (2.90,1.26) -- (2.90,3.25);
\fill[lbred] (2.90,3.30) circle[radius=2.7pt];
\fill[lbgreen] (8.90,3.30) circle[radius=2.7pt];

\foreach \x in {2.90,5.90,8.90} {
  \draw[lb axis] (\x,1.11) -- (\x,1.29);
}
\node[anchor=north,text=lbred] at (2.90,1.00) {$(h_-(x_i))_1$};
\node[anchor=north] at (5.90,1.00) {$(x_i)_1$};
\node[anchor=north,text=lbgreen] at (8.90,1.00) {$(h_+(x_i))_1$};
\draw[lb bracket] (2.90,.22) -- (8.90,.22);
\draw[lb bracket] (2.90,.10) -- (2.90,.34);
\draw[lb bracket] (8.90,.10) -- (8.90,.34);
\node[anchor=north] at (5.90,.05) {$\Theta(\sqrt{\varepsilon})$};
\end{tikzpicture}

%% file: sections/02-preliminaries.tex
\section{Preliminaries}
\label{sec:preliminaries}
In this section, we establish the calibration and multiaccuracy
conditions that suffice for omniprediction. We first recall the
Loss OI reduction (Section~\ref{sec:omniprediction-loss-oi}), then
express Decision OI as weighted calibration
(Section~\ref{sec:decision-oi-calibration}) and relate its weights
to the geometry of Bayes risks
(Section~\ref{sec:bayes-risk-geometry}). We conclude with the
multiaccuracy formulation of Hypothesis OI
(Section~\ref{sec:hypothesis-oi-ma}).

\paragraph{Prediction model.}
We consider a multi-class prediction setting.\newline
For $K\ge2$, let $\cY=\{0,\ldots,K-1\}$ be the label set and write
\[
  \Delta_K
  :=\left\{p\in\R_{\ge0}^K:\sum_{y=0}^{K-1}p_y=1\right\}.
\]
Let $e_y$ be the unit vector corresponding to label $y$.
We work with a distribution $\cD$ on $\cX\times\cY$, where $\cX$
is the context space, and write $p^*(x)=\E[e_y\mid x]$ for the true
conditional label distribution.

A predictor reports a probability vector $p(x)\in\Delta_K$ at
context $x$, possibly at random.\footnote{Formally, a randomized
predictor maps $\cX$ to the space $\Delta(\Delta_K)$ of probability
distributions on $\Delta_K$; $p(x)$ denotes the reported vector.}
All expectations include prediction randomness, which is independent
of the label conditional on $x$.

Let $\cA$ be an action space and let
$\cH\subseteq\cA^\cX$ be a nonempty class of benchmark decision rules.
Actions need not be discrete. For the Lipschitz and proper losses below,
we take $\cA=\Delta_K$, so an action can itself be viewed as a
prediction of the conditional label probabilities.
For each loss $\ell:\cA\times\cY\to[-1,1]$ considered, we fix a
measurable \emph{best response}
\[
  \mathrm{BR}_\ell(p)
  \in\argmin_{a\in\cA}
  \E_{y\sim p}\bigl[\ell(a,y)\bigr],
  \qquad p\in\Delta_K.
\]

Throughout, $O_K(\cdot)$, $\Omega_K(\cdot)$, and $\Theta_K(\cdot)$
hide factors depending only on $K$, and $\widetilde O_K(\cdot)$
additionally hides polylogarithmic factors.

\subsection{Omniprediction and Loss OI}
\label{sec:omniprediction-loss-oi}
Omniprediction asks for a single predictor whose best-response
post-processing competes with every benchmark, simultaneously for all
losses in a class. We consider classes of bounded losses
$\cL\subseteq\{\ell:\cA\times\cY\to[-1,1]\}$.

\begin{definition}[Omnipredictor]
\label{def:omnipredictor}
The omniprediction error of $p$ is
\[
  \OmniReg_{\cL,\cH;\cD}(p)
  :=\sup_{\ell\in\cL,\,h\in\cH}
  \E_{(x,y)\sim\cD}
  \bigl[
    \ell(\mathrm{BR}_\ell(p(x)),y)-\ell(h(x),y)
  \bigr].
\]
A predictor $p$ is an $\eps$-omnipredictor for $(\cL,\cH)$ under $\cD$
if $\OmniReg_{\cL,\cH;\cD}(p)\le\eps$.
\end{definition}
We omit $\cD$ from the notation when it is fixed and clear from context.

\paragraph{Notable loss classes.}
We use the following classes of $[-1,1]$-valued losses.
\begin{itemize}
  \item $\cL_{\mathrm{All}}$ consists of all bounded decision losses
  admitting best responses as above, allowing arbitrary action spaces.
  We use this class in discussing Decision OI.
  \item $\cL_{\mathrm{Lip}}$ consists of losses on
  $\Delta_K\times\cY$ that are $1$-Lipschitz in the action with
  respect to the Euclidean norm,\footnote{Using the $\ell_1$ or
  $\ell_\infty$ norm instead changes only $K$-dependent constants
  in our bounds.}
  \[
    |\ell(a,y)-\ell(a',y)|\le\|a-a'\|_2
    \qquad(a,a'\in\Delta_K,\ y\in\cY).
  \]
  \item $\cL_{\mathrm{prop}}$ consists of proper losses on
  $\Delta_K\times\cY$, meaning that
  \[
    \E_{y\sim p}\bigl[\ell(p,y)\bigr]
    \le
    \E_{y\sim p}\bigl[\ell(a,y)\bigr]
    \qquad(a,p\in\Delta_K).
  \]
  The minimizing action need not be unique.
\end{itemize}

\paragraph{Loss Outcome Indistinguishability.}
Loss OI~\citep{gopalanetal2023loss} applies Outcome
Indistinguishability~\citep{dwork2021outcome} to omniprediction.
As discussed in the introduction, the selected action has no larger
expected loss than any benchmark under the predictor's own label
distribution. The two Loss OI conditions transfer this comparison
to the true distribution.

For an example $(x,y)\sim\cD$, the \emph{real world} evaluates losses
using the observed label $y$. The \emph{modeled world} instead uses
a label $\widetilde y\sim p(x)$.

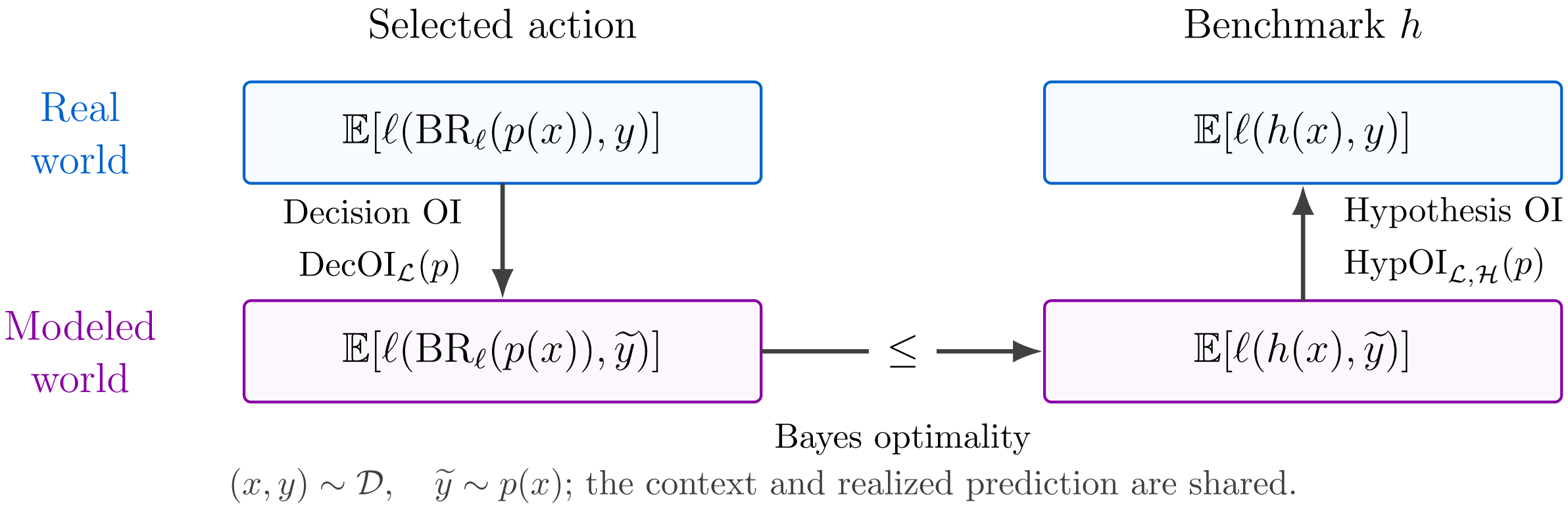
\begin{figure}[htbp]
  \centering
  \input{figures/modeled-world-transfer}
  \caption{The Loss OI reduction~\citep{gopalanetal2023loss}.
  Decision OI transfers the selected action's expected loss to the
  modeled world, where best-response optimality gives the comparison
  with the benchmark. Hypothesis OI transfers the benchmark's loss
  back to the real world. The two transfers incur the indicated
  additive errors.}
  \label{fig:modeled-transfer}
\end{figure}

Loss OI consists of two conditions. \emph{Decision OI} compares the
expected loss of the selected action $\mathrm{BR}_\ell(p(x))$ in the
two worlds, with error
\[
  \operatorname{DecOI}_{\cL}(p)
  :=\sup_{\ell\in\cL}
  \Bigl|
    \E_{\substack{(x,y)\sim\cD\\\widetilde y\sim p(x)}}
    \bigl[
      \ell(\mathrm{BR}_\ell(p(x)),y)
      -\ell(\mathrm{BR}_\ell(p(x)),\widetilde y)
    \bigr]
  \Bigr|.
\]
\emph{Hypothesis OI} makes the same comparison for each benchmark
action $h(x)$, with error
\[
  \HypOI_{\cL,\cH}(p)
  :=\sup_{\ell\in\cL,\,h\in\cH}
  \Bigl|
    \E_{\substack{(x,y)\sim\cD\\\widetilde y\sim p(x)}}
    \bigl[\ell(h(x),y)-\ell(h(x),\widetilde y)\bigr]
  \Bigr|.
\]
In the modeled world, $\mathrm{BR}_\ell(p(x))$ has no larger expected
loss than any benchmark action $h(x)$.
Decision OI transfers the selected action's loss to this world, and
Hypothesis OI transfers the benchmark's loss back.
The resulting comparison in the real world gives the omniprediction
guarantee, as shown in Figure~\ref{fig:modeled-transfer}.

\begin{theorem}[Loss OI reduction~\citep{gopalanetal2023loss}]
\label{thm:omni-reduction}
For every predictor $p$,
\[
  \OmniReg_{\cL,\cH}(p)
  \le
  \operatorname{DecOI}_{\cL}(p)
  +\HypOI_{\cL,\cH}(p).
\]
\end{theorem}

\begin{proof}
For any $\ell\in\cL$ and $h\in\cH$, with $\widetilde y\sim p(x)$,
\begin{align*}
  &\E\bigl[
    \ell(\mathrm{BR}_\ell(p(x)),y)-\ell(h(x),y)
  \bigr]\\
  ={}&
  \underbrace{
    \E\bigl[
      \ell(\mathrm{BR}_\ell(p(x)),y)
      -\ell(\mathrm{BR}_\ell(p(x)),\widetilde y)
    \bigr]
  }_{\le\operatorname{DecOI}_{\cL}(p)}\\
  &+
  \underbrace{
    \E\bigl[
      \ell(\mathrm{BR}_\ell(p(x)),\widetilde y)
      -\ell(h(x),\widetilde y)
    \bigr]
  }_{\le0\text{ by best-response optimality}}\\
  &+
  \underbrace{
    \E\bigl[
      \ell(h(x),\widetilde y)-\ell(h(x),y)
    \bigr]
  }_{\le\HypOI_{\cL,\cH}(p)}.
\end{align*}
Best-response optimality holds for each context and reported
prediction. Taking the supremum over $\ell$ and $h$ proves the claim.
\end{proof}

\subsection{Decision OI and proper calibration}
\label{sec:decision-oi-calibration}

Loss OI compares an action's expected loss under two label
distributions. For a fixed action $a$, moving probability from
label $0$ to label $y$ changes its expected loss at rate
$\ell(a,y)-\ell(a,0)$. We collect these differences in the
\emph{discrete derivative}
\[
  \Delta\ell(a)
  :=\bigl(\ell(a,y)-\ell(a,0)\bigr)_{y=0}^{K-1}.
\]
We write $\Delta_y\ell(a)$ for coordinate $y$, so
$\Delta_0\ell(a)=0$ and $\Delta\ell(a)\in[-2,2]^K$.

For Decision OI, the action is selected from the prediction.
We incorporate this choice into the \emph{properized loss}
\[
  \ell^{\mathrm{pr}}(p,y)
  :=\ell(\mathrm{BR}_\ell(p),y).
\]

\begin{lemma}[Decision OI as weighted calibration]
\label{lem:decision-residual}
For every bounded loss class $\cL$ and predictor $p$,
\begin{equation}
\label{eq:decision-residual}
  \operatorname{DecOI}_{\cL}(p)
  =\sup_{\ell\in\cL}
  \Bigl|
    \E_{(x,y)\sim\cD}
    \bigl[
      \langle\Delta\ell^{\mathrm{pr}}(p(x)),e_y-p(x)\rangle
    \bigr]
  \Bigr|.
\end{equation}
Every properized loss $\ell^{\mathrm{pr}}$ is proper.
\end{lemma}

The functions $p\mapsto\Delta\ell^{\mathrm{pr}}(p)$ are the
\emph{decision weights}. The lemma identifies each expected weighted
residual with the loss discrepancy tested by Decision OI. Since every
properized loss is proper, controlling these tests for all bounded
proper losses controls Decision OI for every bounded decision loss.
This is the multiclass extension~\citep{hutianyang2026} of the binary
Loss OI and proper-calibration representations~\citep{gopalanetal2023loss,okoroaforetal2025}.

\begin{proof}
For an action $a$ and label distribution $p\in\Delta_K$, the expected
loss is affine in $p$,
\begin{equation}
\label{eq:affine-expected-loss}
  \E_{y\sim p}\bigl[\ell(a,y)\bigr]
  =\ell(a,0)+\sum_{y=1}^{K-1}p_y\bigl(\ell(a,y)-\ell(a,0)\bigr)
  =\ell(a,0)+\langle\Delta\ell(a),p\rangle.
\end{equation}
Consequently,
\begin{equation}
\label{eq:loss-residual}
\begin{aligned}
  \ell(a,y)-\E_{\widetilde y\sim p}\bigl[\ell(a,\widetilde y)\bigr]
  &=\langle\ell(a,\cdot),e_y-p\rangle\\
  &=\langle\Delta\ell(a),e_y-p\rangle.
\end{aligned}
\end{equation}
Subtracting the label-$0$ loss from every coordinate leaves the inner
product unchanged because the coordinates of $e_y-p$ sum to zero.
For the selected action,
$\Delta\ell(\mathrm{BR}_\ell(p(x)))=\Delta\ell^{\mathrm{pr}}(p(x))$.
Taking expectations and the supremum over $\ell$ gives
\eqref{eq:decision-residual}.

The properized loss is proper because, for all $p,p'\in\Delta_K$,
\[
  \E_{y\sim p}\bigl[\ell^{\mathrm{pr}}(p,y)\bigr]
  =\min_{a\in\cA}\E_{y\sim p}\bigl[\ell(a,y)\bigr]
  \le\E_{y\sim p}\bigl[\ell^{\mathrm{pr}}(p',y)\bigr].
\]
\end{proof}

\begin{definition}[Proper calibration]
\label{def:proper-calibration}
The proper-calibration error is
\[
  \operatorname{PCal}_K(p)
  :=\sup_{\ell\in\cL_{\mathrm{prop}}}
  \Bigl|
    \E_{(x,y)\sim\cD}
    \bigl[\langle\Delta\ell(p(x)),e_y-p(x)\rangle\bigr]
  \Bigr|.
\]
\end{definition}
For $K=2$, this is the proper-calibration error of
\citet{okoroaforetal2025}, identifying a prediction with its
coordinate $p_1(x)$.

For comparison, the usual $\ell_1$ expected calibration error averages
the magnitude of the mean residual conditional on the realized
prediction. Equivalently, it allows every bounded measurable weight
depending on that prediction,
\[
\begin{aligned}
  \operatorname{ECE}_1(p)
  &:=\E\Bigl[
    \bigl\|\E[e_y-p(x)\mid p(x)]\bigr\|_1
  \Bigr]\\
  &=\sup_{w:\Delta_K\to[-1,1]^K}
  \Bigl|
    \E_{(x,y)\sim\cD}
    \bigl[\langle w(p(x)),e_y-p(x)\rangle\bigr]
  \Bigr|.
\end{aligned}
\]
The second expression follows by taking each coordinate of $w$ to be
the sign of the corresponding conditional mean residual.

\begin{proposition}[Decision OI and calibration]
\label{prop:proper-calibration}
For every bounded loss class $\cL$ and predictor $p$,
\[
  \operatorname{DecOI}_{\cL}(p)
  \le\operatorname{DecOI}_{\cL_{\mathrm{All}}}(p)
  =\operatorname{PCal}_K(p)
  \le\operatorname{ECE}_1(p).
\]
\end{proposition}

\begin{proof}
The first inequality follows from inclusion of the loss classes.
Every properized loss belongs to $\cL_{\mathrm{prop}}$, so
Lemma~\ref{lem:decision-residual} gives
$\operatorname{DecOI}_{\cL_{\mathrm{All}}}(p)
\le\operatorname{PCal}_K(p)$.

For the reverse inequality, a strictly proper perturbation removes
any dependence on the choice among tied best responses.
For $\ell\in\cL_{\mathrm{prop}}$, the perturbation
\[
  \ell_\eta(a,y)
  :=(1-\eta)\ell(a,y)+\frac{\eta}{2}\|a-e_y\|_2^2,
  \qquad 0<\eta<1
\]
remains $[-1,1]$-valued and satisfies
\[
\begin{aligned}
  &\E_{y\sim p'}\bigl[\ell_\eta(a,y)-\ell_\eta(p',y)\bigr]\\
  &\quad=(1-\eta)\E_{y\sim p'}\bigl[\ell(a,y)-\ell(p',y)\bigr]
       +\frac{\eta}{2}\|a-p'\|_2^2
  \ge\frac{\eta}{2}\|a-p'\|_2^2.
\end{aligned}
\]
Its unique best response to $p'$ is therefore $p'$.
The proper-calibration test for $\ell_\eta$ is consequently one of
the tests in $\operatorname{DecOI}_{\cL_{\mathrm{All}}}(p)$.
Letting $\eta$ tend to zero gives the same bound for $\ell$.
Taking the supremum over $\ell\in\cL_{\mathrm{prop}}$ proves the
reverse inequality.

Finally, subtracting the label-$0$ loss does not change the residual
inner product,
\[
  \langle\Delta\ell(p(x)),e_y-p(x)\rangle
  =\langle\ell(p(x),\cdot),e_y-p(x)\rangle.
\]
The loss vector $\ell(p(x),\cdot)$ lies in $[-1,1]^K$, so it is an
allowed weight in the definition of $\operatorname{ECE}_1(p)$.
Thus $\operatorname{PCal}_K(p)\le\operatorname{ECE}_1(p)$.
\end{proof}

Proper calibration restricts the tests in expected calibration error
to weights supplied by proper losses.

\subsection{Geometry of the decision weights}
\label{sec:bayes-risk-geometry}

The decision weights come from actions that minimize expected loss
at the prediction. We study their structure by comparing each action's
expected loss with the minimum attainable loss as the label
distribution varies.

Here $p\in\Delta_K$ is the prediction, while $p'\in\Delta_K$ is the
label distribution under which the selected action is evaluated.
For $p=p(x)$, the modeled loss uses $p'=p(x)$ and the real loss
uses $p'=p^*(x)$.

\begin{figure}[htbp]
  \centering
  \input{figures/binary-loss-geometry}
  \caption{Decision weights for binary Brier loss.
  Each action determines an affine expected-loss function of the
  label probability $p'_1$. The Bayes risk is their lower envelope.
  At prediction $p$, the selected action $a_\star=\mathrm{BR}_\ell(p)$
  gives a line that touches the Bayes risk at $p_1$ and has slope
  $\Delta_1\ell^{\mathrm{pr}}(p)$.}
  \label{fig:binary-loss-geometry-delta}
\end{figure}
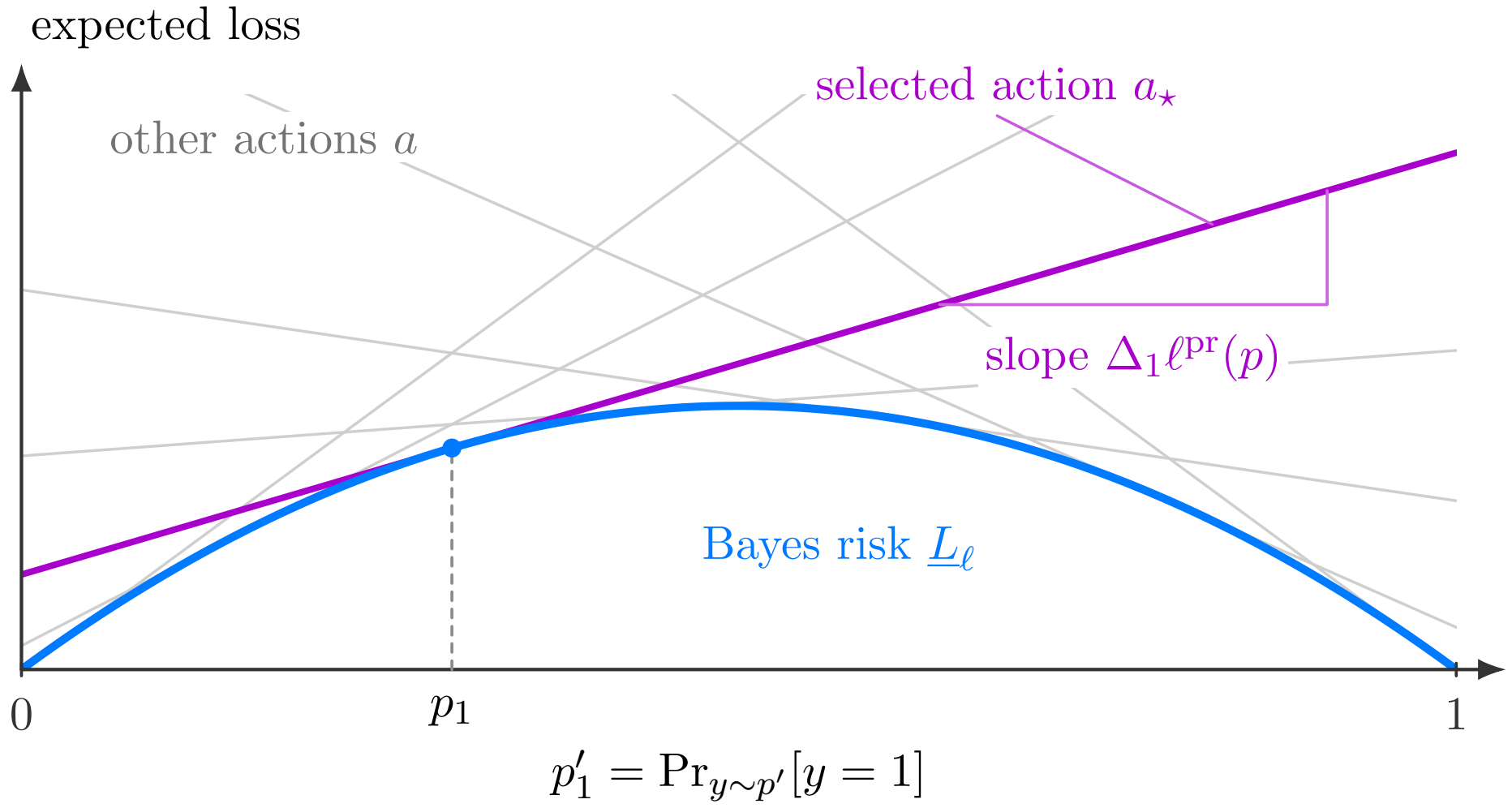

Each action determines an affine expected-loss function of $p'$,
as in~\eqref{eq:affine-expected-loss}. The \emph{Bayes risk} is the
smallest expected loss attainable at each label distribution,
\[
  \underline{L}_\ell(p')
  :=\min_{a\in\cA}\E_{y\sim p'}\bigl[\ell(a,y)\bigr]
  =\E_{y\sim p'}\bigl[\ell^{\mathrm{pr}}(p',y)\bigr].
\]
Its graph is therefore the lower envelope of these affine functions.
The action selected at prediction $p$ has expected loss
\begin{equation}
\label{eq:selected-expected-loss}
  \E_{y\sim p'}\bigl[\ell^{\mathrm{pr}}(p,y)\bigr]
  =\underline{L}_\ell(p)
    +\langle\Delta\ell^{\mathrm{pr}}(p),p'-p\rangle.
\end{equation}
The coefficients $\Delta\ell^{\mathrm{pr}}(p)$ in this affine function
are precisely the decision weights in~\eqref{eq:decision-residual}.
At $p'=p$, the action is optimal, so the function touches the Bayes
risk. It lies on or above the Bayes risk everywhere else, because the
risk is the minimum over actions~\citep{gneiting2007strictly}.
Figure~\ref{fig:binary-loss-geometry-delta} illustrates the binary case.

\begin{lemma}[Bayes risk and decision weights]
\label{lem:bayes-risk-delta}
The Bayes risk $\underline{L}_\ell$ is concave and satisfies
\[
  |\underline{L}_\ell(p)|\le1,
  \qquad
  |\underline{L}_\ell(p')-\underline{L}_\ell(p)|\le\|p'-p\|_1
  \qquad(p,p'\in\Delta_K).
\]
Moreover,
\begin{equation}
\label{eq:bayes-risk-support}
  \underline{L}_\ell(p')
  \le\underline{L}_\ell(p)
  +\langle\Delta\ell^{\mathrm{pr}}(p),p'-p\rangle.
\end{equation}
Thus $\Delta\ell^{\mathrm{pr}}(p)$ is a supergradient of the Bayes
risk at $p$.
\end{lemma}

\begin{proof}
The minimum of affine functions is concave, and expected losses lie in
$[-1,1]$. The action selected at $p$ remains available at $p'$, so
$\underline{L}_\ell(p')\le
\E_{y\sim p'}[\ell^{\mathrm{pr}}(p,y)]$.
Together with~\eqref{eq:selected-expected-loss}, this gives the
claimed inequality. The Lipschitz bound follows by expressing
the same increment using the original loss vector,
\[
  \underline{L}_\ell(p')-\underline{L}_\ell(p)
  \le\langle\ell^{\mathrm{pr}}(p,\cdot),p'-p\rangle
  \le\|p'-p\|_1,
\]
since $\ell^{\mathrm{pr}}(p,\cdot)\in[-1,1]^K$.
Interchanging $p$ and $p'$ proves the claim.
\end{proof}

When $K=2$, the slope $\Delta_1\ell^{\mathrm{pr}}(p)$ is
nonincreasing in $p_1$, since it is a selected supergradient of a
concave function on an interval. This recovers the threshold structure
used by~\citet{okoroaforetal2025}.

The concavity and Lipschitz bounds control the size of covers of the
Bayes risks. Averaging over nearby predictions transfers these
approximations to the averaged decision weights, giving the finite
test families used by the decision learner in
Section~\ref{sec:decision-construction}.

\subsection{Hypothesis OI as multiaccuracy}
\label{sec:hypothesis-oi-ma}

For a loss $\ell$ and benchmark $h$, the action $h(x)$ is fixed by the
context. Applying~\eqref{eq:loss-residual} to this action gives
\[
  \ell(h(x),y)
  -\E_{\widetilde y\sim p(x)}\bigl[\ell(h(x),\widetilde y)\bigr]
  =\langle\Delta\ell(h(x)),e_y-p(x)\rangle.
\]
The loss and benchmark determine the context-dependent test
$x\mapsto\Delta\ell(h(x))$. We collect these tests in the class
\[
  \Delta\cL\circ\cH
  :=\{x\mapsto\Delta\ell(h(x)):\ell\in\cL,\ h\in\cH\}.
\]
Each test takes values in $[-2,2]^K$.
For a class $\cG$ of maps $\cX\to[-2,2]^K$, the multiaccuracy error is
\[
  \MA_{\cG}(p)
  :=\sup_{g\in\cG}
  \Bigl|
    \E_{(x,y)\sim\cD}
    \bigl[\langle g(x),e_y-p(x)\rangle\bigr]
  \Bigr|.
\]
Hypothesis OI therefore requires multiaccuracy against every test
induced by a loss and a benchmark,
\begin{equation}
\label{eq:hypothesis-ma}
  \HypOI_{\cL,\cH}(p)
  =\MA_{\Delta\cL\circ\cH}(p).
\end{equation}
Together with Theorem~\ref{thm:omni-reduction} and
Proposition~\ref{prop:proper-calibration}, this yields
\begin{equation}
\label{eq:omni-pcal-ma}
  \OmniReg_{\cL,\cH}(p)
  \le\operatorname{PCal}_K(p)
  +\MA_{\Delta\cL\circ\cH}(p).
\end{equation}
The bound separates the universal proper-calibration requirement from
the multiaccuracy requirement associated with $\cL$ and $\cH$.
In the next section, we control both by combining learners for the
two test families.

%% file: figures/modeled-world-transfer.tex
\begingroup
\begin{tikzpicture}[
  x=1cm,y=1cm,
  >=Latex,line cap=round,line join=round,
  every node/.style={font=\fontsize{12}{15}\selectfont,inner sep=2pt},
  risk/.style={
    rounded corners=2pt,line width=.8pt,
    minimum width=5.20cm,minimum height=1.02cm,
    inner xsep=9pt,inner ysep=6pt,align=center
  },
  real risk/.style={risk,draw=lbblue!80!black,fill=lbblue!3},
  modeled risk/.style={risk,draw=lbpurple!80!black,fill=lbpurple!3},
  transfer/.style={->,draw=black!75,line width=1.25pt},
  step label/.style={font=\small,align=center},
  world/.style={align=center,font=\fontsize{12}{15}\selectfont}
]
  \path[use as bounding box] (0,-.05) rectangle (16.45,5.05);

  \node at (5.60,4.75) {Selected action};
  \node at (13.65,4.75) {Benchmark $h$};

  \node[world,text=lbblue!80!black] at (1.35,3.65) {Real\\world};
  \node[world,text=lbpurple!80!black] at (1.35,1.45) {Modeled\\world};

  \node[real risk] (real-selected) at (5.60,3.65)
    {$\displaystyle\mathbb E\!\left[\ell\!\left(\mathrm{BR}_\ell(p(x)),y\right)\right]$};
  \node[real risk] (real-benchmark) at (13.65,3.65)
    {$\displaystyle\mathbb E\!\left[\ell\!\left(h(x),y\right)\right]$};
  \node[modeled risk] (modeled-selected) at (5.60,1.45)
    {$\displaystyle\mathbb E\!\left[\ell\!\left(\mathrm{BR}_\ell(p(x)),\widetilde y\right)\right]$};
  \node[modeled risk] (modeled-benchmark) at (13.65,1.45)
    {$\displaystyle\mathbb E\!\left[\ell\!\left(h(x),\widetilde y\right)\right]$};

  \draw[transfer] (real-selected.south) --
    node[midway,left=9pt,step label,align=right]
      {Decision OI\\[3pt]$\operatorname{DecOI}_{\cL}(p)$}
    (modeled-selected.north);

  \draw[transfer] (modeled-selected.east) --
    node[midway,fill=white,inner xsep=5pt,font=\large] {$\leq$}
    node[midway,below=18pt,step label] {Bayes optimality}
    (modeled-benchmark.west);

  \draw[transfer] (modeled-benchmark.north) --
    node[midway,right=9pt,step label,align=left]
      {Hypothesis OI\\[3pt]$\operatorname{HypOI}_{\cL,\cH}(p)$}
    (real-benchmark.south);

  \node[font=\fontsize{10}{12}\selectfont,text=black!75] at (8.225,.10)
    {$(x,y)\sim\cD,\quad\widetilde y\sim p(x)$; the context and realized prediction are shared.};
\end{tikzpicture}
\endgroup

%% file: figures/binary-loss-geometry.tex
\begin{tikzpicture}[
  >=Latex,
  x=11.7cm,
  y=8.6cm,
  line cap=round,
  line join=round,
  every node/.style={font=\normalsize,inner sep=2pt}
]
  \def\pstar{0.30}

  \begin{scope}
    \clip (0,0) rectangle (1,0.545);
    \foreach \r in {0,0.15,0.45,0.60,0.80,1} {
      \draw[black!19,line width=.65pt,domain=0:1,samples=2,variable=\q]
        plot ({\q},{\r*\r+\q*(1-2*\r)});
    }
    \draw[lbpurple,line width=1.5pt,domain=0:1,samples=2,variable=\q]
      plot ({\q},{\pstar*\pstar+\q*(1-2*\pstar)});
    \draw[lbblue,line width=1.9pt,domain=0:1,samples=120,smooth,variable=\q]
      plot ({\q},{\q*(1-\q)});
  \end{scope}

  \draw[->,black!80,line width=.8pt] (0,0) -- (1.035,0);
  \draw[->,black!80,line width=.8pt] (0,0) -- (0,.575);
  \node[anchor=south west] at (0,.58) {expected loss};
  \node[anchor=north] at (.5,-.067)
    {$p'_1=\Pr_{y\sim p'}[y=1]$};
  \foreach \q in {0,1} {
    \draw[black!80,line width=.7pt] (\q,.006) -- (\q,-.006)
      node[below=3pt] {$\q$};
  }

  \draw[black!45,line width=.7pt,dash pattern=on 2pt off 2pt]
    (\pstar,0) -- (\pstar,{\pstar*(1-\pstar)});
  \node[below=4pt] at (\pstar,0) {$p_1$};
  \fill[lbblue] (\pstar,{\pstar*(1-\pstar)}) circle[radius=2.2pt];

  \node[black!55,anchor=west,fill=white] at (.055,.505)
    {other actions $a$};
  \node[lbpurple,anchor=south,fill=white] (selected) at (.68,.525)
    {selected action $a_\star$};
  \draw[lbpurple!65,line width=.65pt]
    (selected.south) -- (.83,{\pstar*\pstar+.83*(1-2*\pstar)});
  \node[lbblue,anchor=center] at (.57,.115)
    {Bayes risk $\underline L_\ell$};

  \draw[lbpurple!60,line width=.7pt]
    (.64,{\pstar*\pstar+.64*(1-2*\pstar)})
    -- (.91,{\pstar*\pstar+.64*(1-2*\pstar)})
    -- (.91,{\pstar*\pstar+.91*(1-2*\pstar)});
  \node[lbpurple,anchor=north,fill=white,inner sep=1.5pt]
    at (.775,.325) {slope $\Delta_1\ell^{\mathrm{pr}}(p)$};
\end{tikzpicture}

%% file: sections/03upper.tex
\section{Upper bounds}
\label{sec:upper-bounds}

We first state our upper bound for Lipschitz omniprediction
and a general reduction for bounded losses in
Section~\ref{sec:headline-results}.
Sections~\ref{sec:smoothing} and~\ref{sec:prediction-algorithm}
then introduce smoothed decision weights and an algorithm
for jointly controlling Decision OI and Hypothesis OI.
Section~\ref{sec:decision-construction} analyzes the decision
weights using covers and chaining.
We next treat the hypothesis tests for Lipschitz losses,
extend the result to infinite benchmark classes, and give
the GLM application.
Finally, Section~\ref{sec:population} converts the online
guarantees to expected population OI.

\subsection{Main results}\label{sec:headline-results}
\begin{theorem}[Omniprediction for all Lipschitz Losses]\label{thm:upper}
Fix $K\ge2$, $0<\varepsilon<1$, and a class $\cH$ of $N$ hypotheses
$\cX\to\Delta_K$. There is an algorithm that uses
\[
 \widetilde{O}_K\!\left(
 \varepsilon^{-\max\{K-1,(K+2)/2\}}
 +\frac{\log(2N)}{\varepsilon^2}\right)
\]
independent samples from any distribution $\cD$ and returns a predictor $p$ with
\[
 \mathbb{E}\bigl[\OmniReg_{\cL_{\mathrm{Lip}},\cH}(p)\bigr]\le\varepsilon.
\]
For $0<\delta<1$, replacing $\log(2N)$ by $\log(2N/\delta)$ in the sample bound gives an $\varepsilon$-omnipredictor with probability at least $1-\delta$ over training.
\end{theorem}

For $K=2$, we recover the known $1/\varepsilon^2$ dependence on accuracy for binary omniprediction, up to logarithmic factors \cite{okoroaforetal2025}.
The first term grows as $\varepsilon^{-5/2}$ with three labels and as $\varepsilon^{-(K-1)}$ with $K\ge4$ labels, again up to logarithmic factors. 

For fixed $K$, this upper bound and
Theorem~\ref{thm:finite-class-lower-bound} determine the minimax
sample complexity for expected omniprediction error, up to logarithmic factors. The worst case ranges over context spaces,
benchmark classes of size $N$, and data distributions. The first term is necessary even for the identity benchmark;
the dependence on $N$ already arises for a single loss.
Section~\ref{sec:fat-shattering} extends Theorem~\ref{thm:upper} to infinite classes, replacing $\log(2N)$ by the fat-shattering dimension of $\cH$ at scale $c_K\eps$ (Theorem~\ref{thm:upper-fat}). In the worst case, this dependence cannot be improved beyond logarithmic factors; for classes of $\{e_0,e_1\}$-valued hypotheses, it is tight for every class.

The first $\eps^{- \max\{K-1, (K+2)/ 2\}}$ term in Theorem~\ref{thm:upper} comes from the decision learner of Section~\ref{sec:decision-construction}, whose regret bound (Lemma~\ref{lem:decision-regret}) controls Decision OI simultaneously for all bounded losses, $\operatorname{DecOI}_{\cL_{\mathrm{All}}}$. This part of the guarantee is therefore the same for every bounded loss class $\cL$.
The additional sample requirement comes from learning the
hypothesis-test class
\[
 \Delta\cL\circ\cH
 =\{x\mapsto\Delta\ell(h(x)):\ell\in\cL,\ h\in\cH\}
\]
from Section~\ref{sec:hypothesis-oi-ma}.
We use an online learner whose accumulated correlation competes
with the largest absolute accumulated correlation of any fixed
test in this class. Write $\Reg_{\Delta\cL\circ\cH}(n)$ %
for its
expected total regret, as defined in
Definition~\ref{def:hypothesis-learner}.

\begin{theorem}[General bounded losses]\label{thm:general-accuracy}
Let $\cL$ be a class of bounded losses. Suppose an online learner for
$\Delta\cL\circ\cH$ has expected total regret
$\Reg_{\Delta\cL\circ\cH}(n)$ as defined in
Definition~\ref{def:hypothesis-learner}.

There are constants $0<c_K\le1/2$ and $C_K>0$ such that the following
holds for every $0<\varepsilon<1$. Run
Algorithm~\ref{alg:omnipredictor} with smoothing width
$r=c_K\varepsilon$, the decision learner of
Algorithm~\ref{alg:decision-learner}, and the given hypothesis learner.
Using $n$ independent examples from any distribution $\cD$, it returns
a predictor $p$ satisfying
\[
 \mathbb{E}\bigl[\OmniReg_{\cL,\cH}(p)\bigr]\le\varepsilon
\]
whenever
\[
 n\ge C_K\varepsilon^{-\max\{K-1,(K+2)/2\}}\log^2(2/\varepsilon),
 \qquad \frac{\Reg_{\Delta\cL\circ\cH}(n)}{n}\le c_K\varepsilon.
\]
\end{theorem}

\subsection{Smoothed decision weights}\label{sec:oi-and-bayes}
\label{sec:combination}\label{sec:smoothing}

Following the approach outlined in Section~\ref{sec:technical-overview}, we fix the
reporting rule before learning. The learner chooses a base prediction $q(x)$,
but reports
\begin{equation}\label{eq:uniform-report}
  p(x)=(1-r)q(x)+rz,
  \qquad z\sim\operatorname{Unif}(\Delta_K),
\end{equation}
with fresh $z$ independent of the example and base prediction. Define
\begin{equation}\label{eq:averaged-weight}
  w_{\ell,r}(q)
  :=\E_z\!\left[\Delta\ell^{\rm pr}((1-r)q+rz)\right].
\end{equation}
We first record the two stability properties used to construct covers and
choose base predictions. We then show that controlling correlations with
these averaged weights and the original hypothesis tests at $q$ controls
the two OI errors at the reported prediction, with only $O(r)$ additional
error. Throughout, $0<r\le1/2$; we eventually take $r$ to be a sufficiently
small constant multiple of $\eps$.

\begin{lemma}[Approximating the averaged weights]\label{lem:averaged-approximation}
For $0<r\le 1/2$, each $w_{\ell,r}$ takes values in $[-2,2]^K$ and is
$2(K-1)/r$-Lipschitz from $\ell_1$ to $\ell_\infty$.
For any two bounded losses,
\[
  \|w_{\ell,r}-w_{\ell',r}\|_\infty
  \le \frac{2(K-1)}r
      \|\underline{L}_\ell-\underline{L}_{\ell'}\|_\infty.
\]
\end{lemma}

The proof is in Appendix~\ref{app:smoothing-weights}.

\begin{lemma}[Decision OI after averaging]\label{lem:decision-smoothing}
For the randomized prediction in~\eqref{eq:uniform-report},
\[
 \operatorname{DecOI}_{\cL}(p)
 \le\sup_{\ell\in\cL}
    \left|\mathbb{E}\bigl[\langle w_{\ell,r}(q(x)),e_y-q(x)\rangle\bigr]\right|+2r.
\]
\end{lemma}

The bound follows by writing the real-minus-modeled loss difference as
\begin{align*}
 \mathbb{E}\bigl[\ell^{\rm pr}(p(x),y)-\underline{L}_\ell(p(x))\bigr]
 &=\mathbb{E}\bigl[\langle w_{\ell,r}(q(x)),e_y-q(x)\rangle\bigr]\\
 &\quad+\mathbb{E}\bigl[\langle\ell^{\rm pr}(p(x),\cdot),q(x)-p(x)\rangle\bigr].
\end{align*}
The second term has absolute value at most
$\mathbb{E}\bigl[\lVert p(x)-q(x)\rVert_1\bigr]\le2r$.
Appendix~\ref{app:smoothing-weights} gives the full proof.

The hypothesis test $\Delta\ell(h(x))$ stays fixed as the prediction changes,
so its smoothing cost comes entirely from the change in the residual.

\begin{lemma}[Hypothesis OI is Lipschitz in prediction]\label{lem:hypothesis-smoothing}
For any two predictors coupled on the same context with predictions $p(x),q(x)$,
\[
 \operatorname{HypOI}_{\cL,\cH}(p)
 \le\operatorname{HypOI}_{\cL,\cH}(q)+\mathbb{E}\bigl[\lVert p(x)-q(x)\rVert_1\bigr].
\]
In particular, the prediction in~\eqref{eq:uniform-report} satisfies
\[
 \operatorname{HypOI}_{\cL,\cH}(p)\le\operatorname{HypOI}_{\cL,\cH}(q)+2r.
\]
\end{lemma}
The proof is in Appendix~\ref{app:smoothing-weights}.

Thus it remains to bound the absolute population correlations of the
base residual $e_y-q(x)$ with $w_{\ell,r}(q(x))$ and with
$\Delta\ell(h(x))$, uniformly over the respective test classes.
The sum of the two uniform bounds, plus $4r$, bounds the
omniprediction error.
We first control the corresponding training correlations using online
learners, then prove a population guarantee.
\subsection{Combining decision and hypothesis learners}\label{sec:prediction-algorithm}

For each test class, we use an online learner that produces an adaptive sequence of tests whose cumulative correlation with the residuals $e_{y_t}-q_t$ competes, up to regret, with
the largest absolute cumulative correlation of any fixed test
in the class. Controlling the correlation of this sequence then controls the whole
class, up to the learner's regret.

We use a learner for the averaged decision weights with a learner for the hypothesis tests $\Delta\cL\circ\cH$. Then, we choose predictions that make the two learners' combined correlation nonpositive, so their regret
bounds control the correlations over both classes.

\begin{definition}[Online OI learners]\label{def:hypothesis-learner}
Fix a horizon $n\ge1$. Each learner chooses its round-$t$ test
using only feedback from preceding rounds and its own randomization.
The guarantees below hold for every adaptive sequence
$(x_t,q_t,y_t)_{t=1}^n$, including choices that depend on the
current tests.

\begin{enumerate}
\item A decision learner with smoothing width $0<r\le1/2$
supplies a continuous test $w_t:\Delta_K\to[-5,5]^K$
on each round $t$ and then receives $(q_t,y_t)$ as feedback.
Over the $n$ rounds, it guarantees
\[
 \sup_{\ell\in\cL_{\mathrm{All}}}
 \left|\sum_{t=1}^n
   \langle w_{\ell,r}(q_t),e_{y_t}-q_t\rangle\right|
 \le
 \sum_{t=1}^n
   \langle w_t(q_t),e_{y_t}-q_t\rangle
 +\Reg_{\mathrm{dec}}(n,r).
\]

\item A hypothesis learner for $\Delta\cL\circ\cH$
supplies a test $g_t:\cX\to[-5,5]^K$
on each round $t$ and then receives $(x_t,q_t,y_t)$ as feedback.
Over the $n$ rounds, it guarantees
\[
 \mathbb{E}\!\left[
  \sup_{g\in\Delta\cL\circ\cH}
  \left|\sum_{t=1}^n
    \langle g(x_t),e_{y_t}-q_t\rangle\right|
  -\sum_{t=1}^n
    \langle g_t(x_t),e_{y_t}-q_t\rangle
 \right]
 \le \Reg_{\Delta\cL\circ\cH}(n),
\]
where the expectation is over the learner's randomness.
\end{enumerate}
\end{definition}

Given the test $w_t$ from the decision learner and $g_t$ from the hypothesis learner, we choose a base prediction $q$ so that the two tests have nonpositive combined payoff, \emph{regardless of the $(x_t, y_t)$ pair}. 

To do this we choose a minimizer
\phantomsection\label{lem:base-prediction}
\[
 q_t(x)\in\argmin_{q\in\Delta_K}
 \max_{y\in\cY}
 \langle w_t(q)+g_t(x),e_y-q\rangle.
\]
Brouwer's theorem gives a fixed point $q$ of the continuous map that
projects $q+w_t(q)+g_t(x)$ onto $\Delta_K$. Moving from $q$ toward any
vertex $e_y$, the squared distance to this fixed target has initial
derivative $-2\langle w_t(q)+g_t(x),e_y-q\rangle$. This must be
nonnegative because $q$ is the nearest point. Thus every label payoff
is nonpositive, as required.

\begin{algorithm}[h]
\caption{Prediction from the decision and hypothesis learners}
\label{alg:omnipredictor}
\small
\begin{algorithmic}[1]
\Statex \textbf{Input:}
  A sample $S=((x_i,y_i))_{i=1}^n$ with $n\ge1$,
  width $0<r\le1/2$, a decision learner $\mathsf{Dec}$
  and a hypothesis learner $\mathsf{Hyp}$, both with the outputs and feedback
  described in Definition~\ref{def:hypothesis-learner}.
\Statex \textbf{Output:}
  A randomized predictor $p:\cX\to\Delta_K$.

\State Initialize $\mathsf{Dec}$ using
  Algorithm~\ref{alg:decision-learner}
  with horizon $n$ and width $r$.
\State Initialize $\mathsf{Hyp}$ with horizon $n$. 
\Statex \textit{Training: one pass over the sample.}
\For{$t=1,\ldots,n$}
  \State Obtain the functions $w_t$ and $g_t$
    from $\mathsf{Dec}$ and $\mathsf{Hyp}$
    using only preceding rounds,
    before accessing $(x_t,y_t)$.
  \State Define the prediction rule $q_t:\cX\to\Delta_K$ at \emph{every} context $x\in\cX$ (not only at $x_t$) by a fixed choice of minimizer, and store it for the output predictor:
  \Statex \hspace{\algorithmicindent}
    $\displaystyle
      q_t(x)\in\argmin_{q\in\Delta_K}
      \max_{y\in\cY}
      \langle w_t(q)+g_t(x),e_y-q\rangle.
    $
  \State Receive the context $x_t$ and predict $q_t(x_t)$, the rule evaluated at $x=x_t$.
  \State Receive $y_t$.
  \State Send $(q_t(x_t),y_t)$ to $\mathsf{Dec}$.
  \State Send $(x_t,q_t(x_t),y_t)$ to $\mathsf{Hyp}$.
\EndFor

\Statex \textit{Output: after the loop; not executed during training.}
\State \Return the randomized predictor evaluated
  by \Call{Predict}{$x$} below.
\Function{Predict}{$x$} \Comment{called on test contexts; uses all stored rules $q_1,\ldots,q_n$}
  \State Draw
    $\tau\sim\operatorname{Unif}(\{1,\ldots,n\})$
    and, independently,
    $z\sim\operatorname{Unif}(\Delta_K)$.
  \State \Return $(1-r)q_\tau(x)+rz$,
    using fresh draws on every call.
\EndFunction
\end{algorithmic}
\end{algorithm}

\begin{lemma}[Combining the regret guarantees]\label{lem:combined-regret}
Algorithm~\ref{alg:omnipredictor} satisfies
\[
 \mathbb{E}\!\left[
 \begin{aligned}
 &\sup_{\ell\in\cL_{\mathrm{All}}}\left|
   \frac{1}{n}\sum_{t=1}^n
   \langle w_{\ell,r}(q_t(x_t)),e_{y_t}-q_t(x_t)\rangle
  \right|\\
 &\quad+\sup_{g\in\Delta\cL\circ\cH}\left|
   \frac{1}{n}\sum_{t=1}^n
   \langle g(x_t),e_{y_t}-q_t(x_t)\rangle
  \right|
 \end{aligned}
 \right]
 \le
 \frac{\Reg_{\mathrm{dec}}(n,r)+\Reg_{\Delta\cL\circ\cH}(n)}{n}.
\]
\end{lemma}

\begin{proof}
At the realized label $y_t$, the prediction rule gives
\[
 \langle w_t(q_t(x_t)),e_{y_t}-q_t(x_t)\rangle
 +\langle g_t(x_t),e_{y_t}-q_t(x_t)\rangle\le0.
\]
Add the two expected-regret guarantees and use this pointwise
inequality. Dividing by $n$ proves the bound.
\end{proof}

Together with the OI reduction and the smoothing bounds, this gives
expected average omniregret on any online sequence at most
\[
 \frac{\Reg_{\mathrm{dec}}(n,r)+\Reg_{\Delta\cL\circ\cH}(n)}{n}+4r,
\]
with each round's loss averaged over the prediction randomization
in~\eqref{eq:uniform-report}.
In Section~\ref{sec:population}, we obtain the following population
guarantee by feeding independent examples into the same online
algorithm and applying symmetrization to both test classes.

\begin{theorem}[Omniprediction with a hypothesis-test learner]\label{thm:general-population}
Fix a bounded loss class $\cL$, a hypothesis class $\cH$,
$0<r\le1/2$, and a horizon $n\ge1$. Suppose the learner for $\Delta\cL\circ\cH$
has the expected-regret guarantee of Definition~\ref{def:hypothesis-learner},
with bound $\Reg_{\Delta\cL\circ\cH}(n)$.

For any distribution $\cD$, Algorithm~\ref{alg:omnipredictor}, run
with the decision learner of Algorithm~\ref{alg:decision-learner},
uses $n$ independent examples from $\cD$ and returns a predictor $p$
satisfying
\[
 \mathbb{E}\bigl[
   \operatorname{DecOI}_{\cL_{\mathrm{All}}}(p)+\operatorname{HypOI}_{\cL,\cH}(p)\bigr]
 \le
 C_K\,\frac{\Reg_{\mathrm{dec}}(n,r)+\Reg_{\Delta\cL\circ\cH}(n)}{n}
 +4r.
\]
Here $\Reg_{\mathrm{dec}}$ is the decision-learner bound in
\eqref{eq:decision-regret}.
By Theorem~\ref{thm:omni-reduction}, the same bound holds for
$\mathbb{E}[\OmniReg_{\cL,\cH}(p)]$.
\end{theorem}

\subsection{Decision calibration learner}\label{sec:decision-construction}

We want to compete with all the smoothed decision weights by learning
only finitely many tests. The covering bounds below control how many
tests suffice for each approximation accuracy.

\subsubsection{Approximating the smoothed decision weights}\label{sec:averaged-approximation}

Our first covering bound uses Lemma~\ref{lem:averaged-approximation}
to turn a cover of Bayes risks into a cover of smoothed decision
weights. We recall the binary calculation from
Section~\ref{sec:technical-overview}, which explains the factor
$1/r$ in the approximation bound.

With two outcomes, the label-$1$ coordinate of $w_{\ell,r}(q)$
is the average Bayes-risk slope over an interval of length $r$.
For a one-dimensional Bayes-risk curve $\underline{L}$, let
$[a,a+r]$ denote this interval. Its average slope is
\[
 \frac{1}{r}\int_a^{a+r}\underline{L}'(p)\,dp
 =\frac{\underline{L}(a+r)-\underline{L}(a)}{r}.
\]
If two curves differ in height by at most $\delta$, each endpoint changes
by at most $\delta$. Their average slopes therefore differ by at most
$2\delta/r$, as shown in Figure~\ref{fig:smoothing-averaged}(b).
Lemma~\ref{lem:averaged-approximation} gives the corresponding
multiclass bound; its proof is in Appendix~\ref{app:smoothing-weights}.

\subsubsection{Covering the averaged weights}\label{sec:cover-constructions}

\begin{definition}
    A uniform $u$-cover of a class $\cF$ is a finite set $\cB$ such that, for every $f\in\cF$, there is $b\in\cB$ with $\lVert f-b\rVert_\infty\le u$.
\end{definition}

We may choose cover representatives from the class being covered.
Indeed, start with a cover at half the desired radius and select one member of the class from each covering ball that meets it.
The triangle inequality gives a cover at the desired radius, with no larger cardinality.
This changes only the constants in the covering bounds below.
In particular, representatives chosen from the smoothed decision weights are continuous and take values in $[-2,2]^K$, by Lemma~\ref{lem:averaged-approximation}.

\begin{lemma}[Concave-function cover]\label{lem:concave-cover}
A class of concave functions on the standard $d$-dimensional simplex,
$d\ge1$, with uniformly bounded absolute values and a common Lipschitz
constant in the $\ell_1$ norm has a uniform $\rho$-cover of size $M$ with
\[
 \log(2M)\le C_d\rho^{-d/2},\qquad 0<\rho\le1,
\]
where $C_d$ depends only on $d$, the common bound on the functions'
absolute values, and the common Lipschitz constant.
\end{lemma}

On a cube, this is the uniform-norm entropy bound of
\citet{bronshtein1976entropy}, in the form of
\citet[Theorem~3.2]{guntuboyinasen2013covering}.
The reduction from the simplex to a cube is proved in
Appendix~\ref{app:simplexconcavecover}.

We use \emph{chaining}, as described in
Section~\ref{sec:technical-overview}, to learn the smoothed decision
weights. For each weight, choose approximations from covers at successively finer dyadic accuracies. 
The finest approximation is its coarsest approximation plus the successive differences.
Successive approximations at accuracies $2u$ and $u$ differ in uniform norm by at most $3u$. At each finer scale, we retain only differences between elements of these two covers satisfying this norm bound.
We run a finite-test learner on the coarsest cover and on each such family of differences, then add their outputs.
The norm dependence in Lemma~\ref{lem:finite-tests} gives a factor of $u$ in each difference learner's regret bound. Summing the regrets of all these learners and adding the final approximation error gives the overall bound.
We therefore need covering bounds at every accuracy.

Let $M(u)$ be the size of the smallest uniform $u$-cover of the
smoothed decision weights
$\{w_{\ell,r}:\ell\in\cL_{\mathrm{All}}\}$.

\begin{lemma}[Two covering bounds]\label{lem:weight-cover}
For every $0<r\le1/2$ and $0<u\le1$, the following bounds hold.
For $K\ge 3$,
\begin{equation}\label{eq:two-covers}
 \log\bigl(2M(u)\bigr)
 \le C_K\min\left\{(ru)^{-(K-1)/2},\;
                \frac{1}{u}(ru)^{-(K-2)/2}\right\}.
\end{equation}
For $K=2$,
\[
 \log\bigl(2M(u)\bigr)
 \le C\min\left\{(ru)^{-1/2},\;
                  \frac{1}{u}\log\frac{C}{ru}\right\}.
\]
\end{lemma}

The benchmark bound $C_K(ru)^{-(K-1)/2}$ in
Lemma~\ref{lem:weight-cover} comes from covering the $K-1$ dimensional
Bayes risks at a sufficiently small constant multiple of $ru$ using
Lemma~\ref{lem:concave-cover}. By Lemma~\ref{lem:averaged-approximation},
such a cover gives a uniform $u$-cover of the smoothed decision weights.

For $K\geq 3$, we construct a uniform $u$-cover of the smoothed
decision weights with logarithmic size
$O_K\!\left(\frac1u(ru)^{-(K-2)/2}\right)$, proving the second
bound in Lemma~\ref{lem:weight-cover}.

\begin{figure}[H]
  \centering
  \input{figures/second-cover-approximation.tex}
  \caption{Two approximation steps for the smoothed decision weights,
  illustrated on a binary Bayes-risk curve. Here $u$ is the desired
  accuracy of the smoothed decision weights and $r$ is the smoothing width.
  Both upper panels show function values before smoothing.
  \emph{Upper left:} the gray supporting lines have slopes spaced by
  order $u$ and touch the green Bayes-risk curve; their lower envelope
  is blue.
  \emph{Lower left:} the slopes of the green curve and blue envelope
  give the decision weight and its approximation, differing by
  $O(u)$ almost everywhere.
  \emph{Upper right:} approximating the lines' vertical positions
  to accuracy $O(ru)$, with their slopes fixed, gives the magenta envelope.
  It differs uniformly by $O(ru)$ from the same blue envelope
  shown on the left.
  \emph{Lower right:} averaging the slopes of the blue and magenta
  envelopes over an interval of length $r$ gives smoothed weights
  differing by $O(ru)/r=O(u)$.}
  \label{fig:second-cover-approximation}
\end{figure}
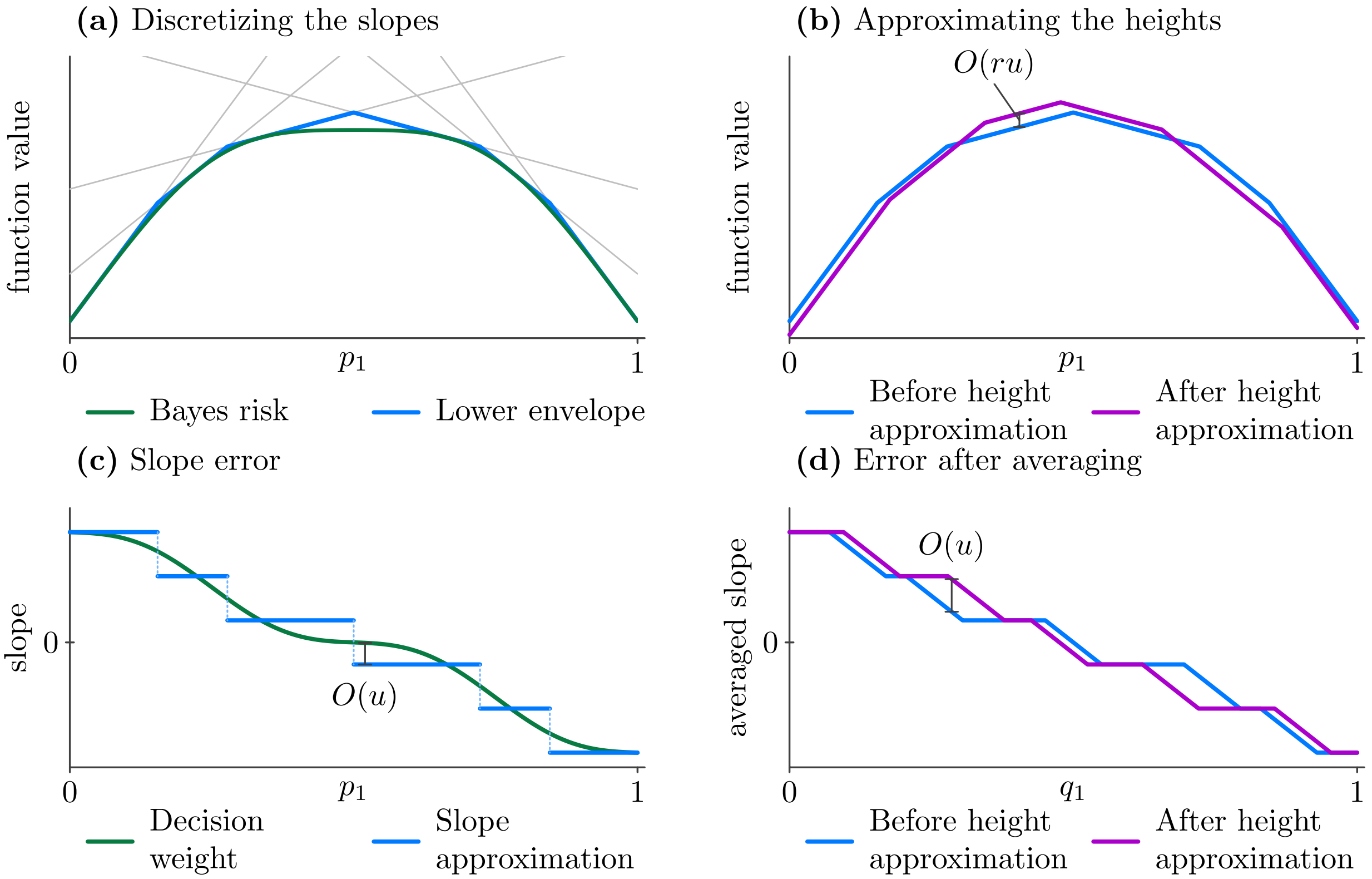

On each coordinate slice, the Bayes-risk curve can be replaced by
the lower envelope of $O(1/u)$ supporting lines, with $O(u)$ error
in its slopes almost everywhere. The left panels of
Figure~\ref{fig:second-cover-approximation} show why a fixed grid
of slopes with spacing of order $u$ suffices. In the upper left
panel, the gray supporting lines lie above and touch the green
Bayes-risk curve, and the blue curve is their lower envelope.
Between successive contact points, concavity puts the green
curve's slope between the two supporting slopes, while the blue
envelope uses one of them. The lower left panel compares the
original coordinate decision weights with these slope
approximations. The smoothed decision weights are averages of
the Bayes-risk slopes over the reporting distribution. Averaging
the envelope's slopes in the same way preserves the $O(u)$
approximation.

A uniform $O(ru)$ approximation to the blue envelope gives an
$O_K(ru/r)=O_K(u)$ approximation to its smoothed slopes, by the
earlier smoothing estimate (Figure~\ref{fig:smoothing-averaged}(b)).
Approximating each line's vertical position to accuracy $O(ru)$,
with its slope fixed, gives such a function approximation and
taking the lower envelope preserves this uniform error.
The upper right panel shows the blue envelope and its magenta
approximation; the lower right compares their averaged slopes.
The integration estimate in the proof of
Lemma~\ref{lem:averaged-approximation} applies to these Lipschitz
envelopes. Together, the two approximations change the smoothed
weights by $O_K(u)$.

\begin{figure}[H]
  \centering
  \scalebox{0.7}{\input{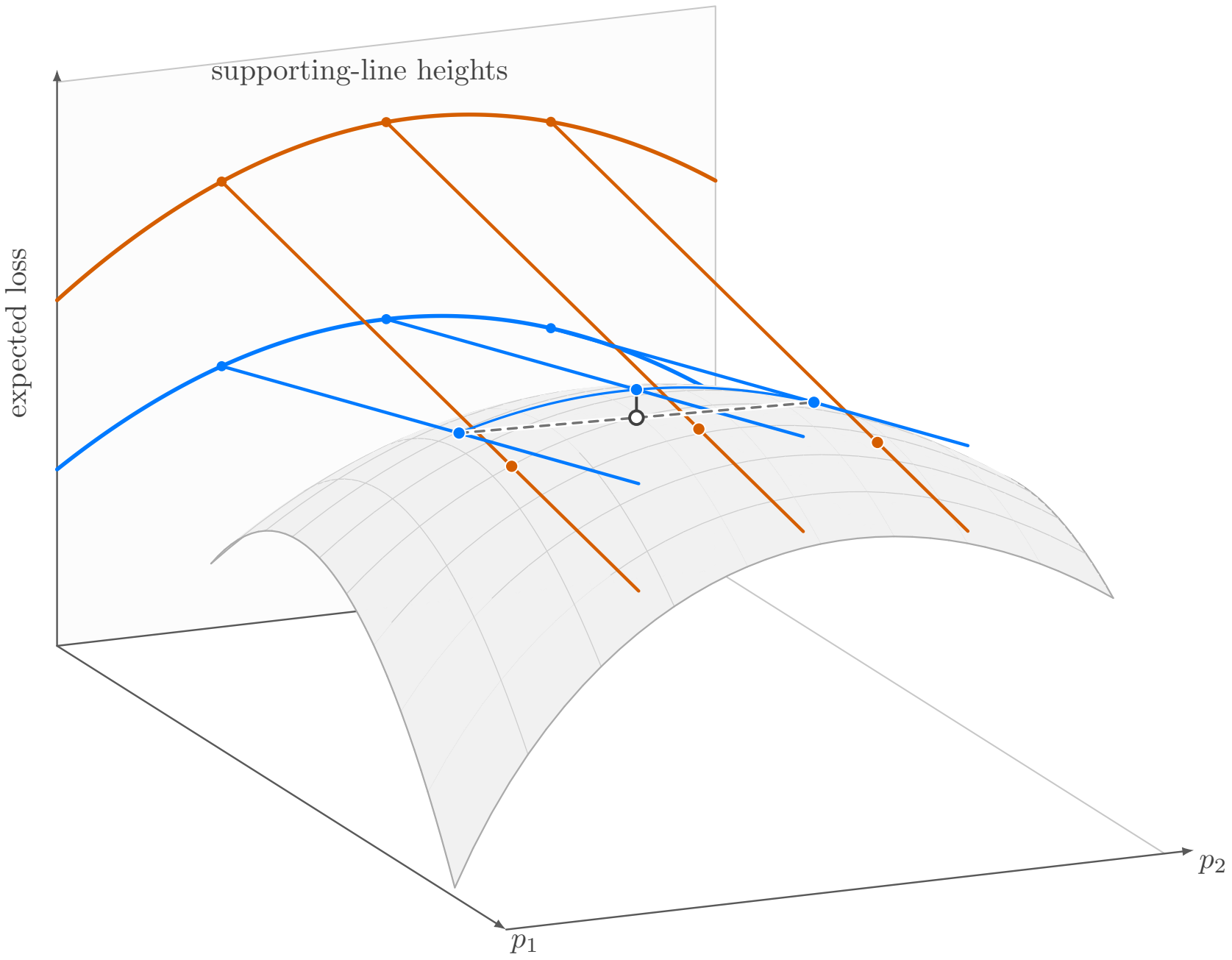}}
  \caption{Concavity of the supporting-line heights. Lines of the
  same color have the same slope and lie above and touch different
  slices of the gray Bayes-risk surface. Their vertical intercepts
  trace a height function on the back wall. The thin blue arc lies
  on the surface above the dashed chord joining the outer blue
  contact points. The chord's hollow midpoint lies below the surface
  in the middle slice, and hence below the middle blue supporting
  line. Projection to the back wall along the blue lines' common
  slope preserves midpoints and vertical order, so the middle
  intercept is at least the average of the two outer intercepts.}
  \label{fig:height-concavity}
\end{figure}

It therefore remains to approximate the vertical positions of the
supporting lines to accuracy $O(ru)$, uniformly over slices.
For a line with fixed slope, its vertical intercept specifies
this position; we call this intercept the line's \emph{height}.
In Figure~\ref{fig:height-concavity}, the blue supporting lines all
have the same slope and touch different parallel slices of the
Bayes-risk surface. Their intercepts trace the blue curve on the
back wall, which records the height of the supporting line on each
slice. This is the \emph{height function} for that slope; the
orange curve gives the height function for another slope.
One of the $K-1$ independent prediction coordinates varies within
a slice, and the remaining $K-2$ specify the slice. Thus, for each
fixed slope and coordinate direction, we need a uniform $O(ru)$-cover
of the possible height functions in $K-2$ variables.

These height functions are concave, which lets us apply the same
covering bound at the same accuracy in \emph{dimension $K-2$
rather than $K-1$}. The same figure shows why the height functions
are concave. For the blue family, concavity of the Bayes risk puts
the surface above the dashed chord joining the two outer contact
points, as the thin blue arc illustrates. The chord's hollow
midpoint therefore lies below the surface in the middle slice,
and hence below the middle blue supporting line. Projecting back
to the wall along the blue lines' common slope preserves midpoints
and vertical order. The middle intercept is therefore at least
the average of the two outer intercepts. The same argument applies
to every convex combination of two slices, proving concavity of
the height function.

The height functions also have uniformly bounded values and Lipschitz
constants, as verified in Appendix~\ref{app:second-cover-proof}.
For each fixed slope and coordinate direction,
Lemma~\ref{lem:concave-cover} therefore covers the possible height
functions at accuracy $O(ru)$ with logarithmic size
$O_K((ru)^{-(K-2)/2})$.
Compared with the $O_K((ru)^{-(K-1)/2})$ cost of covering the Bayes
risk itself, the lower dimension contributes a factor $\sqrt{ru}$.
There are, however, $O_K(1/u)$ height functions to record for each
loss, across all grid slopes and coordinate directions. Combining
their covers multiplies the cover sizes, so their logarithms add.
With sufficiently small constants in the approximation scales,
the resulting uniform $u$-cover satisfies
\[
  \log\bigl(2M(u)\bigr)
  \le C_K\,\frac1u(ru)^{-(K-2)/2}
  = C_K(ru)^{-(K-1)/2}\sqrt{\frac ru}.
\]
The net factor in the logarithmic cover bound is therefore
$\sqrt{r/u}$. At the terminal accuracy $u\asymp r$, the two bounds
are comparable. At coarser accuracies $u\gg r$, the saving from
the lower dimension outweighs the cost of recording a height
function for each slope.
The full proof appears in Appendix~\ref{app:second-cover-proof}.

\subsubsection{Learning from successive covers}
\label{sec:decision-learner}
\label{sec:finite-approximations}

We now turn the covers from Lemma~\ref{lem:weight-cover} into
an online learner for the smoothed decision weights
$\{w_{\ell,r}:\ell\in\cL_{\mathrm{All}}\}$.
The learner runs exponential weights on the coarsest cover and
on small differences between consecutive covers, then sums the
proposed functions. Its regret is bounded by the sum of the regrets
at each level and the error from the final cover.

We use the standard exponential-weights method, applied to the positive and negative copies of each test, for the decision learner and, later, the Lipschitz hypothesis learner.
For a decision test $b$, the payoff on prediction $q_t$ and label $y_t$ is
\[
 \rho_t(b)=\langle b(q_t),e_{y_t}-q_t\rangle.
\]
For a hypothesis test $b$ at context $x_t$, it is
\[
 \rho_t(b)=\langle b(x_t),e_{y_t}-q_t\rangle.
\]

\begin{algorithm}[h]
\caption{Signed exponential weights:
  $\operatorname{EW}(\cB,a,n)$}
\label{alg:exponential-weights}
\small
\begin{algorithmic}[1]
\Statex \textbf{Input:}
  A finite nonempty family $\cB$ of
  $\mathbb{R}^K$-valued tests on a common domain,
  a bound $a>0$ with $\|b\|_\infty\le a$ for every
  $b\in\cB$, and a horizon $n\ge1$.
\Statex \textbf{Per-round feedback:}
  Payoffs $\rho_t(b)\in[-2a,2a]$ for every
  $b\in\cB$, received after outputting $b_t$.
\Statex \textbf{Output:}
  Tests $b_t$ with $\|b_t\|_\infty\le a$,
  with the regret guarantee of
  Lemma~\ref{lem:finite-tests}.

\State Set
  $\eta\gets\sqrt{\log(2|\cB|)/(2na^2)}$.
\State Set $\lambda_1(b,s)\gets1/(2|\cB|)$
  for every $b\in\cB$ and $s\in\{-1,1\}$.

\For{$t=1,\ldots,n$}
  \State Output the test
  \Statex \hspace{\algorithmicindent}
    $\displaystyle
      b_t=
      \sum_{b\in\cB}\sum_{s\in\{-1,1\}}
        \lambda_t(b,s)\,s\,b.
    $
  \State Receive the payoffs $\rho_t(b)$
    for all $b\in\cB$.
  \State For every $b\in\cB$
    and $s\in\{-1,1\}$, set
  \Statex \hspace{\algorithmicindent}
    $\displaystyle
      \lambda_{t+1}(b,s)\gets
      \frac{
        \lambda_t(b,s)\exp\!\bigl(\eta s\rho_t(b)\bigr)
      }{
        \sum_{c\in\cB}\sum_{\sigma\in\{-1,1\}}
          \lambda_t(c,\sigma)
          \exp\!\bigl(\eta\sigma\rho_t(c)\bigr)
      }.
    $
\EndFor
\end{algorithmic}
\end{algorithm}

\begin{lemma}[Signed exponential weights]
\label{lem:finite-tests}
Let $\cB$ consist of $M\ge1$ tests with
$\|b\|_\infty\le a$, where $a>0$.
For every horizon $n\ge1$ and every sequence of payoffs
$\rho_t(b)\in[-2a,2a]$,
Algorithm~\ref{alg:exponential-weights} satisfies
\[
 \max_{b\in\cB}
   \left|\sum_{t=1}^n\rho_t(b)\right|
 \le
 \sum_{t=1}^n
 \sum_{b\in\cB}\sum_{s\in\{-1,1\}}
   \lambda_t(b,s)\,s\,\rho_t(b)
 +Ca\sqrt{n\log(2M)},
\]
where $C$ is an absolute constant.
Its outputs satisfy $\|b_t\|_\infty\le a$.

For random payoffs, condition on the preceding rounds and
all choices made before the current payoff vector is sampled. In particular,
the current weights $\lambda_t$ are fixed. Write
$\bar{\rho}_t(b)$ for the resulting conditional mean of
$\rho_t(b)$. For every $0<\delta<1$, with probability at
least $1-\delta$,
\[
 \max_{b\in\cB}
   \left|\sum_{t=1}^n\bar{\rho}_t(b)\right|
 \le
 \sum_{t=1}^n
 \sum_{b\in\cB}\sum_{s\in\{-1,1\}}
   \lambda_t(b,s)s\bar{\rho}_t(b)
 +Ca\sqrt{n\log(2M/\delta)}.
\]
The algorithm still updates using the observed payoffs
$\rho_t(b)$.
\end{lemma}

The first bound is the exponential-weights potential bound applied
to the $2M$ signed payoffs $s\rho_t(b)$. The second adds the
Azuma--Hoeffding inequality and a union bound over the tests. The proof
is in Appendix~\ref{app:online-tools}.

The decision learner stops at cover accuracy of order $r$ which will later be taken to be of order $\varepsilon$.

\begin{algorithm}[h]
\caption{Decision learner from successive covers}
\label{alg:decision-learner}
\small
\begin{algorithmic}[1]
\Statex \textbf{Input:}
  Horizon $n\ge1$ and width $0<r\le1/2$.
\Statex \textbf{Per-round feedback:}
  A prediction $q_t\in\Delta_K$ and label $y_t\in\cY$,
  received after outputting $w_t$.
\Statex \textbf{Output:}
  Continuous tests $w_t:\Delta_K\to[-5,5]^K$,
  satisfying the regret guarantee of
  Lemma~\ref{thm:decision-learner}.

\State Set $J\gets\lfloor\log_2(1/r)\rfloor$
  and $u_j\gets2^{-j}$ for $j=0,\ldots,J$.
\State Choose uniform $u_j$-covers $\cB_j$ of
  $\{w_{\ell,r}:\ell\in\cL_{\mathrm{All}}\}$
  for $j=0,\ldots,J$, with continuous representatives
  taking values in $[-2,2]^K$ and the size bounds of
  Lemma~\ref{lem:weight-cover}.
\State Initialize
  $A_0\gets\operatorname{EW}(\cB_0,2,n)$.

\For{$j=1,\ldots,J$}
  \State Initialize an EW learner $A_j$ with
    horizon $n$ and bound $3u_j$ on
  \Statex \hspace{\algorithmicindent}
    $\displaystyle
      \{b-b':b\in\cB_j,\;
        b'\in\cB_{j-1},\;
        \|b-b'\|_\infty\le3u_j\}.
    $
\EndFor

\For{$t=1,\ldots,n$}
  \State Output $w_t$ as the sum of the current
    tests from $A_0,\ldots,A_J$.
  \State Receive $(q_t,y_t)$.
  \State Update every $A_j$ using the payoff
    $\rho_t(b)=\langle b(q_t),e_{y_t}-q_t\rangle$
    for each of its tests $b$.
\EndFor
\end{algorithmic}
\end{algorithm}

\begin{lemma}[Online decision learner]
\label{thm:decision-learner}
Fix $n\ge1$ and $0<r\le1/2$, and let
$J,u_j,\cB_j$ be as in
Algorithm~\ref{alg:decision-learner}.
Let $M_j\ge1$ be nondecreasing upper bounds on
$|\cB_j|$.

For every sequence of predictions and labels, the algorithm
outputs continuous tests $w_t:\Delta_K\to[-5,5]^K$
before observing $(q_t,y_t)$ and satisfies
\begin{align*}
 &\sup_{\ell\in\cL_{\mathrm{All}}}
   \left|\sum_{t=1}^n
     \langle w_{\ell,r}(q_t),e_{y_t}-q_t\rangle\right|\\
 &\quad\le
 \sum_{t=1}^n
   \langle w_t(q_t),e_{y_t}-q_t\rangle
 +2nu_J
 +C\sqrt{n}\sum_{j=0}^J
   u_j\sqrt{\log(2M_j)}.
\end{align*}
The same bound holds when the residuals $e_{y_t}-q_t$
are replaced by arbitrary vectors of $\ell_1$ norm at most
two, in both the updates and the inequality.
\end{lemma}

\begin{proof}
Fix $\ell\in\cL_{\mathrm{All}}$.
For each $j$, choose $b_j\in\cB_j$ with
$\|w_{\ell,r}-b_j\|_\infty\le u_j$.
Then
\[
 \|b_j-b_{j-1}\|_\infty
 \le u_j+u_{j-1}=3u_j,
 \qquad j\ge1,
\]
so every successive difference is included in its
EW learner. Moreover,
\[
 w_{\ell,r}
 =b_0+\sum_{j=1}^J(b_j-b_{j-1})
   +(w_{\ell,r}-b_J).
\]
Since $\|e_{y_t}-q_t\|_1\le2$, the last term contributes
at most $2nu_J$ to the absolute cumulative payoff. Note that the proof only relies on this norm bound and so holds for more general bounded norm feedback.

For the remaining terms, use the triangle inequality
and apply Lemma~\ref{lem:finite-tests} to each EW learner.
The weighted payoffs in these bounds sum to
\[
 \sum_{t=1}^n
   \langle w_t(q_t),e_{y_t}-q_t\rangle,
\]
because $w_t$ is the sum of the EW outputs.

The first learner contributes
$O(\sqrt{n\log(2M_0)})$.
At level $j\ge1$, there are at most
$M_jM_{j-1}\le M_j^2$ differences, each of norm at most
$3u_j$, giving regret
$O(u_j\sqrt{n\log(2M_j)})$.
Adding these bounds and taking the supremum over $\ell$
proves the inequality.

Each output is a sum of continuous functions, and
\[
 \|w_t\|_\infty
 \le2+3\sum_{j=1}^J u_j
 \le5.
\]
\end{proof}

\subsubsection{The resulting regret bound}\label{sec:decision-rate}

\begin{lemma}[Decision regret]\label{lem:decision-regret}
Fix $K\ge2$, $0<r\le1/2$, and $n\ge1$.
There is an online learner satisfying the decision guarantee in
Definition~\ref{def:hypothesis-learner} with total-regret bound
\begin{equation}\label{eq:decision-regret}
 \Reg_{\mathrm{dec}}(n,r)=C_Knr+C_K\sqrt{n}\,f_K(r),
 \qquad
 f_K(r):=
 \begin{cases}
  \sqrt{\log(2/r)},&K=2,\\
  r^{-1/4},&K=3,\\
  r^{-1/2}\log(2/r),&K=4,\\
  r^{-(K-3)/2},&K\ge5.
 \end{cases}
\end{equation}
\end{lemma}

\begin{proof}
Use continuous covers with the size bounds of Lemma~\ref{lem:weight-cover}
in Lemma~\ref{thm:decision-learner}, stopping at $r\le u_J<2r$.
The terminal approximation term $2nu_J$ is $O(nr)$.

For $K\ge3$, the second covering bound gives a contribution of at most
\[
 C_K\sqrt{n}\,r^{-(K-2)/4}u^{(4-K)/4}
\]
at each accuracy $u$. The sum of $u_j^{(4-K)/4}$ is $O(1)$
for $K=3$, $O(\log(2/r))$ for $K=4$, and
$O_K(r^{-(K-4)/4})$ for $K\ge5$.
Multiplying by the common factor $C_K\sqrt{n}\,r^{-(K-2)/4}$
gives the three claimed bounds.

For $K=2$, the covering bound gives
\[
 u_j\sqrt{n\log(2M_j)}
 \le C\sqrt{n u_j\log\frac{C}{ru_j}}
 \le C'\sqrt{n\log(2/r)}\,\sqrt{u_j}.
\]
The last inequality uses $u_j\ge r$.
The sum $\sum_{j=0}^J\sqrt{u_j}=\sum_{j=0}^J2^{-j/2}$
is bounded by an absolute constant, giving the binary bound.
\end{proof}

\subsection{Hypothesis learners}

\subsubsection{Lipschitz losses}\label{sec:lipschitz-application}

To prove Theorem~\ref{thm:upper}, we now construct a hypothesis
learner for Lipschitz losses and a finite benchmark class $\cH$.
We use the same chaining argument as for the decision learner,
applied to covers of $\Delta\cL_{\mathrm{Lip}}\circ\cH$.

For $\ell\in\cL_{\mathrm{Lip}}$, each coordinate of $\Delta\ell$
is $2$-Lipschitz on the action simplex. We obtain a cover of the
hypothesis tests by covering these derivatives and composing
with the hypotheses in $\cH$.
Lemma~\ref{lem:lipschitz-context} bounds the size of the resulting
cover. For use in Algorithm~\ref{alg:omnipredictor}, take the
learner's accuracy scale $r$ equal to the smoothing width.

\begin{lemma}[Hypothesis tests for Lipschitz losses]
\label{lem:lipschitz-context}
Let $K\ge2$ and let $\cH$ be a class of $N\ge1$
hypotheses $\cX\to\Delta_K$.
For every $0<u\le1$, there is a uniform $u$-cover
$\cB\subseteq
 \Delta\cL_{\mathrm{Lip}}\circ\cH$
satisfying
\[
 \log(2|\cB|)
 \le C_Ku^{-(K-1)}+\log(2N),
\]
where $C_K$ depends only on $K$.
\end{lemma}

\begin{proof}
Choose a regular grid on $\Delta_K$ with $O_K(u^{-(K-1)})$ points, such that every point of the simplex is within $u/8$ of a grid point and neighboring grid points are at most $u/8$ apart.
Round each coordinate of $\Delta\ell$ at the grid points to the nearest multiple of $u/2$.
Two derivatives with the same rounded values differ by at most $u/2$ on the grid.
Each coordinate of $\Delta\ell$ is $2$-Lipschitz in the Euclidean norm, since it is the difference of two $1$-Lipschitz functions.
The two derivatives therefore differ by at most
\[
 \frac{u}{2}+2\frac{u}{8}+2\frac{u}{8}=u
\]
at every point of the simplex.
Thus choosing one derivative for each rounding pattern gives a uniform $u$-cover.

To count the patterns, order the grid points so that each point after the first has an earlier neighbor.
At the first point there are $O_K(u^{-K})$ possible rounded values.
At each later point, each coordinate differs from its earlier neighbor by at most $u/4$ before rounding and $3u/4$ after rounding.
Since the rounded values are multiples of $u/2$, there are at most three choices per coordinate.
There are therefore at most $\exp(C_Ku^{-(K-1)})$ patterns.
Composing the chosen derivatives with the $N$ hypotheses preserves the approximation and gives the required cover of size at most $N\exp(C_Ku^{-(K-1)})$.
\end{proof}

\begin{algorithm}[h]
\caption{Hypothesis learner for Lipschitz losses}
\label{alg:lipschitz-hypothesis}
\small
\begin{algorithmic}[1]
\Statex \textbf{Input:}
  Horizon $n\ge1$, accuracy $0<r\le1/2$,
  and a finite nonempty hypothesis class $\cH$.
\Statex \textbf{Per-round feedback:}
  A context $x_t\in\cX$, prediction $q_t\in\Delta_K$,
  and label $y_t\in\cY$.
\Statex \textbf{Output:}
  Tests $g_t:\cX\to[-5,5]^K$
  with the regret bound of
  Lemma~\ref{lem:lipschitz-hypothesis-regret}.

\State Set $J\gets\lfloor\log_2(1/r)\rfloor$
  and $u_j\gets2^{-j}$ for $j=0,\ldots,J$.
\State For each $j=0,\ldots,J$, choose a uniform
  $u_j$-cover
  $\cB_j\subseteq
    \Delta\cL_{\mathrm{Lip}}\circ\cH$
  as in Lemma~\ref{lem:lipschitz-context}.
\State Initialize a learner
  $\operatorname{EW}(\cB_0,2,n)$.

\For{$j=1,\ldots,J$}
  \State Initialize another EW learner with
    horizon $n$ and bound $3u_j$ on
  \Statex \hspace{\algorithmicindent}
    $\displaystyle
      \{b-b':b\in\cB_j,\;
        b'\in\cB_{j-1},\;
        \|b-b'\|_\infty\le3u_j\}.
    $
\EndFor

\For{$t=1,\ldots,n$}
  \State Output $g_t$ as the sum of the tests
    supplied by the EW learners for this round.
  \State Receive $(x_t,q_t,y_t)$.
  \State Update each EW learner with payoff
    $\langle b(x_t),e_{y_t}-q_t\rangle$
    for each of its tests $b$.
\EndFor
\end{algorithmic}
\end{algorithm}

\begin{lemma}[Online hypothesis learner for Lipschitz losses]
\label{lem:lipschitz-hypothesis-regret}
Fix $K\ge2$, $n\ge1$, $0<r\le1/2$, and a hypothesis
class $\cH$ of size $N\ge1$.
For every sequence of contexts, predictions, and labels,
Algorithm~\ref{alg:lipschitz-hypothesis} satisfies
\begin{equation}
\label{eq:lipschitz-hypothesis-regret}
\begin{aligned}
 \sup_{g\in\Delta\cL_{\mathrm{Lip}}\circ\cH}
 \left|\sum_{t=1}^n
   \langle g(x_t),e_{y_t}-q_t\rangle\right|&\le
 \sum_{t=1}^n
   \langle g_t(x_t),e_{y_t}-q_t\rangle
 +C_Knr\\
 &\qquad{}+
 C_K\sqrt{n}
 \left(
   \sqrt{\log(2N)}
   +
   \begin{cases}
     1, & K=2,\\
     \log(2/r), & K=3,\\
     r^{-(K-3)/2}, & K\ge4,
   \end{cases}
 \right),
\end{aligned}
\end{equation}
where $C_K$ depends only on $K$.
\end{lemma}

\begin{proof}
As in the proof of Lemma~\ref{thm:decision-learner}, write each hypothesis test as its coarsest approximation, a sum of differences between successive approximations, and a final approximation error.
Successive approximations differ in uniform norm by at most $u_j+u_{j-1}=3u_j$, so each difference is included in the EW learner at level $j$.
Lemma~\ref{lem:finite-tests} bounds the regret for the coarse approximation and the differences by the sum of the EW regrets.
The final approximation error contributes at most $2nu_J$.

At level $j\ge1$, there are at most
$|\cB_j||\cB_{j-1}|$ tests, each of norm
at most $3u_j$.
Lemma~\ref{lem:lipschitz-context} and
$u_{j-1}=2u_j$ therefore bound the EW regret by
\[
 C u_j\sqrt{n\log(2|\cB_j||\cB_{j-1}|)}
 \le
 C_K\sqrt{n}
 \left(
   u_j^{(3-K)/2}
   +u_j\sqrt{\log(2N)}
 \right).
\]
The initial learner has $|\cB_0|$ tests of norm
at most $2$, giving regret at most
$C_K\sqrt{n}(1+\sqrt{\log(2N)})$.

Since $\sum_{j=0}^J u_j\le2$, summing over the levels
and taking the supremum over $g$ gives total regret
at most
\[
 2nu_J+
 C_K\sqrt{n}
 \left(
   \sqrt{\log(2N)}
   +\sum_{j=0}^J u_j^{(3-K)/2}
 \right).
\]
The approximation error satisfies $2nu_J\le4nr$,
because $r\le u_J<2r$.
Using $u_j=2^{-j}$, we obtain
\[
\begin{aligned}
 K=2:\quad
 &\sum_{j=0}^J u_j^{1/2}
  =\sum_{j=0}^J2^{-j/2}
  \le\sum_{j=0}^{\infty}2^{-j/2}
  =\frac{1}{1-2^{-1/2}},\\[2pt]
 K=3:\quad
 &\sum_{j=0}^J u_j^0
  =J+1
  \le\log_2(2/r)
  =\frac{\log(2/r)}{\log2},\\[2pt]
 K\ge4:\quad
 &\sum_{j=0}^J u_j^{(3-K)/2}
  =\sum_{j=0}^J2^{j(K-3)/2}\\
 &\qquad=2^{J(K-3)/2}
          \sum_{j=0}^J2^{-j(K-3)/2}\\
 &\qquad\le
  \frac{2^{J(K-3)/2}}{1-2^{-(K-3)/2}}
  \le
  \frac{r^{-(K-3)/2}}{1-2^{-(K-3)/2}}.
\end{aligned}
\]
The last inequality uses $2^J\le1/r$. Substituting these bounds into the preceding regret expression proves the claimed rates.

Finally, the EW output bounds give
\[
 \|g_t\|_\infty
 \le2+3\sum_{j=1}^J u_j
 \le5.
\]
\end{proof}

Theorem~\ref{thm:general-population} uses the hypothesis learner
through the expected-regret guarantee in
Definition~\ref{def:hypothesis-learner}. For the finite-cover
learners here, the conditional-mean bound in
Lemma~\ref{lem:finite-tests} gives a direct population guarantee
with high probability.

Lemma~\ref{lem:finite-cover-confidence} in
Appendix~\ref{app:online-tools} states this guarantee for the decision
learner and the Lipschitz hypothesis learner: each population correlation
bound holds with probability at least $1-\delta$, at the cost of an
additional $C\sqrt{n\log(2/\delta)}$ term.

\begin{proof}[Proof of Theorem~\ref{thm:upper}]
Run Algorithm~\ref{alg:omnipredictor} with the decision learner from Algorithm~\ref{alg:decision-learner} and the hypothesis learner from Algorithm~\ref{alg:lipschitz-hypothesis}.
Take $r=c_K\varepsilon$ for a sufficiently small constant.
Substituting the decision and Lipschitz hypothesis regret
bounds into Theorem~\ref{thm:general-population} gives the
expected guarantee.

For the confidence guarantee, apply the two bounds in
Lemma~\ref{lem:finite-cover-confidence} with failure probability
$\delta/2$ each. The prediction
rule makes their combined payoff nonpositive on every fresh
example.
Adding the inequalities, dividing by $n$, and applying
the smoothing bounds gives, with probability at least $1-\delta$,
\[
 \OmniReg_{\cL_{\mathrm{Lip}},\cH}(p)
 \le
 C\frac{\Reg_{\mathrm{dec}}(n,r)
       +\Reg_{\Delta\cL_{\mathrm{Lip}}\circ\cH}(n)}{n}
 +C\sqrt{\frac{\log(2/\delta)}{n}}+4r.
\]
The displayed sample bound with $\log(2N/\delta)$ in place of
$\log(2N)$ makes the right-hand side at most $\varepsilon$.
\end{proof}

\subsubsection{\texorpdfstring{Extending to infinite hypothesis classes}{Extending to infinite hypothesis classes}}\label{sec:fat-shattering}

Theorem~\ref{thm:upper} pays $\log(2N)/\eps^2$ for a class of $N$ hypotheses.
The analysis only needs a finite class that approximates $\cH$ on average over the context distribution, and only at accuracy of order $\eps$.
We build such a class from samples, and then run Algorithm~\ref{alg:omnipredictor} on it.
This replaces $\log(2N)$ by the fat-shattering dimension of $\cH$, which is finite for many infinite classes.

\paragraph{Fat-shattering dimension.}
For $\cF\subseteq[0,1]^\cX$ and $\gamma>0$, points $x_1,\ldots,x_d$ are \emph{$\gamma$-shattered} by $\cF$ if there are thresholds $s_1,\ldots,s_d\in\R$ such that for every $b\in\{\pm1\}^d$ some $f\in\cF$ satisfies $b_i(f(x_i)-s_i)\ge\gamma$ for all $i$.
The \emph{fat-shattering dimension} $\operatorname{fat}_\gamma(\cF)$ is the largest such $d$ \citep{kearns1994efficient,alon1997scale}.
It is at most $\log_2|\cF|$ for finite $\cF$, and at most the pseudo-dimension of $\cF$.
For a class $\cH$ of maps $\cX\to\Delta_K$, let $\cH_j:=\{x\mapsto h(x)_j:h\in\cH\}$ and $\operatorname{fat}_\gamma(\cH):=\max_{j\in\cY}\operatorname{fat}_\gamma(\cH_j)$.

\paragraph{From hypotheses to tests.}
Write $d_\cD(h,h'):=\E_{x\sim\cD_\cX}\|h(x)-h'(x)\|_1$ for the average distance between two hypotheses under the context marginal $\cD_\cX$.
Each coordinate of $\Delta\ell$ is $2$-Lipschitz in the Euclidean norm for $\ell\in\cL_{\mathrm{Lip}}$, and $\|e_y-p\|_1\le2$.
Since $\E_{\widetilde y\sim p}[\ell(a,y)-\ell(a,\widetilde y)]=\langle\Delta\ell(a),e_y-p\rangle$, for all $h,h'$ and every predictor $p$,
\begin{equation}\label{eq:hypoi-transfer}
 \bigl|\E\bigl[\langle\Delta\ell(h(x))-\Delta\ell(h'(x)),e_y-p(x)\rangle\bigr]\bigr|
 \le 4\,d_\cD(h,h').
\end{equation}
Hence if every $h\in\cH$ is within $d_\cD$-distance $\gamma$ of some $h'\in\widehat\cH$, then
$\HypOI_{\cL_{\mathrm{Lip}},\cH}(p)\le\HypOI_{\cL_{\mathrm{Lip}},\widehat\cH}(p)+4\gamma$.

\paragraph{The algorithm.}
Draw $m$ examples and let $S$ be their contexts.
Write $d_S$ for the distance $d_\cD$ with $\cD_\cX$ replaced by the uniform distribution on $S$.
Let $\widehat\cH\subseteq\cH$ be a maximal subset whose elements are pairwise more than $\eps/16$ apart in $d_S$.
Then run Algorithm~\ref{alg:omnipredictor}, with the decision learner of Algorithm~\ref{alg:decision-learner} and the hypothesis learner of Algorithm~\ref{alg:lipschitz-hypothesis} for the finite class $\widehat\cH$, on $n$ fresh examples.
By maximality, every $h\in\cH$ is within $\eps/16$ of $\widehat\cH$ in $d_S$.
Building a cover of the class from unlabeled data in this way is classical \citep{benedek1991learnability,haussler1992decision}; \citet{bartlett1998prediction} give scale-sensitive versions.
Choosing $\widehat\cH$ requires searching $\cH$ on $m$ points; we do not address its computational cost here.

\begin{lemma}[Empirical covers]\label{lem:empirical-cover}
There are absolute constants $c,C>0$ such that the following holds for every class $\cH$ of maps $\cX\to\Delta_K$\footnote{As usual for uniform convergence over infinite classes, we assume the coordinate classes $\cH_j$ are permissible in the sense of \citet[Section~10.2, Definition~11]{haussler1992decision}. Permissibility passes to the coordinate-distance classes $\{|f-f'|:f,f'\in\cH_j\}$ through the product parameterization and the continuous map $(a,b)\mapsto|a-b|$. Hence the events $\sup_{f,f'\in\cH_j}\bigl|\E_{\cD_\cX}|f-f'|-\E_S|f-f'|\bigr|\ge\alpha$ used in the proof of part~1 are measurable.}, every distribution $\cD$, and all $0<\eps,\delta<1$.
\begin{enumerate}
\item With probability at least $1-\delta$ over the sample $S$,
\[
 \sup_{h,h'\in\cH}\bigl|d_\cD(h,h')-d_S(h,h')\bigr|\le\frac{\eps}{16},
 \qquad\text{provided}\qquad
 m\ge C\frac{K^2}{\eps^2}\Bigl(\operatorname{fat}_{c\eps/K}(\cH)\log\frac{2K}{\eps}+\log\frac{2K}{\delta}\Bigr).
\]
\item For every sample, $\log(2|\widehat\cH|)\le CK\operatorname{fat}_{c\eps/K}(\cH)\log(2K/\eps)+1$.
\end{enumerate}
\end{lemma}

Part~1 is a uniform law of large numbers for the coordinate distances $|h_j-h'_j|$, and part~2 bounds the size of a separated set by a covering number. Both follow from the entropy bound of \citet{mendelson2003entropy}, which controls covering numbers by the fat-shattering dimension, together with the uniform convergence bound of \citet[Theorem~17.7]{anthony1999neural}. The proof is in Appendix~\ref{app:empirical-cover}.

\begin{theorem}[Omniprediction for infinite hypothesis classes]\label{thm:upper-fat}
Fix $K\ge2$ and $0<\eps,\delta<1$, and let $\cH$ be any class of maps $\cX\to\Delta_K$.
There is a constant $c_K>0$, depending only on $K$, such that the algorithm above uses
\[
 \widetilde{O}_K\!\left(
 \eps^{-\max\{K-1,(K+2)/2\}}
 +\frac{\operatorname{fat}_{c_K\eps}(\cH)+\log(2/\delta)}{\eps^2}\right)
\]
independent samples from any distribution $\cD$ and, with probability at least $1-\delta$, returns $p$ with
$\OmniReg_{\cL_{\mathrm{Lip}},\cH}(p)\le\eps$.
\end{theorem}

\begin{proof}
Apply Lemma~\ref{lem:empirical-cover} with failure probability $\delta/2$.
On this event, every $h\in\cH$ has $h'\in\widehat\cH$ with $d_\cD(h,h')\le d_S(h,h')+\eps/16\le\eps/8$.
By~\eqref{eq:hypoi-transfer} and Theorem~\ref{thm:omni-reduction}, the returned predictor satisfies
\[
 \OmniReg_{\cL_{\mathrm{Lip}},\cH}(p)
 \le\operatorname{DecOI}_{\cL_{\mathrm{All}}}(p)+\HypOI_{\cL_{\mathrm{Lip}},\widehat\cH}(p)+\frac{\eps}{2}.
\]
Conditional on $S$, $\widehat\cH$ is a fixed finite class, and the remaining $n$ examples are independent of it.
The proof of Theorem~\ref{thm:upper}, with failure probability $\delta/2$, bounds the sum of the two OI errors by $\eps/2$ once $n$ meets the bound of Theorem~\ref{thm:upper} for accuracy $\eps/2$, with $\log(2|\widehat\cH|\cdot2/\delta)$ in place of $\log(2N/\delta)$.
Part~2 of Lemma~\ref{lem:empirical-cover} bounds this logarithm by $O_K(\operatorname{fat}_{c_K\eps}(\cH)\log(2/\eps)+\log(2/\delta))$ with $c_K=c/K$, and part~1 bounds $m$ by the same order divided by $\eps^2$.
Adding $m$ and $n$ proves the theorem.
\end{proof}

For a finite class, $\operatorname{fat}_{c_K\eps}(\cH)\le\log_2N$, so Theorem~\ref{thm:upper-fat} recovers Theorem~\ref{thm:upper} up to logarithmic factors.
Since the fat-shattering dimension is at most the pseudo-dimension, the theorem also holds with the pseudo-dimension of $\cH$ (the maximum over $j$ of that of $\cH_j$) in place of $\operatorname{fat}_{c_K\eps}(\cH)$.

\paragraph{Optimality.}
In the worst case, the hypothesis-dependent term cannot be improved beyond logarithmic factors.
Suppose $\cH$ contains, for some points $x_1,\ldots,x_d$, all $2^d$ patterns of values in $\{e_0,e_1\}$ on these points.
The proof of Theorem~\ref{thm:finite-class-lower-bound} with $M=d$ uses only these hypotheses and contexts, so it gives $n=\Omega(d/\eps^2)$.
For a class of hypotheses with values in $\{e_0,e_1\}$, this $d$ can be taken to be the VC dimension of $\cH_1$.
In that case $\operatorname{fat}_\gamma(\cH)$  equals this VC dimension for every $\gamma\le1/2$, so the upper and lower bounds match.
This is a worst-case statement, not a matching lower bound for every class. For classes with real-valued coordinates, $\operatorname{fat}_{c_K\eps}(\cH)$ can be much larger than the largest $d$ for which $\cH$ contains all $\{e_0,e_1\}$-patterns on $d$ points. We do not know whether Theorem~\ref{thm:upper-fat} is tight for each such class.

\subsubsection{GLM losses}\label{sec:glm-application}
The most notable prior work on omniprediction in the multiclass setting came from \citet{hutianyang2026}. Their work gave a general framework for achieving omniprediction with sample complexity scaling with $\eps^{-(K+1)}$. They instantiated their framework over the class of Generalized Linear Model (GLM) losses and the hypothesis class of linear models. 

In this subsection we show that our algorithm improves the sample complexity for these classes to $\eps^{-\max\{K-1, K/2 + 1\}}$. Our implementation combines the hypothesis learner of \citet{hutianyang2026} with our new decision learner to achieve the improved bounds. The main setup and results are stated here; see 
Appendix~\ref{app:glm-adaptation} for the proof details.

\paragraph{GLM losses and linear classifiers.} Let $\cX\subseteq\{x\in\R^{d}:\|x\|_2\le1\}$,
take $\cA=[-1,1]^K$, and define
\[
 \cH_{\mathrm{lin}}
 :=\{x\mapsto Wx:W\in\R^{K\times d},
                 \|W_y\|_2\le1\text{ for every }y\},
\]
where $W_y$ is row $y$ of $W$.
Let $\cL_{\mathrm{GLM}}$ consist of the losses
\[
 \ell(a,y)=\frac{\omega(a)-\omega(0)-a_y}{2},
 \qquad a\in\cA,
\]
where $\omega:\R^K\to\R$ is convex and differentiable,
with $\nabla\omega(a)\in\Delta_K$ for every $a$.
The gradient condition gives
$|\omega(a)-\omega(0)|\le\|a\|_\infty$, and these losses
take values in $[-1,1]$ on $\cA$.
Centering and scaling preserve best responses on this cube.
All best responses in this application minimize over $\cA$.
For example, $\omega(a)=\log\sum_{j=0}^{K-1}e^{a_j}$ gives
multiclass logistic loss with scores in $[-1,1]^K$, after this
centering and scaling.

The hypothesis tests do not depend on the potential $\omega$.
For every $\ell\in\cL_{\mathrm{GLM}}$,
\[
 \Delta_i\ell(Wx)=\frac{(Wx)_0-(Wx)_i}{2},
 \qquad i=0,\ldots,K-1,
\]
and, for every $q\in\Delta_K$ and $y\in\cY$,
\begin{equation}\label{eq:glm-correlation}
 \bigl\langle\Delta\ell(Wx),e_y-q\bigr\rangle
 =\frac{1}{2}\langle Wx,q-e_y\rangle.
\end{equation}
Thus one learner for the linear benchmarks controls the hypothesis
tests for all the losses in $\cL_{\mathrm{GLM}}$.

We use the matrix learners of \citet{hutianyang2026}.
Each learner chooses $W_t$ from the preceding rounds, with
$\|(W_t)_i\|_2\le1$ for every row $i$, and supplies the test
\begin{equation}\label{eq:glm-selected-test}
 g_t(x)_i=\frac{(W_tx)_0-(W_tx)_i}{2},
 \qquad i=0,\ldots,K-1.
\end{equation}
These tests take values in $[-1,1]^K$.
For the online guarantee below, the matrix learner receives
$x_t$ and $q_t-e_{y_t}$ after observing the current prediction
and label. In the population setting, it receives $x_t$ and
$q_t(x_t)-e_{y_t}$ after observing the fresh example.
The following two guarantees use their online and statistical
learners, respectively.

\begin{lemma}[GLM hypothesis learners]\label{lem:glm-hypothesis-learners}
Fix $K\ge2$ and a horizon $n\ge1$.
\begin{enumerate}
\item The online learner of \citet[Lemma~41]{hutianyang2026}
chooses the tests in~\eqref{eq:glm-selected-test} so that
\begin{equation}\label{eq:glm-online-regret}
\begin{aligned}
 &\sup_{g\in\Delta\cL_{\mathrm{GLM}}\circ\cH_{\mathrm{lin}}}
 \left|\sum_{t=1}^{n}
   \langle g(x_t),e_{y_t}-q_t\rangle\right|\\
 &\quad\le
 \sum_{t=1}^{n}
   \langle g_t(x_t),e_{y_t}-q_t\rangle+\sqrt{Kn}.
\end{aligned}
\end{equation}
This holds for every adaptive sequence of contexts, predictions,
and labels $(x_t,q_t,y_t)$, including choices that depend on the
current test $g_t$. In particular, it satisfies
Definition~\ref{def:hypothesis-learner} with
\[
 \Reg_{\Delta\cL_{\mathrm{GLM}}\circ\cH_{\mathrm{lin}}}(n)
 \le\sqrt{Kn}.
\]

\item Fix a distribution $\cD$ and $0<\delta<1$.
The statistical learner of \citet[Lemma~42]{hutianyang2026}
uses one independent example $(x_t,y_t)\sim\cD$ per round.
Suppose the whole rule $q_t:\cX\to\Delta_K$ is chosen using
preceding examples, the current tests, and independent randomness,
before observing $(x_t,y_t)$.
With probability at least $1-\delta$,
\begin{equation}\label{eq:glm-population-confidence}
\begin{aligned}
 &\sup_{g\in\Delta\cL_{\mathrm{GLM}}\circ\cH_{\mathrm{lin}}}
 \left|\sum_{t=1}^{n}\E_{(x,y)\sim\cD}
   [\langle g(x),e_y-q_t(x)\rangle]\right|\\
 &\quad\le
 \sum_{t=1}^{n}\E_{(x,y)\sim\cD}
   [\langle g_t(x),e_y-q_t(x)\rangle]
   +C\sqrt{Kn\log(2/\delta)},
\end{aligned}
\end{equation}
where $C$ is an absolute constant. Each expectation holds the
current prediction and test functions fixed.
\end{enumerate}
\end{lemma}

For the expected guarantee below, run Algorithm~\ref{alg:omnipredictor}
with the decision learner from Algorithm~\ref{alg:decision-learner}
and the online hypothesis learner of
Lemma~\ref{lem:glm-hypothesis-learners}, and apply
Theorem~\ref{thm:general-population}.
For the confidence guarantee, use the same decision learner and
the statistical hypothesis learner.
For any $n\ge1$, $0<r\le1/2$, and $0<\delta<1$, run the latter
with failure probability $\delta/2$.
The resulting predictor satisfies, with probability at least $1-\delta$,
\begin{equation}\label{eq:glm-confidence-omni}
 \OmniReg_{\cL_{\mathrm{GLM}},\cH_{\mathrm{lin}}}(p)
 \le C\frac{\Reg_{\mathrm{dec}}(n,r)}{n}
 +C\sqrt{\frac{K\log(4/\delta)}{n}}+4r,
\end{equation}
where $\Reg_{\mathrm{dec}}$ is defined in~\eqref{eq:decision-regret}
and $C$ is an absolute constant.

\begin{corollary}[Multiclass GLM losses]\label{cor:glm-omniprediction}
For fixed $K\ge2$ and $0<\varepsilon<1$, there is an algorithm
that uses
$\widetilde{O}_K(\varepsilon^{-\max\{K-1,(K+2)/2\}})$
independent examples from any distribution $\cD$ on
$\cX\times\cY$ and returns a predictor
$p:\cX\to\Delta_K$ satisfying
\[
 \E\bigl[
   \OmniReg_{\cL_{\mathrm{GLM}},\cH_{\mathrm{lin}}}(p)
 \bigr]\le\varepsilon.
\]
For $0<\delta<1$, the sample bound
\[
 \widetilde{O}_K\!\left(
   \varepsilon^{-\max\{K-1,(K+2)/2\}}
   +\frac{\log(2/\delta)}{\varepsilon^2}
 \right)
\]
gives omniregret at most $\varepsilon$ with probability
at least $1-\delta$ over training.
\end{corollary}

For fixed $K\ge4$ and constant confidence, the sample bound improves from
$\widetilde{O}_K(\varepsilon^{-(K+1)})$ in
\citet[Theorem~43]{hutianyang2026} to
$\widetilde{O}_K(\varepsilon^{-(K-1)})$.

\subsection{From online correlations to population OI}
\label{sec:population}

On a new context, our predictor chooses one of the saved rules \(q_1,\ldots,q_n\)
uniformly, applies that rule, and smooths the resulting prediction. We want to bound the
omniprediction error of this predictor on fresh data. The OI reduction and smoothing
lemmas reduce this task to controlling the decision and hypothesis test correlations at
the base prediction, using the averaged decision weights.

The proof, in Appendix~\ref{app:population}, uses sequential
symmetrization \citep{rakhlin15sequential}. Each training example is
paired with an independent copy, and a fair sign decides which member of
the pair the algorithm trains on. Conditional on the training run, the
unused examples are fresh draws from $\cD$, so the expected gap between
the population and training correlations, uniformly over tests, is at
most a signed sum of correlations along the training sequence. An
auxiliary copy of each online learner bounds this signed sum by its
regret: the decision learner is run on the signed residuals, and the
hypothesis learner on synthetic labels with the same conditional mean.
Each auxiliary learner chooses its tests before seeing the current sign,
so its own payoff has expectation zero. This bounds the two
population--training gaps by $2\Reg_{\mathrm{dec}}(n,r)/n$ and
$4\Reg_{\Delta\cL\circ\cH}(n)/n$. Adding the training bound of
Lemma~\ref{lem:combined-regret} and the two smoothing errors of $2r$
proves the theorem.

\begin{proof}[Proof of Theorem~\ref{thm:general-accuracy}]
Take $r$ to be a sufficiently small multiple of $\varepsilon$, with the
constant depending only on $K$ and at most $1/2$.
Substituting this choice into~\eqref{eq:decision-regret}, the geometric
sample requirements are, respectively,
$O_K(\varepsilon^{-2}\log(2/\varepsilon))$ for $K=2$,
$O_K(\varepsilon^{-5/2})$ for $K=3$,
$O_K(\varepsilon^{-3}\log^2(2/\varepsilon))$ for $K=4$, and
$O_K(\varepsilon^{-(K-1)})$ for $K\ge5$.
The stated lower bound on $n$ dominates all four requirements.
The population theorem, the assumed hypothesis-regret bound, and a
sufficiently small choice of its constant then make the total error at
most $\varepsilon$.
\end{proof}

%% file: figures/second-cover-approximation.tex
\begingroup
\resizebox{\linewidth}{!}{%
\begin{tikzpicture}[x=1cm,y=1cm,line cap=round,line join=round,
  every node/.style={font=\fontsize{10}{12}\selectfont,inner sep=1.5pt}]
\definecolor{coverblue}{HTML}{007AFF}
\definecolor{covergreen}{HTML}{087B42}
\definecolor{coverpurple}{HTML}{AA00CC}
\tikzset{coveraxis/.style={draw=black!75,line width=.6pt},
  covercurve/.style={line width=1.35pt},
  covermark/.style={draw=black!75,line width=.55pt}}
\path[use as bounding box] (-.85,-1.20) rectangle (14.55,8.55);
\begin{scope}[shift={(0.000000,4.800000)}]
\draw[coveraxis] (0.000000,3.150000) -- (0,0) -- (6.430000,0.000000);
\node[rotate=90] at (-0.580000,1.575000) {function value};
\draw[coveraxis] (0.000000,0.000000) -- (0.000000,-0.055000);
\node[anchor=north] at (0.000000,-0.100000) {$0$};
\draw[coveraxis] (6.350000,0.000000) -- (6.350000,-0.055000);
\node[anchor=north] at (6.350000,-0.100000) {$1$};
\node[anchor=north] at (3.175000,-0.100000) {$p_1$};
\begin{scope}\clip (0,.02) rectangle (6.350000,3.150000);
\draw[black!25,line width=.50pt] (0.000000,0.190000) -- (6.350000,8.740000);
\draw[black!25,line width=.50pt] (0.000000,0.718436) -- (6.350000,5.848436);
\draw[black!25,line width=.50pt] (0.000000,1.667518) -- (6.350000,3.377518);
\draw[black!25,line width=.50pt] (0.000000,3.377518) -- (6.350000,1.667518);
\draw[black!25,line width=.50pt] (0.000000,5.848436) -- (6.350000,0.718436);
\draw[black!25,line width=.50pt] (0.000000,8.740000) -- (6.350000,0.190000);
\draw[covercurve,coverblue] (0.000000,0.190000) -- (0.981160,1.511089) -- (1.762185,2.142059) -- (3.175000,2.522518) -- (4.587815,2.142059) -- (5.368840,1.511089) -- (6.350000,0.190000);
\draw[covergreen,line width=1.2pt] (0.000000,0.190000) -- (0.015875,0.211370) -- (0.031750,0.232730) -- (0.047625,0.254080) -- (0.063500,0.275420) -- (0.079375,0.296749) -- (0.095250,0.318067) -- (0.111125,0.339373) -- (0.127000,0.360668) -- (0.142875,0.381949) -- (0.158750,0.403216) -- (0.174625,0.424469) -- (0.190500,0.445706) -- (0.206375,0.466927) -- (0.222250,0.488130) -- (0.238125,0.509313) -- (0.254000,0.530476) -- (0.269875,0.551618) -- (0.285750,0.572735) -- (0.301625,0.593828) -- (0.317500,0.614894) -- (0.333375,0.635932) -- (0.349250,0.656940) -- (0.365125,0.677915) -- (0.381000,0.698856) -- (0.396875,0.719762) -- (0.412750,0.740628) -- (0.428625,0.761455) -- (0.444500,0.782238) -- (0.460375,0.802977) -- (0.476250,0.823668) -- (0.492125,0.844309) -- (0.508000,0.864898) -- (0.523875,0.885432) -- (0.539750,0.905909) -- (0.555625,0.926325) -- (0.571500,0.946678) -- (0.587375,0.966966) -- (0.603250,0.987186) -- (0.619125,1.007334) -- (0.635000,1.027409) -- (0.650875,1.047406) -- (0.666750,1.067324) -- (0.682625,1.087159) -- (0.698500,1.106908) -- (0.714375,1.126568) -- (0.730250,1.146137) -- (0.746125,1.165611) -- (0.762000,1.184987) -- (0.777875,1.204263) -- (0.793750,1.223434) -- (0.809625,1.242499) -- (0.825500,1.261454) -- (0.841375,1.280296) -- (0.857250,1.299022) -- (0.873125,1.317629) -- (0.889000,1.336114) -- (0.904875,1.354473) -- (0.920750,1.372705) -- (0.936625,1.390806) -- (0.952500,1.408773) -- (0.968375,1.426603) -- (0.984250,1.444293) -- (1.000125,1.461841) -- (1.016000,1.479243) -- (1.031875,1.496497) -- (1.047750,1.513600) -- (1.063625,1.530550) -- (1.079500,1.547343) -- (1.095375,1.563978) -- (1.111250,1.580451) -- (1.127125,1.596760) -- (1.143000,1.612903) -- (1.158875,1.628877) -- (1.174750,1.644680) -- (1.190625,1.660310) -- (1.206500,1.675765) -- (1.222375,1.691042) -- (1.238250,1.706139) -- (1.254125,1.721055) -- (1.270000,1.735787) -- (1.285875,1.750334) -- (1.301750,1.764693) -- (1.317625,1.778864) -- (1.333500,1.792845) -- (1.349375,1.806634) -- (1.365250,1.820229) -- (1.381125,1.833630) -- (1.397000,1.846835) -- (1.412875,1.859843) -- (1.428750,1.872653) -- (1.444625,1.885263) -- (1.460500,1.897674) -- (1.476375,1.909884) -- (1.492250,1.921892) -- (1.508125,1.933698) -- (1.524000,1.945301) -- (1.539875,1.956702) -- (1.555750,1.967899) -- (1.571625,1.978892) -- (1.587500,1.989681) -- (1.603375,2.000267) -- (1.619250,2.010649) -- (1.635125,2.020827) -- (1.651000,2.030801) -- (1.666875,2.040573) -- (1.682750,2.050142) -- (1.698625,2.059509) -- (1.714500,2.068674) -- (1.730375,2.077638) -- (1.746250,2.086403) -- (1.762125,2.094968) -- (1.778000,2.103335) -- (1.793875,2.111505) -- (1.809750,2.119479) -- (1.825625,2.127259) -- (1.841500,2.134845) -- (1.857375,2.142239) -- (1.873250,2.149443) -- (1.889125,2.156459) -- (1.905000,2.163287) -- (1.920875,2.169930) -- (1.936750,2.176389) -- (1.952625,2.182667) -- (1.968500,2.188765) -- (1.984375,2.194685) -- (2.000250,2.200430) -- (2.016125,2.206002) -- (2.032000,2.211403) -- (2.047875,2.216635) -- (2.063750,2.221701) -- (2.079625,2.226603) -- (2.095500,2.231343) -- (2.111375,2.235925) -- (2.127250,2.240350) -- (2.143125,2.244622) -- (2.159000,2.248743) -- (2.174875,2.252716) -- (2.190750,2.256543) -- (2.206625,2.260228) -- (2.222500,2.263773) -- (2.238375,2.267181) -- (2.254250,2.270455) -- (2.270125,2.273598) -- (2.286000,2.276614) -- (2.301875,2.279504) -- (2.317750,2.282272) -- (2.333625,2.284921) -- (2.349500,2.287454) -- (2.365375,2.289874) -- (2.381250,2.292184) -- (2.397125,2.294388) -- (2.413000,2.296487) -- (2.428875,2.298486) -- (2.444750,2.300387) -- (2.460625,2.302193) -- (2.476500,2.303908) -- (2.492375,2.305534) -- (2.508250,2.307074) -- (2.524125,2.308531) -- (2.540000,2.309909) -- (2.555875,2.311209) -- (2.571750,2.312436) -- (2.587625,2.313591) -- (2.603500,2.314678) -- (2.619375,2.315700) -- (2.635250,2.316659) -- (2.651125,2.317557) -- (2.667000,2.318398) -- (2.682875,2.319184) -- (2.698750,2.319918) -- (2.714625,2.320602) -- (2.730500,2.321238) -- (2.746375,2.321830) -- (2.762250,2.322378) -- (2.778125,2.322887) -- (2.794000,2.323356) -- (2.809875,2.323790) -- (2.825750,2.324190) -- (2.841625,2.324557) -- (2.857500,2.324894) -- (2.873375,2.325203) -- (2.889250,2.325485) -- (2.905125,2.325743) -- (2.921000,2.325976) -- (2.936875,2.326188) -- (2.952750,2.326380) -- (2.968625,2.326552) -- (2.984500,2.326706) -- (3.000375,2.326844) -- (3.016250,2.326966) -- (3.032125,2.327074) -- (3.048000,2.327168) -- (3.063875,2.327248) -- (3.079750,2.327317) -- (3.095625,2.327374) -- (3.111500,2.327420) -- (3.127375,2.327455) -- (3.143250,2.327480) -- (3.159125,2.327495) -- (3.175000,2.327500) -- (3.190875,2.327495) -- (3.206750,2.327480) -- (3.222625,2.327455) -- (3.238500,2.327420) -- (3.254375,2.327374) -- (3.270250,2.327317) -- (3.286125,2.327248) -- (3.302000,2.327168) -- (3.317875,2.327074) -- (3.333750,2.326966) -- (3.349625,2.326844) -- (3.365500,2.326706) -- (3.381375,2.326552) -- (3.397250,2.326380) -- (3.413125,2.326188) -- (3.429000,2.325976) -- (3.444875,2.325743) -- (3.460750,2.325485) -- (3.476625,2.325203) -- (3.492500,2.324894) -- (3.508375,2.324557) -- (3.524250,2.324190) -- (3.540125,2.323790) -- (3.556000,2.323356) -- (3.571875,2.322887) -- (3.587750,2.322378) -- (3.603625,2.321830) -- (3.619500,2.321238) -- (3.635375,2.320602) -- (3.651250,2.319918) -- (3.667125,2.319184) -- (3.683000,2.318398) -- (3.698875,2.317557) -- (3.714750,2.316659) -- (3.730625,2.315700) -- (3.746500,2.314678) -- (3.762375,2.313591) -- (3.778250,2.312436) -- (3.794125,2.311209) -- (3.810000,2.309909) -- (3.825875,2.308531) -- (3.841750,2.307074) -- (3.857625,2.305534) -- (3.873500,2.303908) -- (3.889375,2.302193) -- (3.905250,2.300387) -- (3.921125,2.298486) -- (3.937000,2.296487) -- (3.952875,2.294388) -- (3.968750,2.292184) -- (3.984625,2.289874) -- (4.000500,2.287454) -- (4.016375,2.284921) -- (4.032250,2.282272) -- (4.048125,2.279504) -- (4.064000,2.276614) -- (4.079875,2.273598) -- (4.095750,2.270455) -- (4.111625,2.267181) -- (4.127500,2.263773) -- (4.143375,2.260228) -- (4.159250,2.256543) -- (4.175125,2.252716) -- (4.191000,2.248743) -- (4.206875,2.244622) -- (4.222750,2.240350) -- (4.238625,2.235925) -- (4.254500,2.231343) -- (4.270375,2.226603) -- (4.286250,2.221701) -- (4.302125,2.216635) -- (4.318000,2.211403) -- (4.333875,2.206002) -- (4.349750,2.200430) -- (4.365625,2.194685) -- (4.381500,2.188765) -- (4.397375,2.182667) -- (4.413250,2.176389) -- (4.429125,2.169930) -- (4.445000,2.163287) -- (4.460875,2.156459) -- (4.476750,2.149443) -- (4.492625,2.142239) -- (4.508500,2.134845) -- (4.524375,2.127259) -- (4.540250,2.119479) -- (4.556125,2.111505) -- (4.572000,2.103335) -- (4.587875,2.094968) -- (4.603750,2.086403) -- (4.619625,2.077638) -- (4.635500,2.068674) -- (4.651375,2.059509) -- (4.667250,2.050142) -- (4.683125,2.040573) -- (4.699000,2.030801) -- (4.714875,2.020827) -- (4.730750,2.010649) -- (4.746625,2.000267) -- (4.762500,1.989681) -- (4.778375,1.978892) -- (4.794250,1.967899) -- (4.810125,1.956702) -- (4.826000,1.945301) -- (4.841875,1.933698) -- (4.857750,1.921892) -- (4.873625,1.909884) -- (4.889500,1.897674) -- (4.905375,1.885263) -- (4.921250,1.872653) -- (4.937125,1.859843) -- (4.953000,1.846835) -- (4.968875,1.833630) -- (4.984750,1.820229) -- (5.000625,1.806634) -- (5.016500,1.792845) -- (5.032375,1.778864) -- (5.048250,1.764693) -- (5.064125,1.750334) -- (5.080000,1.735787) -- (5.095875,1.721055) -- (5.111750,1.706139) -- (5.127625,1.691042) -- (5.143500,1.675765) -- (5.159375,1.660310) -- (5.175250,1.644680) -- (5.191125,1.628877) -- (5.207000,1.612903) -- (5.222875,1.596760) -- (5.238750,1.580451) -- (5.254625,1.563978) -- (5.270500,1.547343) -- (5.286375,1.530550) -- (5.302250,1.513600) -- (5.318125,1.496497) -- (5.334000,1.479243) -- (5.349875,1.461841) -- (5.365750,1.444293) -- (5.381625,1.426603) -- (5.397500,1.408773) -- (5.413375,1.390806) -- (5.429250,1.372705) -- (5.445125,1.354473) -- (5.461000,1.336114) -- (5.476875,1.317629) -- (5.492750,1.299022) -- (5.508625,1.280296) -- (5.524500,1.261454) -- (5.540375,1.242499) -- (5.556250,1.223434) -- (5.572125,1.204263) -- (5.588000,1.184987) -- (5.603875,1.165611) -- (5.619750,1.146137) -- (5.635625,1.126568) -- (5.651500,1.106908) -- (5.667375,1.087159) -- (5.683250,1.067324) -- (5.699125,1.047406) -- (5.715000,1.027409) -- (5.730875,1.007334) -- (5.746750,0.987186) -- (5.762625,0.966966) -- (5.778500,0.946678) -- (5.794375,0.926325) -- (5.810250,0.905909) -- (5.826125,0.885432) -- (5.842000,0.864898) -- (5.857875,0.844309) -- (5.873750,0.823668) -- (5.889625,0.802977) -- (5.905500,0.782238) -- (5.921375,0.761455) -- (5.937250,0.740628) -- (5.953125,0.719762) -- (5.969000,0.698856) -- (5.984875,0.677915) -- (6.000750,0.656940) -- (6.016625,0.635932) -- (6.032500,0.614894) -- (6.048375,0.593828) -- (6.064250,0.572735) -- (6.080125,0.551618) -- (6.096000,0.530476) -- (6.111875,0.509313) -- (6.127750,0.488130) -- (6.143625,0.466927) -- (6.159500,0.445706) -- (6.175375,0.424469) -- (6.191250,0.403216) -- (6.207125,0.381949) -- (6.223000,0.360668) -- (6.238875,0.339373) -- (6.254750,0.318067) -- (6.270625,0.296749) -- (6.286500,0.275420) -- (6.302375,0.254080) -- (6.318250,0.232730) -- (6.334125,0.211370) -- (6.350000,0.190000);
\end{scope}
\end{scope}
\begin{scope}[shift={(8.050000,4.800000)}]
\draw[coveraxis] (0.000000,3.150000) -- (0,0) -- (6.430000,0.000000);
\node[rotate=90] at (-0.580000,1.575000) {function value};
\draw[coveraxis] (0.000000,0.000000) -- (0.000000,-0.055000);
\node[anchor=north] at (0.000000,-0.100000) {$0$};
\draw[coveraxis] (6.350000,0.000000) -- (6.350000,-0.055000);
\node[anchor=north] at (6.350000,-0.100000) {$1$};
\node[anchor=north] at (3.175000,-0.100000) {$p_1$};
\draw[covercurve,coverblue] (0.000000,0.190000) -- (0.981160,1.511089) -- (1.762185,2.142059) -- (3.175000,2.522518) -- (4.587815,2.142059) -- (5.368840,1.511089) -- (6.350000,0.190000);
\draw[covercurve,coverpurple] (0.000000,0.038000) -- (1.122271,1.549089) -- (2.185518,2.408059) -- (3.033889,2.636518) -- (4.164482,2.332059) -- (5.509951,1.245089) -- (6.350000,0.114000);
\draw[covermark] (2.511750,2.360068) -- (2.631750,2.360068);
\draw[covermark] (2.511750,2.512068) -- (2.631750,2.512068);
\draw[covermark] (2.571750,2.360068) -- (2.571750,2.512068);
\draw[covermark] (2.571750,2.436068) -- (2.291750,2.842068);
\node[anchor=south,fill=white,inner sep=1pt] at (2.291750,2.842068) {$O(ru)$};
\end{scope}
\begin{scope}[shift={(0.000000,0.000000)}]
\draw[coveraxis] (0.000000,2.900000) -- (0,0) -- (6.430000,0.000000);
\node[rotate=90] at (-0.580000,1.450000) {slope};
\draw[coveraxis] (-0.045000,1.397400) -- (0.045000,1.397400);
\node[anchor=east] at (-0.065000,1.397400) {$0$};
\draw[coveraxis] (0.000000,0.000000) -- (0.000000,-0.055000);
\node[anchor=north] at (0.000000,-0.100000) {$0$};
\draw[coveraxis] (6.350000,0.000000) -- (6.350000,-0.055000);
\node[anchor=north] at (6.350000,-0.100000) {$1$};
\node[anchor=north] at (3.175000,-0.100000) {$p_1$};
\draw[covercurve,covergreen] (0.000000,2.630400) -- (0.015875,2.629829) -- (0.031750,2.629253) -- (0.047625,2.628666) -- (0.063500,2.628062) -- (0.079375,2.627436) -- (0.095250,2.626783) -- (0.111125,2.626096) -- (0.127000,2.625372) -- (0.142875,2.624603) -- (0.158750,2.623786) -- (0.174625,2.622914) -- (0.190500,2.621983) -- (0.206375,2.620987) -- (0.222250,2.619921) -- (0.238125,2.618781) -- (0.254000,2.617560) -- (0.269875,2.616255) -- (0.285750,2.614861) -- (0.301625,2.613372) -- (0.317500,2.611785) -- (0.333375,2.610094) -- (0.349250,2.608295) -- (0.365125,2.606385) -- (0.381000,2.604358) -- (0.396875,2.602211) -- (0.412750,2.599939) -- (0.428625,2.597540) -- (0.444500,2.595008) -- (0.460375,2.592342) -- (0.476250,2.589536) -- (0.492125,2.586588) -- (0.508000,2.583495) -- (0.523875,2.580253) -- (0.539750,2.576860) -- (0.555625,2.573313) -- (0.571500,2.569610) -- (0.587375,2.565747) -- (0.603250,2.561723) -- (0.619125,2.557536) -- (0.635000,2.553183) -- (0.650875,2.548663) -- (0.666750,2.543975) -- (0.682625,2.539116) -- (0.698500,2.534085) -- (0.714375,2.528882) -- (0.730250,2.523506) -- (0.746125,2.517955) -- (0.762000,2.512229) -- (0.777875,2.506327) -- (0.793750,2.500250) -- (0.809625,2.493997) -- (0.825500,2.487569) -- (0.841375,2.480965) -- (0.857250,2.474186) -- (0.873125,2.467232) -- (0.889000,2.460105) -- (0.904875,2.452806) -- (0.920750,2.445335) -- (0.936625,2.437693) -- (0.952500,2.429883) -- (0.968375,2.421906) -- (0.984250,2.413763) -- (1.000125,2.405457) -- (1.016000,2.396990) -- (1.031875,2.388363) -- (1.047750,2.379580) -- (1.063625,2.370643) -- (1.079500,2.361555) -- (1.095375,2.352318) -- (1.111250,2.342936) -- (1.127125,2.333412) -- (1.143000,2.323748) -- (1.158875,2.313950) -- (1.174750,2.304019) -- (1.190625,2.293961) -- (1.206500,2.283778) -- (1.222375,2.273475) -- (1.238250,2.263055) -- (1.254125,2.252524) -- (1.270000,2.241885) -- (1.285875,2.231142) -- (1.301750,2.220301) -- (1.317625,2.209365) -- (1.333500,2.198340) -- (1.349375,2.187231) -- (1.365250,2.176041) -- (1.381125,2.164777) -- (1.397000,2.153443) -- (1.412875,2.142044) -- (1.428750,2.130586) -- (1.444625,2.119073) -- (1.460500,2.107512) -- (1.476375,2.095906) -- (1.492250,2.084263) -- (1.508125,2.072586) -- (1.524000,2.060882) -- (1.539875,2.049156) -- (1.555750,2.037413) -- (1.571625,2.025659) -- (1.587500,2.013900) -- (1.603375,2.002141) -- (1.619250,1.990387) -- (1.635125,1.978644) -- (1.651000,1.966918) -- (1.666875,1.955214) -- (1.682750,1.943537) -- (1.698625,1.931894) -- (1.714500,1.920288) -- (1.730375,1.908727) -- (1.746250,1.897214) -- (1.762125,1.885756) -- (1.778000,1.874357) -- (1.793875,1.863023) -- (1.809750,1.851759) -- (1.825625,1.840569) -- (1.841500,1.829460) -- (1.857375,1.818435) -- (1.873250,1.807499) -- (1.889125,1.796658) -- (1.905000,1.785915) -- (1.920875,1.775276) -- (1.936750,1.764745) -- (1.952625,1.754325) -- (1.968500,1.744022) -- (1.984375,1.733839) -- (2.000250,1.723781) -- (2.016125,1.713850) -- (2.032000,1.704052) -- (2.047875,1.694388) -- (2.063750,1.684864) -- (2.079625,1.675482) -- (2.095500,1.666245) -- (2.111375,1.657157) -- (2.127250,1.648220) -- (2.143125,1.639437) -- (2.159000,1.630810) -- (2.174875,1.622343) -- (2.190750,1.614037) -- (2.206625,1.605894) -- (2.222500,1.597917) -- (2.238375,1.590107) -- (2.254250,1.582465) -- (2.270125,1.574994) -- (2.286000,1.567695) -- (2.301875,1.560568) -- (2.317750,1.553614) -- (2.333625,1.546835) -- (2.349500,1.540231) -- (2.365375,1.533803) -- (2.381250,1.527550) -- (2.397125,1.521473) -- (2.413000,1.515571) -- (2.428875,1.509845) -- (2.444750,1.504294) -- (2.460625,1.498918) -- (2.476500,1.493715) -- (2.492375,1.488684) -- (2.508250,1.483825) -- (2.524125,1.479137) -- (2.540000,1.474617) -- (2.555875,1.470264) -- (2.571750,1.466077) -- (2.587625,1.462053) -- (2.603500,1.458190) -- (2.619375,1.454487) -- (2.635250,1.450940) -- (2.651125,1.447547) -- (2.667000,1.444305) -- (2.682875,1.441212) -- (2.698750,1.438264) -- (2.714625,1.435458) -- (2.730500,1.432792) -- (2.746375,1.430260) -- (2.762250,1.427861) -- (2.778125,1.425589) -- (2.794000,1.423442) -- (2.809875,1.421415) -- (2.825750,1.419505) -- (2.841625,1.417706) -- (2.857500,1.416015) -- (2.873375,1.414428) -- (2.889250,1.412939) -- (2.905125,1.411545) -- (2.921000,1.410240) -- (2.936875,1.409019) -- (2.952750,1.407879) -- (2.968625,1.406813) -- (2.984500,1.405817) -- (3.000375,1.404886) -- (3.016250,1.404014) -- (3.032125,1.403197) -- (3.048000,1.402428) -- (3.063875,1.401704) -- (3.079750,1.401017) -- (3.095625,1.400364) -- (3.111500,1.399738) -- (3.127375,1.399134) -- (3.143250,1.398547) -- (3.159125,1.397971) -- (3.175000,1.397400) -- (3.190875,1.396829) -- (3.206750,1.396253) -- (3.222625,1.395666) -- (3.238500,1.395062) -- (3.254375,1.394436) -- (3.270250,1.393783) -- (3.286125,1.393096) -- (3.302000,1.392372) -- (3.317875,1.391603) -- (3.333750,1.390786) -- (3.349625,1.389914) -- (3.365500,1.388983) -- (3.381375,1.387987) -- (3.397250,1.386921) -- (3.413125,1.385781) -- (3.429000,1.384560) -- (3.444875,1.383255) -- (3.460750,1.381861) -- (3.476625,1.380372) -- (3.492500,1.378785) -- (3.508375,1.377094) -- (3.524250,1.375295) -- (3.540125,1.373385) -- (3.556000,1.371358) -- (3.571875,1.369211) -- (3.587750,1.366939) -- (3.603625,1.364540) -- (3.619500,1.362008) -- (3.635375,1.359342) -- (3.651250,1.356536) -- (3.667125,1.353588) -- (3.683000,1.350495) -- (3.698875,1.347253) -- (3.714750,1.343860) -- (3.730625,1.340313) -- (3.746500,1.336610) -- (3.762375,1.332747) -- (3.778250,1.328723) -- (3.794125,1.324536) -- (3.810000,1.320183) -- (3.825875,1.315663) -- (3.841750,1.310975) -- (3.857625,1.306116) -- (3.873500,1.301085) -- (3.889375,1.295882) -- (3.905250,1.290506) -- (3.921125,1.284955) -- (3.937000,1.279229) -- (3.952875,1.273327) -- (3.968750,1.267250) -- (3.984625,1.260997) -- (4.000500,1.254569) -- (4.016375,1.247965) -- (4.032250,1.241186) -- (4.048125,1.234232) -- (4.064000,1.227105) -- (4.079875,1.219806) -- (4.095750,1.212335) -- (4.111625,1.204693) -- (4.127500,1.196883) -- (4.143375,1.188906) -- (4.159250,1.180763) -- (4.175125,1.172457) -- (4.191000,1.163990) -- (4.206875,1.155363) -- (4.222750,1.146580) -- (4.238625,1.137643) -- (4.254500,1.128555) -- (4.270375,1.119318) -- (4.286250,1.109936) -- (4.302125,1.100412) -- (4.318000,1.090748) -- (4.333875,1.080950) -- (4.349750,1.071019) -- (4.365625,1.060961) -- (4.381500,1.050778) -- (4.397375,1.040475) -- (4.413250,1.030055) -- (4.429125,1.019524) -- (4.445000,1.008885) -- (4.460875,0.998142) -- (4.476750,0.987301) -- (4.492625,0.976365) -- (4.508500,0.965340) -- (4.524375,0.954231) -- (4.540250,0.943041) -- (4.556125,0.931777) -- (4.572000,0.920443) -- (4.587875,0.909044) -- (4.603750,0.897586) -- (4.619625,0.886073) -- (4.635500,0.874512) -- (4.651375,0.862906) -- (4.667250,0.851263) -- (4.683125,0.839586) -- (4.699000,0.827882) -- (4.714875,0.816156) -- (4.730750,0.804413) -- (4.746625,0.792659) -- (4.762500,0.780900) -- (4.778375,0.769141) -- (4.794250,0.757387) -- (4.810125,0.745644) -- (4.826000,0.733918) -- (4.841875,0.722214) -- (4.857750,0.710537) -- (4.873625,0.698894) -- (4.889500,0.687288) -- (4.905375,0.675727) -- (4.921250,0.664214) -- (4.937125,0.652756) -- (4.953000,0.641357) -- (4.968875,0.630023) -- (4.984750,0.618759) -- (5.000625,0.607569) -- (5.016500,0.596460) -- (5.032375,0.585435) -- (5.048250,0.574499) -- (5.064125,0.563658) -- (5.080000,0.552915) -- (5.095875,0.542276) -- (5.111750,0.531745) -- (5.127625,0.521325) -- (5.143500,0.511022) -- (5.159375,0.500839) -- (5.175250,0.490781) -- (5.191125,0.480850) -- (5.207000,0.471052) -- (5.222875,0.461388) -- (5.238750,0.451864) -- (5.254625,0.442482) -- (5.270500,0.433245) -- (5.286375,0.424157) -- (5.302250,0.415220) -- (5.318125,0.406437) -- (5.334000,0.397810) -- (5.349875,0.389343) -- (5.365750,0.381037) -- (5.381625,0.372894) -- (5.397500,0.364917) -- (5.413375,0.357107) -- (5.429250,0.349465) -- (5.445125,0.341994) -- (5.461000,0.334695) -- (5.476875,0.327568) -- (5.492750,0.320614) -- (5.508625,0.313835) -- (5.524500,0.307231) -- (5.540375,0.300803) -- (5.556250,0.294550) -- (5.572125,0.288473) -- (5.588000,0.282571) -- (5.603875,0.276845) -- (5.619750,0.271294) -- (5.635625,0.265918) -- (5.651500,0.260715) -- (5.667375,0.255684) -- (5.683250,0.250825) -- (5.699125,0.246137) -- (5.715000,0.241617) -- (5.730875,0.237264) -- (5.746750,0.233077) -- (5.762625,0.229053) -- (5.778500,0.225190) -- (5.794375,0.221487) -- (5.810250,0.217940) -- (5.826125,0.214547) -- (5.842000,0.211305) -- (5.857875,0.208212) -- (5.873750,0.205264) -- (5.889625,0.202458) -- (5.905500,0.199792) -- (5.921375,0.197260) -- (5.937250,0.194861) -- (5.953125,0.192589) -- (5.969000,0.190442) -- (5.984875,0.188415) -- (6.000750,0.186505) -- (6.016625,0.184706) -- (6.032500,0.183015) -- (6.048375,0.181428) -- (6.064250,0.179939) -- (6.080125,0.178545) -- (6.096000,0.177240) -- (6.111875,0.176019) -- (6.127750,0.174879) -- (6.143625,0.173813) -- (6.159500,0.172817) -- (6.175375,0.171886) -- (6.191250,0.171014) -- (6.207125,0.170197) -- (6.223000,0.169428) -- (6.238875,0.168704) -- (6.254750,0.168017) -- (6.270625,0.167364) -- (6.286500,0.166738) -- (6.302375,0.166134) -- (6.318250,0.165547) -- (6.334125,0.164971) -- (6.350000,0.164400);
\draw[covercurve,coverblue] (0.000000,2.630400) -- (0.981160,2.630400);
\draw[covercurve,coverblue] (0.981160,2.137200) -- (1.762185,2.137200);
\draw[covercurve,coverblue] (1.762185,1.644000) -- (3.175000,1.644000);
\draw[covercurve,coverblue] (3.175000,1.150800) -- (4.587815,1.150800);
\draw[covercurve,coverblue] (4.587815,0.657600) -- (5.368840,0.657600);
\draw[covercurve,coverblue] (5.368840,0.164400) -- (6.350000,0.164400);
\draw[coverblue!55,line width=.55pt,densely dotted] (0.981160,2.630400) -- (0.981160,2.137200);
\draw[coverblue!55,line width=.55pt,densely dotted] (1.762185,2.137200) -- (1.762185,1.644000);
\draw[coverblue!55,line width=.55pt,densely dotted] (3.175000,1.644000) -- (3.175000,1.150800);
\draw[coverblue!55,line width=.55pt,densely dotted] (4.587815,1.150800) -- (4.587815,0.657600);
\draw[coverblue!55,line width=.55pt,densely dotted] (5.368840,0.657600) -- (5.368840,0.164400);
\draw[covermark] (3.232000,1.150800) -- (3.372000,1.150800);
\draw[covermark] (3.232000,1.392372) -- (3.372000,1.392372);
\draw[covermark] (3.302000,1.150800) -- (3.302000,1.392372);
\node[anchor=north] at (3.302000,1.020800) {$O(u)$};
\end{scope}
\begin{scope}[shift={(8.050000,0.000000)}]
\draw[coveraxis] (0.000000,2.900000) -- (0,0) -- (6.430000,0.000000);
\node[rotate=90] at (-0.580000,1.450000) {averaged slope};
\draw[coveraxis] (-0.045000,1.397400) -- (0.045000,1.397400);
\node[anchor=east] at (-0.065000,1.397400) {$0$};
\draw[coveraxis] (0.000000,0.000000) -- (0.000000,-0.055000);
\node[anchor=north] at (0.000000,-0.100000) {$0$};
\draw[coveraxis] (6.350000,0.000000) -- (6.350000,-0.055000);
\node[anchor=north] at (6.350000,-0.100000) {$1$};
\node[anchor=north] at (3.175000,-0.100000) {$q_1$};
\draw[covercurve,coverblue] (0.000000,2.630400) -- (0.450175,2.630400) -- (1.078197,2.137200) -- (1.308445,2.137200) -- (1.936467,1.644000) -- (2.860989,1.644000) -- (3.489011,1.150800) -- (4.413533,1.150800) -- (5.041555,0.657600) -- (5.271803,0.657600) -- (5.899825,0.164400) -- (6.350000,0.164400);
\draw[covercurve,coverpurple] (0.000000,2.630400) -- (0.605243,2.630400) -- (1.233265,2.137200) -- (1.773646,2.137200) -- (2.401668,1.644000) -- (2.705922,1.644000) -- (3.333944,1.150800) -- (3.948332,1.150800) -- (4.576354,0.657600) -- (5.426870,0.657600) -- (6.054892,0.164400) -- (6.350000,0.164400);
\draw[covermark] (1.744286,1.739952) -- (1.884286,1.739952);
\draw[covermark] (1.744286,2.105285) -- (1.884286,2.105285);
\draw[covermark] (1.814286,1.739952) -- (1.814286,2.105285);
\node[anchor=south] at (1.814286,2.235285) {$O(u)$};
\end{scope}
\node[anchor=south west] at (0.00,8.10)
  {\textbf{(a)} Discretizing the slopes};
\node[anchor=south west] at (8.05,8.10)
  {\textbf{(b)} Approximating the heights};
\node[anchor=south west] at (0.00,3.18)
  {\textbf{(c)} Slope error};
\node[anchor=south west] at (8.05,3.18)
  {\textbf{(d)} Error after averaging};

\begin{scope}[shift={(0,4.80)}]
  \draw[covercurve,covergreen] (.20,-.83) -- (.70,-.83);
  \node[anchor=west] at (.83,-.83) {Bayes risk};
  \draw[covercurve,coverblue] (3.40,-.83) -- (3.90,-.83);
  \node[anchor=west] at (4.03,-.83) {Lower envelope};
\end{scope}
\begin{scope}[shift={(8.05,4.80)}]
  \draw[covercurve,coverblue] (.20,-.83) -- (.70,-.83);
  \node[anchor=west,align=left] at (.83,-.83) {Before height\\approximation};
  \draw[covercurve,coverpurple] (3.40,-.83) -- (3.90,-.83);
  \node[anchor=west,align=left] at (4.03,-.83) {After height\\approximation};
\end{scope}
\begin{scope}
  \draw[covercurve,covergreen] (.20,-.83) -- (.70,-.83);
  \node[anchor=west,align=left] at (.83,-.83) {Decision\\weight};
  \draw[covercurve,coverblue] (3.40,-.83) -- (3.90,-.83);
  \node[anchor=west,align=left] at (4.03,-.83) {Slope\\approximation};
\end{scope}
\begin{scope}[shift={(8.05,0)}]
  \draw[covercurve,coverblue] (.20,-.83) -- (.70,-.83);
  \node[anchor=west,align=left] at (.83,-.83) {Before height\\approximation};
  \draw[covercurve,coverpurple] (3.40,-.83) -- (3.90,-.83);
  \node[anchor=west,align=left] at (4.03,-.83) {After height\\approximation};
\end{scope}
\end{tikzpicture}
}%
\endgroup

%% file: sections/04-lower.tex
\section{Lower bounds by forcing memorization}
\label{sec:lower-bounds}

One of the first observations about omnipredictors is that $p^*$ is an omnipredictor \cite{gopalanetal2022}.
However, learning a complicated $p^*$ can be statistically infeasible.
For example, assign independent fair binary labels to $N$ equally likely contexts and keep these labels fixed.
Averaged over the random labeling and a training sample of size $n$, every estimator of $p^*_1(x)=\Pr[y=1\mid x]$ has population squared error at least $(1-n/N)/4$, since each unobserved label remains a fair bit.
Thus, when $n\ll N$, even approximating the conditional label probabilities to small squared error is impossible.
This difficulty motivates the question: do \emph{statistically efficient} omnipredictors exist?

In the binary setting the answer is strongly affirmative: omnipredictors can be learned at nearly the same statistical rate as minimizing a single loss \emph{regardless of the complexity of the underlying Bayes rule}~\citep{okoroaforetal2025}.
For a fixed finite benchmark class $\cH$, the $K=2$ case of Theorem~\ref{thm:upper} gives an algorithm that uses
\[
\widetilde{O}\!\left(\frac{\log(2|\cH|)}{\eps^2}\right)
\]
samples and achieves expected omniprediction error at most $\eps$ for all bounded Lipschitz losses, roughly the same statistical rate as minimizing a single loss. The bound depends on the benchmark
class, but not on the complexity of $p^*(x)=\Pr[y=1\mid x]$. In particular, it holds in the agnostic learning setting where we make no assumption that $p^*$ belongs to $\cH$.

For multiclass prediction, minimizing a single bounded loss against a finite class $\cH$ still takes only $O(\log(2|\cH|)/\eps^2)$ samples for expected excess loss at most $\eps$.
In contrast, we show that the sample complexity of multiclass omniprediction for Lipschitz losses grows as $(1/\eps)^{K -1}$ even when the hypothesis class is small.

Our lower bounds show how broad multiclass loss classes can force an omnipredictor  to memorize significant information about the Bayes rule.
We formalize this notion of memorization by constructing distributions determined by independent hidden signs and show that, given any predictor with small omniprediction error, we can accurately recover most of these signs.
In some sense, there are just too many losses in high dimensions; in particular, we can construct a hard distribution over choice of $p^*$ with large support, where for each supported Bayes rule, there is a loss in the simple class that ``captures'' the $p^*$, requiring the omnipredictor to memorize it. 
Much of the technical novelty of our lower bounds comes from finding these simple subclasses of several natural loss classes that force memorization of $p^*$. 

Section~\ref{subsec:reconstruction-template} formalizes sign memorization and collects the tools shared by our lower bounds. Section~\ref{sec:lipschitz-lower-bound} proves tight lower bounds for omniprediction with respect to $\cL_{\mathrm{Lip}}$, even with a single hypothesis. Section~\ref{sec:lower-draft} shows a barrier to Loss OI: $\cL_{\mathrm{All}}$ Decision OI together with a single multiaccuracy condition is already statistically expensive. Section~\ref{sec:unlearnable} shows that omniprediction for all proper losses is unlearnable for $K\ge3$, even against a known class of two hypotheses, and Section~\ref{sec:proper-two-comparator-lower} gives a lower bound for Lipschitz proper losses.

\subsection{Forcing the predictor to remember hidden signs}
\label{subsec:reconstruction-template}

In each construction, the distribution is determined by $M$ independent
binary choices. At each context, one choice specifies either a
deterministic label or the direction of a small perturbation of the
conditional label distribution. We show that small regret lets us
recover at least three quarters of these choices on average, using only
the learned output.

The challenge is that omniprediction controls an average over contexts.
Poor performance at one context can be offset by better performance
elsewhere. We choose losses for which a benchmark minimizes true expected
loss at every context, so local excess losses are nonnegative. This lets
us make mistakes in the hidden signs accumulate into global
omniprediction regret.

Once most of the hidden signs can be reconstructed, a sample lower bound
follows. Even when each observed label reveals its context's sign
completely, this requires $\Omega(M)$ examples. When the two possible
label distributions are only $\eta$ apart, the requirement in our
constructions rises to $\Omega_K(M/\eta^2)$. The following lemma gives
both bounds; its proof is deferred to
Appendix~\ref{subsec:sign-information}.

\begin{lemma}[Samples needed for sign decoding]
\label{lem:sign-recovery-samples}
Fix $M$ distinct contexts $x_1,\ldots,x_M$ and any distribution on them.
Choose independent fair bits $\sigma_1,\ldots,\sigma_M$.
Under $\cD_\sigma$, the context
distribution is fixed, and $\sigma_i$ selects one of two fixed label
distributions at $x_i$.

Let $s$ consist of $n$ independent examples from $\cD_\sigma$.
Suppose a decoder given $s$, possibly using fresh randomness, returns
$\widehat{\sigma}$ satisfying
\[
\E[d_{\mathrm{H}}(\widehat{\sigma},\sigma)]\le\delta M,
\qquad 0\le\delta<\tfrac{1}{2},
\]
where the expectation includes the hidden bits, the sample, and the
decoder's randomness. Then
\[
n\ge(1-2\delta)M.
\]
Moreover, suppose the two possible label distributions at each context
are at Euclidean distance at most $\eta>0$, and their average assigns
probability at least $1/(2K)$ to every label. Then
\[
n=\Omega_{K,\delta}(M/\eta^2).
\]
\end{lemma}

The constructions establish recovery for every fixed sign assignment.
They use the learned predictor $p$, or the returned decision rules in the
Lipschitz proper-loss result, together with the known construction.

\paragraph{Well-spaced grids in the simplex.}
We use well-spaced grid points as contexts so that the losses can assign
separate costs to mistakes at different contexts. We want many hidden
signs, but the spacing must also allow the losses to penalize treating
nearby contexts alike. Some constructions
use a grid in the full simplex. Others use the slice $x_0=x_1$, which
has one fewer free coordinate. Keeping these two label probabilities
equal lets us encode a hidden sign by increasing one and decreasing
the other, perpendicular to the grid. The following lemma gives both grids.
\begin{lemma}[Regular grids in the simplex]
\label{lem:simplex-grids}
Fix $K\ge2$. For all sufficiently small $s>0$, the region
\[
\{x\in\Delta_K:x_y\ge1/(2K)\text{ for every }y\}
\]
contains a grid with $\Theta_K(s^{-(K-1)})$ points. The intersection
of this region with the slice $x_0=x_1$ contains a grid with
$\Theta_K(s^{-(K-2)})$ points. In each grid, the free coordinates vary
in steps of $s$, and distinct points have Euclidean distance at least $s$.
\end{lemma}

\begin{proof}
Choose each free coordinate independently from
\[
\frac{1}{K}+s\left\{0,\ldots,
\left\lfloor\frac{1}{2K^2s}\right\rfloor\right\}.
\]
For the first grid, choose $x_1,\ldots,x_{K-1}$ and set
$x_0=1-\sum_{y=1}^{K-1}x_y$. For the second, choose
$x_2,\ldots,x_{K-1}$ and set
$x_0=x_1=(1-\sum_{y=2}^{K-1}x_y)/2$.
Each free coordinate lies between $1/K$ and $1/K+1/(2K^2)$,
so the remaining coordinates are at least $1/(2K)$.
There are $\Theta_K(s^{-1})$ choices per free coordinate, giving the
stated counts, and two distinct points differ by at least $s$ in a
free coordinate.
\end{proof}

\subsection{Lipschitz losses}
\label{sec:lipschitz-lower-bound}

\begin{theorem}
\label{thm:lipschitz-omni-lower-bound}
\label{thm:lipschitz-ridge}
Fix \(K\ge2\). For every sufficiently small \(\varepsilon>0\), there is a finite context space \(\cX\subseteq\Delta_K\) such that the following holds. Let \(h_{\mathrm{id}}(x)=x\). Consider a learner that returns a possibly randomized predictor \(p\) from \(n\) independent samples drawn from \(\cD\). If, for every distribution \(\cD\) on this context and label space,
\[
\E\!\left[
\OmniReg_{\cL_{\mathrm{Lip}},\{h_{\mathrm{id}}\};\cD}(p)
\right]\le\varepsilon,
\]
then the learner must use
\begin{equation}
n=\Omega_K\!\left(
\varepsilon^{-\max\{K-1,(K+2)/2\}}
\right)
\label{eq:combined-lipschitz-lower-bound}
\end{equation}
samples.

\end{theorem}

For fixed $K$, the two constructions below together match the $\varepsilon$-dependence of Theorem~\ref{thm:upper}, up to logarithmic factors, using only the identity benchmark.
The constructions trade off the number of hidden labels or signs against the number of observations needed to learn each one.

The first construction places \(\Theta_K(\varepsilon^{-(K-1)})\) hidden deterministic labels on a grid in the full simplex with spacing proportional to \(\varepsilon\).
One observation at a context reveals its label.
Small omniprediction error forces recovery of at least three quarters of these labels on average, requiring \(\Omega_K(\varepsilon^{-(K-1)})\) samples.

The second construction uses a grid on the slice \(x_0=x_1\) with spacing proportional to \(\sqrt{\varepsilon}\), giving \(\Theta_K(\varepsilon^{-(K-2)/2})\) contexts.
At each context, a hidden sign changes the two label probabilities by order \(\varepsilon\) in the direction \(e_1-e_0\).
Recovering a sign with probability at least \(3/4\) takes order \(\varepsilon^{-2}\) observations at its context.
Small omniprediction error again forces recovery of at least three quarters of the signs on average, now requiring
\[
n=\Omega_K\!\left(\varepsilon^{-(K-2)/2}\cdot\varepsilon^{-2}\right)
 =\Omega_K\!\left(\varepsilon^{-(K+2)/2}\right)
\]
samples.

The second construction is stronger for two or three labels, the bounds agree for four labels, and the first is stronger for at least five labels.
For Theorem~\ref{thm:lipschitz-omni-lower-bound}, choose the construction with the larger exponent.

\subsubsection{Proof of the $(1/\eps)^{K-1}$ lower bound}
\paragraph{Proof sketch.}
We take a regular grid of $M=\Theta_K(\eps^{-(K-1)})$ points
$x_1,\ldots,x_M$ in the simplex, separated by a sufficiently large
multiple of $\eps$, and use them as equally likely contexts. Each context
$x_i$ has an independent fair label $\sigma_i\in\{0,1\}$. We show that
small omniprediction error lets us recover most of these labels from the
learned predictor.

For every hidden labeling $\sigma$, we exhibit a loss
$\ell_\sigma\in\cL_{\mathrm{Lip}}$ for which identity is optimal at every
context. It might seem that the predictor could match the identity
hypothesis simply by predicting $p(x)=x$. However, the predictor does
not directly select the downstream action. Instead, the prediction is
converted into a best response that minimizes expected loss under the
predicted distribution.

We seek losses for which identity incurs $1/2-4\eps$ under the true
label at every context, while every fixed action has expected loss at
least $1/2$ under an independent fair label. We also require their
properizations to agree, so this gap applies at an unseen context even
though the loss depends on the hidden labeling.

The main question is how $\ell_\sigma$ can depend on $\sigma$ while
$\ell_\sigma^{\mathrm{pr}}$ does not. As $a$ varies over $\Delta_K$,
$\ell_\sigma(a,\cdot)$ ranges over the same set for every $\sigma$,
although the actions attaining those label losses may change.

Set $\beta=16\eps$.
The losses have the form
\[
  \ell_\sigma(a,y)
  =\frac{1}{2}+\frac{f_\sigma(a)^2}{4\beta}
   -\frac{f_\sigma(a)\tau(y)}{2},
\]
where $f_\sigma:\Delta_K\to[-\beta,\beta]$, $\tau(0)=-1$, and $\tau(y)=1$ for $y\ne0$.
For a fixed $\sigma$ and any action $a$,
\[
\E_{y\sim\operatorname{Ber}(1/2)}
\bigl[\ell_\sigma(a,y)\bigr]
=\frac{1}{2}+\frac{f_\sigma(a)^2}{4\beta}
\ge\frac{1}{2},
\]
because $\tau(y)$ has mean zero and the quadratic term is nonnegative.
For a known outcome $y$, the minimum is $1/2-\beta/4$, attained when $f_\sigma(a)=\beta\tau(y)$.
Prescribing $f_\sigma(x_i)=\beta\tau(\sigma_i)$ therefore makes identity optimal.

The hidden labels determine these prescribed values, but we ensure that every $f_\sigma$ takes every value in $[-\beta,\beta]$.
A best response to a prediction $p$ minimizes the same quadratic over the same interval.
Its unique minimizer gives
\[
f_\sigma\bigl(\mathrm{BR}_{\ell_\sigma}(p)\bigr)=\beta(1-2p_0).
\]
Although the selected action can depend on $\sigma$, its losses for all labels depend only on $p$.
Thus the properization is the same for every hidden labeling.

At a context $x_i$ absent from the sample, condition on the sample and all randomness used to produce the prediction.
The label $\sigma_i$ remains a fair bit.
Since the properization is independent of the hidden labeling, the fair-label calculation gives expected loss at least $1/2$.
Identity has loss $1/2-\beta/4$, so an unobserved context costs expected excess loss at least $\beta/4$.

Completing the square gives the common properization
\[
\ell_\sigma^{\mathrm{pr}}(p,y)
=\frac{1}{2}-\frac{\beta}{4}+\beta\bigl(p_0-\mathbf1_{\{y=0\}}\bigr)^2.
\]
For the formal recovery argument, the decoder returns label $0$ when $p_0(x_i)\ge1/2$, and label $1$ otherwise.
Thus every decoding error costs at least $\beta/4=4\eps$ more than identity, while excess loss is nonnegative at every other context.
Small average regret therefore forces most labels to be decoded correctly.
This decoder uses only the learned predictions, without knowing the hidden labeling or its associated loss.

Appendix~\ref{app:lower} gives the
loss construction and the full proof of the
$\Omega_K(\eps^{-(K-1)})$ sample lower bound.

\subsubsection{Proof of the $(1/\eps)^{K/2+1}$ lower bound}
\label{subsec:lipschitz-ridge}

We now implement the noisy-sign construction sketched in
Section~\ref{subsec:technical-lower-bounds}.
The key is to keep the identity action optimal under the true
label distribution while adding a decoy that beats identity
under predictions on the slice $p_0=p_1$ or on the wrong side of it.
The grid spacing makes actions associated with other contexts
more costly under the true label distribution, and the distance
penalty keeps every best response among the specified actions.
Together, these properties turn an incorrectly predicted sign
into excess loss.

Fix $0<\beta\le1/(4K)$; the proof below takes $\beta=600K\eps$.

\paragraph{Hard distribution.}

By Lemma~\ref{lem:simplex-grids}, take a grid $\cX$
in the slice $x_0=x_1$, with pairwise distances at least
$8\sqrt{\beta}$ and every coordinate at least $1/(2K)$. Then
\[
M:=|\cX|
=\Theta_K\!\left(\beta^{-(K-2)/2}\right).
\]

For each assignment
$\sigma\colon\cX\to\{-1,1\}$, let
$\cD_\sigma$ sample contexts uniformly from
$\cX$, with conditional label distribution
\[
p^*(x)=x+\sigma(x)\beta(e_1-e_0).
\]
We use the identity benchmark $h_{\mathrm{id}}(x)=x$ and $\cH=\{h_{\mathrm{id}}\}$.

\paragraph{Hard losses.}

For each sign assignment $\sigma$, we construct a loss whose absolute
values and Lipschitz constants are $O_K(1)$, then rescale it to belong
to $\cL_{\mathrm{Lip}}$. For each context $x$, add the action
\[
a(x)=x+\frac{\sigma(x)}{4K}(e_1-e_0).
\]
This lies in $\Delta_K$, since every coordinate of $x$ is at least
$1/(2K)$. On
\[
A=\{x,a(x):x\in\cX\}
\]
define
\[
\ell_\sigma(x,y)=\frac{1}{2}\|x-e_y\|_2^2,
\]
\[
\ell_\sigma(a(x),y)
=
\ell_\sigma(x,y)
+\sigma(x)
 \bigl(\mathbf1_{\{y=1\}}-\mathbf1_{\{y=0\}}\bigr)
-\beta.
\]

Since $\tfrac{1}{2}\|x-e_y\|_2^2\in[0,1]$ and $\beta\le1/8$, all these
assigned loss values lie in $[-3,3]$.

For $a\in\Delta_K\setminus A$, extend the loss by adding a
penalty for distance:
\[
\ell_\sigma(a,y)
=
\min_{a'\in A}
\bigl\{\ell_\sigma(a',y)+72K\|a-a'\|_2\bigr\}.
\]

The following lemma collects the properties of these losses used below
and in Section~\ref{sec:lower-draft}. Its proof is in
Appendix~\ref{app:lipschitz-ridge-proof}.

\begin{lemma}[Ridge losses]\label{lem:ridge-losses}
For every sign assignment $\sigma$ and every context $x\in\cX$:
\begin{enumerate}
\item[(i)] $\ell_\sigma(x,y)=\frac12\|x-e_y\|_2^2$ for every label $y$;
\item[(ii)] the action $x$ minimizes expected loss under $p^*(x)$ over
all of $\Delta_K$;
\item[(iii)] for every prediction $p\in\Delta_K$ with
$\sigma(x)(p_1-p_0)\le0$, every best response of $\ell_\sigma$ to $p$ has
expected loss under $p^*(x)$ at least $\beta$ greater than that of $x$;
\item[(iv)] $\ell_\sigma/(150K)\in\cL_{\mathrm{Lip}}$.
\end{enumerate}
\end{lemma}

Let $\cL_{\mathrm{ridge}}:=\{\ell_\sigma/(150K):\sigma\colon\cX\to\{-1,1\}\}$.
By item~(iv), $\cL_{\mathrm{ridge}}\subseteq\cL_{\mathrm{Lip}}$, so the
following proposition proves the second bound in
Theorem~\ref{thm:lipschitz-omni-lower-bound}.

\begin{proposition}\label{prop:ridge-lower-bound}
Take $\beta=600K\eps$, with $\eps$ small enough that $\beta\le1/(4K)$.
Suppose a learner given $n$ independent samples from $\cD_\sigma$ returns
a possibly randomized predictor $p$ with
$\E[\OmniReg_{\cL_{\mathrm{ridge}},\{h_{\mathrm{id}}\};\cD_\sigma}(p)]\le\eps$ for
every sign assignment $\sigma$. Then
$n=\Omega_K(\eps^{-(K+2)/2})$.
\end{proposition}

\begin{proof}[Proof of Proposition~\ref{prop:ridge-lower-bound}]
We first recover the hidden signs from the predictor.

Let $s\sim\cD_\sigma^n$, and let $p$ be the learner's output.
Evaluate $p$ once at each context, using fresh independent
randomness if $p$ is randomized. The decoder returns
\[
\widehat{\sigma}(x)=
\begin{cases}
+1,&p_1(x)\ge p_0(x),\\
-1,&p_1(x)<p_0(x).
\end{cases}
\]

Each decoding error implies $\sigma(x)(p_1(x)-p_0(x))\le0$.
By Lemma~\ref{lem:ridge-losses}(iii), every best response then has true excess loss
at least $\beta$.
Positive rescaling preserves the set of best responses.
For the loss $\ell_\sigma/(150K)$, each decoding error therefore
incurs true excess loss at least $\beta/(150K)$, while all other
conditional excess losses are nonnegative by Lemma~\ref{lem:ridge-losses}(ii).

Averaging over the prediction randomness and the training run,
and applying the learner's guarantee (the loss $\ell_\sigma/(150K)$ belongs to $\cL_{\mathrm{ridge}}$), gives for every fixed
assignment $\sigma$,
\[
\frac{\beta}{150KM}
\E[d_{\mathrm{H}}(\widehat{\sigma},\sigma)]
\le
\E\!\left[
\OmniReg_{\cL_{\mathrm{ridge}},\cH;\cD_\sigma}(p)
\right]
\le\varepsilon.
\]
Our choice $\beta=600K\varepsilon$ gives expected Hamming error
at most $M/4$.

\paragraph{Completing the lower bound.}

At each context, the two conditional label distributions are distance
$2\sqrt{2}\beta$ apart, and their midpoint is $x$, whose coordinates are
at least $1/(2K)$. Averaging over independent fair signs and applying
the noisy bound in Lemma~\ref{lem:sign-recovery-samples} with
$\delta=1/4$ and $\eta=2\sqrt{2}\beta$ gives
\[
n=\Omega_K\!\left(\frac{M}{\beta^2}\right)
=\Omega_K\!\left(\varepsilon^{-(K+2)/2}\right),
\]
using $M=\Theta_K(\beta^{-(K-2)/2})$ and
$\beta=600K\varepsilon$.
\end{proof}

\subsubsection{Dependence on the benchmark class}

The preceding constructions establish the cost of supporting all
Lipschitz losses even against a single known benchmark.
To complete the comparison with Theorem~\ref{thm:upper}, we show
that the $\log(2|\cH|)/\eps^2$ dependence on the benchmark class is
also necessary in the worst case.

\begin{theorem}[Lower bound for finite benchmark classes]
\label{thm:finite-class-lower-bound}
Fix $K\ge2$. For every sufficiently small $\varepsilon>0$ and every
integer $N\ge1$, there are a finite context space
$\cX\subseteq\Delta_K$ and a class $\cH$ of $N$ hypotheses
$\cX\to\Delta_K$ with the following property.
Any learner that uses $n$ independent samples from $\cD$ and
returns a possibly randomized predictor $p$ satisfying
\[
 \mathbb E\bigl[\OmniReg_{\cL_{\mathrm{Lip}},\cH;\cD}(p)\bigr]
 \le\varepsilon
\]
for every distribution $\cD$ on $\cX\times\cY$ must satisfy
\[
 n=\Omega_K\!\left(
 \varepsilon^{-\max\{K-1,(K+2)/2\}}
 +\frac{\log(2N)}{\varepsilon^2}\right).
\]
\end{theorem}

\begin{proof}
Theorem~\ref{thm:lipschitz-omni-lower-bound} gives the first term
with one benchmark. Adding distinct hypotheses can only increase
omniprediction error, so that lower bound also holds for a class of
exactly $N$ hypotheses.

For $N\ge2$, set $M=\lfloor\log_2N\rfloor$ and take $M$ distinct
contexts $x_1,\ldots,x_M\in\Delta_K$. For each
$\sigma\in\{\pm1\}^M$, let $h_\sigma(x_i)=e_1$ if $\sigma_i=1$
and $h_\sigma(x_i)=e_0$ otherwise. Include these $2^M$ hypotheses
in a class $\cH$ of size $N$, adding distinct hypotheses if needed.
Use the single loss
\[
 \ell(a,y)=\bigl|a_1-\mathbf1_{\{y=1\}}\bigr|,
\]
which is $[0,1]$-valued and $1$-Lipschitz in the Euclidean norm.
Let $\cD_\sigma$ have uniform contexts and labels in $\{0,1\}$, with
\[
 \Pr_{\cD_\sigma}[y=1\mid x_i]
 =\frac12+4\varepsilon\sigma_i,
\]
taking $\varepsilon\le1/16$. For every action $a\in\Delta_K$,
\[
 \mathbb E_{y\mid x_i}
 \bigl[\ell(a,y)-\ell(h_\sigma(x_i),y)\bigr]
 =8\varepsilon\bigl|a_1-\mathbf1_{\{\sigma_i=1\}}\bigr|.
\]
In particular, $h_\sigma$ minimizes true expected loss at every context.

Evaluate the learned predictor once at each context and let
$a_i=\mathrm{BR}_\ell(p(x_i))$. Decode $\widehat\sigma_i=1$ when
$(a_i)_1\ge1/2$, and $\widehat\sigma_i=-1$ otherwise.
Every decoding mistake incurs excess loss at least $4\varepsilon$.
Thus, for every fixed $\sigma$,
\[
 \frac{4\varepsilon}{M}
 \mathbb E[d_{\mathrm H}(\widehat\sigma,\sigma)]
 \le
 \mathbb E\bigl[
 \OmniReg_{\cL_{\mathrm{Lip}},\cH;\cD_\sigma}(p)\bigr]
 \le\varepsilon.
\]
Averaging over independent fair signs gives expected Hamming error
at most $M/4$. The two conditional label distributions are
$8\sqrt2\,\varepsilon$ apart and have midpoint uniform on
$\{0,1\}$. The binary case of
Lemma~\ref{lem:sign-recovery-samples}, with $\delta=1/4$, therefore gives
\[
 n=\Omega(M/\varepsilon^2)
  =\Omega(\log N/\varepsilon^2).
\]

For $N\ge2$, $\log(2N)\le2\log N$, and the maximum of the two
lower bounds is within a constant factor of their sum. Use the
class from the construction giving the larger lower bound.
For $N=1$, the first term already dominates $\varepsilon^{-2}$.
\end{proof}

Together with Theorem~\ref{thm:upper}, this determines the minimax sample complexity for expected omniprediction error at most $\varepsilon$, up to logarithmic factors for each fixed $K$. The worst case ranges over context spaces, benchmark classes of
size $N$, and data distributions.

\subsection{Proper calibration and identity multiaccuracy}
\label{sec:lower-draft}

Our upper bounds obtain omniprediction by simultaneously satisfying
proper calibration and multiaccuracy for the tests determined by the
losses and benchmarks, using~\eqref{eq:omni-pcal-ma}. This is the approach
used for binary omniprediction by \citet{okoroaforetal2025}, building on
the loss-OI reduction of \citet{gopalanetal2023loss}.

Proper calibration alone is easy to learn by bundling all contexts into
one prediction and predicting the empirical mean label vector everywhere.
This uses $O(K/\varepsilon^2)$ samples for expected error $\varepsilon$.
A single bounded multiaccuracy test also needs only
$O(1/\varepsilon^2)$ samples. However, we show that requiring both
guarantees from the same predictor in the multiclass setting can make
the exponent of $1/\varepsilon$ grow linearly with $K$, even when the
only multiaccuracy test is identity. For contexts in $\Delta_K$,
this error is
\[
\MA_{\mathrm{id}}(p)
=\left|\E_{(x,y)\sim\cD}
\bigl[\langle x,e_y-p(x)\rangle\bigr]\right|.
\]

\begin{theorem}
\label{thm:iid-lower-draft}
Fix $K\ge2$. Suppose that, for every distribution $\cD$ on
$\Delta_K\times\cY$, a learner given $n$ independent samples outputs
a possibly randomized predictor $p$ with
\[
\E[\operatorname{PCal}_K(p)]\le\varepsilon,
\qquad
\E[\MA_{\mathrm{id}}(p)]\le\varepsilon.
\]
For all sufficiently small $\varepsilon>0$,
\[
n=\Omega_K\!\left(\varepsilon^{-(K+2)/2}\right).
\]
\end{theorem}

\begin{proof}
We exhibit a loss class for which all hypothesis-OI correlations are the same constant multiple of the identity correlation.
The loss-OI reduction then turns proper calibration and identity multiaccuracy into omniprediction for this class, allowing us to apply the second Lipschitz lower bound.

We reuse the losses, identity hypothesis, and hard distribution from Section~\ref{subsec:lipschitz-ridge}, with $\beta=600K\eps'$ for $\eps'=(1+1/(150K))\eps$.
Let $\cL=\cL_{\mathrm{ridge}}$ consist of the normalized losses $\ell_\sigma/(150K)$ from that construction, and let $h_{\mathrm{id}}(x)=x$.
By Lemma~\ref{lem:ridge-losses}(i), for every $\ell\in\cL$ and every context $x\in\cX$,
\[
\ell(x,y)=\frac{1}{2\cdot150K}\|x-e_y\|_2^2.
\]
Consequently,
\[
\Delta_y\ell(x)=\frac{x_0-x_y}{150K}.
\]
Since the coordinates of $e_y-p(x)$ sum to zero,
\[
\langle\Delta\ell(x),e_y-p(x)\rangle
=-\frac{1}{150K}\langle x,e_y-p(x)\rangle.
\]
Thus every hypothesis-OI test gives the same scaled identity correlation, and for every distribution on $\cX\times\cY$ and every predictor $p$,
\[
\HypOI_{\cL,\{h_{\mathrm{id}}\}}(p)=\frac{1}{150K}\MA_{\mathrm{id}}(p).
\]
The loss-OI reduction~\eqref{eq:omni-pcal-ma} therefore gives
\[
\OmniReg_{\cL,\{h_{\mathrm{id}}\}}(p)
\le\operatorname{PCal}_K(p)+\frac{1}{150K}\MA_{\mathrm{id}}(p).
\]
Taking expectations over training and applying the two assumptions of the theorem gives
\[
\E\!\left[\OmniReg_{\cL,\{h_{\mathrm{id}}\}}(p)\right]
\le\left(1+\frac{1}{150K}\right)\eps.
\]
Applying Proposition~\ref{prop:ridge-lower-bound} at this accuracy therefore requires
\[
n=\Omega_K\!\left(
\left(\left(1+\frac{1}{150K}\right)\eps\right)^{-(K+2)/2}
\right)
=\Omega_K\!\left(\eps^{-(K+2)/2}\right).
\]
\end{proof}

\input{sections/07-unlearnable}

\input{sections/06-lowerc}

%% file: sections/07-unlearnable.tex
\subsection{Omniprediction is unlearnable for proper losses}
\label{sec:unlearnable}

We now consider omniprediction for proper losses.
With a single hypothesis the identity best response lets us copy a single benchmark with zero regret. However, we show that with two hypotheses, the class becomes unlearnable. We show that, already for $K=3$, no finite sample bound guarantees small expected omniprediction error uniformly over
distributions.

\begin{theorem}
\label{thm:proper-unlearnability}
Let $K=3$. There exist two fixed affine hypotheses
$h_0,h_1:[0,1]\to\Delta_3$ such that, writing
$\cH=\{h_0,h_1\}$, the following holds.
For every sample size $n$ and every learner returning a possibly
randomized predictor $p$ from $n$ independent examples, there is
a finitely supported distribution $\cD$ on $[0,1]\times\{0,1\}$,
with labels a deterministic function of the context, for which
\[
  \E\!\left[
    \OmniReg_{\cL_{\mathrm{prop}},\cH;\cD}(p)
  \right]\ge\frac14.
\]
The expectation is over the training sample and training randomness.
Only $[0,1]$-valued proper losses are needed.

The conclusion also holds if the learner returns a separate,
possibly randomized decision rule $a_\ell$ for each loss $\ell$,
all learned from the same sample. In this case, replace
$\ell(\mathrm{BR}_\ell(p(x)),y)$ by $\ell(a_\ell(x),y)$
in the regret, averaging population losses over action randomness.
\end{theorem}

\begin{proof}
We prove the stronger statement allowing a separate decision rule
$a_\ell$ for each loss $\ell$.

Fix $n$, choose an integer $M>4n$, and set
$x_i=i/M$ for $i=1,\ldots,M$.
For each $\sigma\in\{0,1\}^M$, let $\cD_\sigma$ be uniform on
the labeled examples $(x_i,\sigma_i)$.

Use the two fixed affine hypotheses
\[
  h_0(x)=\left(\frac{x}{4},\frac{x}{4},1-\frac{x}{2}\right),
  \qquad
  h_1(x)=\left(\frac{x+1}{4},\frac{x+1}{4},
                    \frac{1-x}{2}\right).
\]
The $2M$ reports $h_0(x_i),h_1(x_i)$ are all distinct
and have equal first two coordinates.

The construction uses the fact that the tie set $p_0=p_1$ contains infinitely many reports when $K=3$. At such a report, either loss vector $(0,1,0)$ or $(1,0,0)$ is compatible with properness.
We use this freedom to encode arbitrary labels at the
benchmarks' reports.

We now define the losses $\ell_\sigma$.
All losses agree at reports $p=(p_0,p_1,p_2)$ with $p_0\ne p_1$.
If $p_0>p_1$, set
$\ell_\sigma(p,0)=0$ and $\ell_\sigma(p,1)=1$.
If $p_1>p_0$, set
$\ell_\sigma(p,0)=1$ and $\ell_\sigma(p,1)=0$.
Thus the less likely of labels $0$ and $1$ incurs loss one.

At reports with $p_0=p_1$, we choose the losses so that under
$\cD_\sigma$, hypothesis $h_0$ always incurs loss zero and
$h_1$ always incurs loss one.
Specifically, set
\[
  \ell_\sigma(h_0(x_i),0)=\sigma_i,
  \qquad
  \ell_\sigma(h_1(x_i),0)=1-\sigma_i.
\]
At every other report with $p_0=p_1$, set
$\ell_\sigma(p,0)=0$.
For all reports with $p_0=p_1$, set
$\ell_\sigma(p,1)=1-\ell_\sigma(p,0)$.
Finally, set $\ell_\sigma(p,2)=0$ for every report $p$.

To verify propriety, fix a true label distribution $p^*$
and any report $a$.
If $p_0^*\ne p_1^*$, suppose first that $p_0^*>p_1^*$.
Then
\[
\begin{aligned}
  \E_{y\sim p^*}[\ell_\sigma(a,y)]
  &=p_0^*\ell_\sigma(a,0)+p_1^*\ell_\sigma(a,1)\\
  &=p_1^*+(p_0^*-p_1^*)\ell_\sigma(a,0)\\
  &\ge p_1^*
   =\E_{y\sim p^*}[\ell_\sigma(p^*,y)].
\end{aligned}
\]
The case $p_1^*>p_0^*$ follows by interchanging labels $0$ and $1$.
If $p_0^*=p_1^*$, then
\[
  \E_{y\sim p^*}[\ell_\sigma(a,y)]
  =p_0^*\bigl(\ell_\sigma(a,0)+\ell_\sigma(a,1)\bigr)
  =p_0^*
  =\E_{y\sim p^*}[\ell_\sigma(p^*,y)].
\]
Thus every $\ell_\sigma$ is proper.

Now choose $\sigma$ uniformly from $\{0,1\}^M$ and draw
the training sample from $\cD_\sigma$.
Condition on the sample and the learner's training randomness,
fixing the returned decision rules.
For each assignment $\tau\in\{0,1\}^M$, define
\[
  \Reg(\tau):=
  \max_{\substack{\rho\in\{0,1\}^M\\ b\in\{0,1\}}}
  \E_{(x,y)\sim\cD_\tau}
  \bigl[
    \ell_\rho(a_{\ell_\rho}(x),y)
    -\ell_\rho(h_b(x),y)
  \bigr].
\]
The expectation includes action randomness.
The loss family and the returned rules are fixed;
only the distribution used to evaluate them varies with $\tau$.

Let $s\le n$ be the number of distinct observed contexts.
Define $\sigma'$ by keeping the observed labels and flipping
all unseen labels.
The unseen labels remain independent fair bits, so $\sigma$
and $\sigma'$ have the same conditional distribution.

Evaluate both distributions using the same loss $\ell_\sigma$
and the same returned rule $a_{\ell_\sigma}$.
The comparison under $\ell_\sigma$ is included in the regret
under either distribution, since both regrets maximize over
the entire constructed loss family.
Under $\cD_{\sigma'}$, hypothesis $h_1$ is correct at every
unseen context and wrong at every observed context, giving
population loss $s/M$.

The learner uses the same returned rule $a_{\ell_\sigma}$
under both distributions.
At each unseen context the two labels are opposite, and
\[
  \ell_\sigma(a,0)+\ell_\sigma(a,1)=1
  \qquad\text{for every action }a,
\]
also after averaging over action randomness.
The learner's two population losses therefore sum to at least
$(M-s)/M$. Comparing with $h_0$ under the first distribution
and $h_1$ under the second gives
\[
  \Reg(\sigma)+\Reg(\sigma')
  \ge \frac{M-s}{M}-\frac{s}{M}
  =1-\frac{2s}{M}.
\]
The two regrets have the same conditional expectation.
Taking expectations and using $s\le n$ therefore yields
\[
  \E[\Reg(\sigma)]
  \ge \frac{1}{2}-\frac{n}{M}
  >\frac{1}{4}.
\]
This expectation also averages over $\sigma$, so some fixed
$\sigma$ gives expected regret greater than $\frac{1}{4}$
over the training sample and training randomness.
\end{proof}

\begin{corollary}
\label{cor:strict-proper-unlearnability}
With $K=3$ and the same two affine hypotheses,
Theorem~\ref{thm:proper-unlearnability} also holds for the class
of all $[0,1]$-valued strictly proper losses, with lower bound
$\frac{1}{8}$.
This includes the stronger formulation allowing a separate
decision rule for each loss, all learned from the same sample.
\end{corollary}

\begin{proof}
Fix $n$ and use the finite family of proper losses constructed
in the preceding proof.
For each loss $\ell$ in this family, define
\[
  \ell'(p,y)
  =\frac{15}{16}\ell(p,y)
   +\frac{1}{32}\|p-e_y\|_2^2.
\]

We first verify strict propriety.
For a true label distribution $p^*$ and any report $a$,
expanding the squares and using $\E_{y\sim p^*}[e_y]=p^*$ gives
\[
\begin{aligned}
  \E_{y\sim p^*}\!\left[
    \|a-e_y\|_2^2-\|p^*-e_y\|_2^2
  \right]
  &=\|a\|_2^2-2\langle a,p^*\rangle+\|p^*\|_2^2\\
  &=\|a-p^*\|_2^2.
\end{aligned}
\]
Since $\ell$ is proper,
\[
  \E_{y\sim p^*}\bigl[\ell'(a,y)-\ell'(p^*,y)\bigr]
  \ge \frac{1}{32}\|a-p^*\|_2^2.
\]
This is strictly positive whenever $a\ne p^*$, so $\ell'$ is
strictly proper.
It also takes values in $[0,1]$, since
$0\le\ell(p,y)\le1$ and $\|p-e_y\|_2^2\le2$.

Now fix any learner for the strictly proper losses.
Construct a learner for the original finite loss family by
running the given learner on the same training sample and,
for each original loss $\ell$, returning the rule it returns
for $\ell'$.
The preceding proof allows arbitrary decision rules for each
loss, learned from the same sample, so it applies to this learner.
It gives a distribution $\cD$ under which these rules have
expected maximum regret at least $\frac{1}{4}$ when evaluated
using the original losses.

Write $\Reg$ and $\Reg'$ for the maximum population regrets
of these same rules under the original and perturbed loss
families, respectively, on this distribution.
For every report $a$ and label $y$,
\[
  |\ell'(a,y)-\ell(a,y)|
  =\frac{1}{16}
    \left|\frac{1}{2}\|a-e_y\|_2^2-\ell(a,y)\right|\le\frac{1}{16},
\]
because both $\frac{1}{2}\|a-e_y\|_2^2$ and $\ell(a,y)$
lie in $[0,1]$.
Thus the learner's population loss and each benchmark's
population loss change by at most $\frac{1}{16}$.
Taking maxima over the corresponding losses and the same
benchmarks gives
\[
  \Reg'\ge\Reg-\frac{1}{8}
\]
for every training sample and realization of training randomness.
Taking expectations therefore yields
\[
  \E[\Reg']
  \ge \E[\Reg]-\frac{1}{8}
  \ge \frac{1}{4} - \frac{1}{8} = \frac{1}{8}.
\]
All losses in the perturbed family are $[0,1]$-valued and
strictly proper, proving the claim.
\end{proof}

%% file: sections/06-lowerc.tex
\subsection{Lipschitz proper losses}
\label{sec:proper-two-comparator-lower}

The preceding unlearnability construction uses discontinuous
proper losses.
Restricting to $1$-Lipschitz losses restores finite-sample
learnability for finite benchmark classes by
Theorem~\ref{thm:upper}, but the sample complexity can still
have an exponent growing linearly with $K$.
We prove this using two fixed hypotheses.
As in the preceding result, the lower bound holds even when the
learner returns a separate decision rule for each loss, all learned
from the same sample.

\begin{theorem}[Lipschitz proper losses]
\label{thm:proper-two-comparator-lower}
Fix $K\ge2$, and let
$\cL=\cL_{\mathrm{Lip}}\cap\cL_{\mathrm{prop}}$.
For every sufficiently small $\eps>0$, there are a finite context
space $\cX_{\mathrm{prop}}\subseteq\Delta_K$ and two fixed hypotheses
$h_+,h_-:\cX_{\mathrm{prop}}\to\Delta_K$ with the following property.
Write $\cH_{\mathrm{prop}}=\{h_+,h_-\}$.
Any learner given $n$ independent samples and returning a possibly
randomized predictor $p$ satisfying, for every distribution $\cD$ on
$\cX_{\mathrm{prop}}\times\cY$,
\[
  \E\!\left[
    \OmniReg_{\cL,\cH_{\mathrm{prop}};\cD}(p)
  \right]\le\eps
\]
must use
\[
  n=\Omega_K\!\left(\eps^{-(K+1)/2}\right)
\]
samples.

The same bound holds if the learner returns a possibly randomized
decision rule $a_\ell$ for each loss $\ell$, all learned from the
same sample, and the regret is defined using $\ell(a_\ell(x),y)$
in place of $\ell(\mathrm{BR}_\ell(p(x)),y)$.
Population risks average over action randomness, while
$\E_{\mathrm{train}}$ averages over the sample and training randomness.
\end{theorem}

\paragraph{Proof sketch.}
Take the full-simplex grid from Lemma~\ref{lem:simplex-grids}
with spacing $8\alpha$, where $\alpha^2=192\eps$.
It contains $M=\Theta_K(\alpha^{-(K-1)})$ contexts
$x_1,\ldots,x_M$, each with every coordinate at least $1/(2K)$.
Define the two hypotheses by
\[
  h_+(x_i)=x_i+\frac{\alpha}{2\sqrt2}(e_1-e_0),
  \qquad
  h_-(x_i)=x_i-\frac{\alpha}{2\sqrt2}(e_1-e_0).
\]
For sufficiently small $\eps$, both reports lie in $\Delta_K$.
They are distance $\alpha$ apart and have midpoint $x_i$.
Under $\cD_\sigma$, contexts are uniform and a hidden assignment
$\sigma\in\{-1,+1\}^M$ selects the true conditional label
distribution $p^*(x_i)=h_{\sigma_i}(x_i)$.

The key ingredient is a family of proper, $1$-Lipschitz losses
that distinguish the two benchmark reports on a chosen set of
contexts and make them tie elsewhere.
Write $B(a,y)=\tfrac12\|a-e_y\|_2^2$.
Lemma~\ref{lem:proper-selective-losses} constructs a loss
$\ell_J$ for every $J\subseteq[M]$, with
$\ell_J(x_i,y)=B(x_i,y)/3$ and
\[
  \ell_J(h_\pm(x_i),y)=
  \begin{cases}
    B(h_\pm(x_i),y)/3,&i\in J,\\
    B(x_i,y)/3,&i\notin J.
  \end{cases}
\]
The hypotheses and this entire loss family are fixed before
$\sigma$ is chosen.

Fix the decision rules returned on the training sample.
For each candidate assignment $\tau$, evaluate these same rules
under $\cD_\tau$ and define
\[
  \Reg(\tau):=
  \max_{\substack{J\subseteq[M]\\h\in\cH_{\mathrm{prop}}}}
  \E_{(x,y)\sim\cD_\tau}
  \bigl[\ell_J(a_{\ell_J}(x),y)-\ell_J(h(x),y)\bigr].
\]
The expectation includes action randomness.
For any two assignments $\sigma,\tau$, use one loss for the
indices where $(\sigma_i,\tau_i)=(+1,-1)$ and another for the
indices with the opposite disagreement.
For each loss, one fixed benchmark is optimal at every context
under $\cD_\sigma$, and the other is optimal everywhere under
$\cD_\tau$. Thus conditional excess losses cannot cancel.
Properness at the midpoint $x_i$, together with the prescribed
Brier values, gives
\[
  \Reg(\sigma)+\Reg(\tau)
  \ge\frac{\alpha^2}{24M}d_{\mathrm H}(\sigma,\tau),
\]
as proved in Lemma~\ref{lem:proper-assignment-separation}.

Decode the hidden assignment by choosing
$\widehat\sigma\in\argmin_\tau\Reg(\tau)$, using a fixed
rule for ties. This decoder uses only the learned rules and
the known candidate distributions. Since
$\Reg(\widehat\sigma)\le\Reg(\sigma)$,
\[
  \frac{\alpha^2}{24M}
  d_{\mathrm H}(\sigma,\widehat\sigma)
  \le2\Reg(\sigma).
\]
The assumed expected regret bound therefore yields
\[
  \frac1M\E[d_{\mathrm H}(\sigma,\widehat\sigma)]
  \le\frac{48\eps}{\alpha^2}=\frac14.
\]
This holds for every fixed $\sigma$, and hence also after
averaging over independent fair signs.
The two possible label distributions at each context are
$\alpha$ apart and have midpoint $x_i$, so
Lemma~\ref{lem:sign-recovery-samples} gives
\[
  n=\Omega_K\!\left(\frac{M}{\alpha^2}\right)
   =\Omega_K\!\left(\alpha^{-(K+1)}\right)
   =\Omega_K\!\left(\eps^{-(K+1)/2}\right).
\]
Appendix~\ref{app:proper-two-comparator-lower} gives the loss
construction and the full proof of the separation inequality.

%% file: sections/smoothing-appendix.tex
\section{\texorpdfstring{Deferred proofs from Section~\ref{sec:upper-bounds}}{Deferred proofs from Section 3}}\label{app:upper}

This appendix collects the proofs deferred from
Section~\ref{sec:upper-bounds}, in the order in which the results appear
there. Appendix~\ref{app:smoothing-weights} proves the smoothing bounds of
Section~\ref{sec:smoothing}. Appendix~\ref{app:covers} proves the
covering bounds of Section~\ref{sec:cover-constructions}.
Appendix~\ref{app:online-tools} proves the online-learning lemmas
of Sections~\ref{sec:decision-construction} and~\ref{sec:lipschitz-application}.
Appendix~\ref{app:population} proves the population guarantee of
Section~\ref{sec:population}.
Appendix~\ref{app:empirical-cover} proves the empirical-cover lemma of
Section~\ref{sec:fat-shattering}.
Appendix~\ref{app:glm-adaptation} proves the results on GLM losses in
Section~\ref{sec:glm-application}.

\subsection{Proof of the smoothing bounds}\label{app:smoothing-weights}

We prove Lemmas~\ref{lem:averaged-approximation},
\ref{lem:decision-smoothing} and~\ref{lem:hypothesis-smoothing}.

\begin{proof}[Proof of Lemma~\ref{lem:averaged-approximation}]
The range bound follows from
$\Delta\ell^{\rm pr}(p)\in[-2,2]^K$.
For $j\in\cY$, let
\[
  F_j:=\{z\in\Delta_K:z_j=0\},
\]
equipped with its uniform probability measure; when $K=2$,
these measures are point masses.

View the simplex in coordinates $p_1,\ldots,p_{K-1}$.
The Bayes risk is Lipschitz, and its derivative in coordinate $p_y$
agrees with $\Delta_y\ell^{\rm pr}(p)$ almost everywhere.
For $y\ge 1$, integrate this derivative over slices of
$(1-r)q+r\Delta_K$ parallel to $e_y-e_0$.
The fundamental theorem of calculus gives
\[
  \bigl(w_{\ell,r}(q)\bigr)_y
  =\frac{K-1}{r}
  \left(
    \E_{z\sim\operatorname{Unif}(F_0)}
      \bigl[\underline{L}_\ell((1-r)q+rz)\bigr]
    -
    \E_{z\sim\operatorname{Unif}(F_y)}
      \bigl[\underline{L}_\ell((1-r)q+rz)\bigr]
  \right).
\]
In these coordinates, the translated simplex $(1-r)q+r\Delta_K$ has
volume $r^{K-1}/(K-1)!$, and its projection along coordinate $p_y$ has
volume $r^{K-2}/(K-2)!$. The factor $(K-1)/r$ is the ratio of the second
volume to the first.

Replacing $\underline{L}_\ell$ by $\underline{L}_{\ell'}$ changes each
facet average by at most
$\|\underline{L}_\ell-\underline{L}_{\ell'}\|_\infty$.
This proves the approximation bound.

Since losses take values in $[-1,1]$, the Bayes risk is
$1$-Lipschitz in $\ell_1$: compare the expected losses of a fixed
optimal action under the two distributions, and then interchange them.
For $q,q'\in\Delta_K$, each facet average therefore changes by at most
$(1-r)\|q-q'\|_1$. Hence
\[
  \|w_{\ell,r}(q)-w_{\ell,r}(q')\|_\infty
  \le \frac{2(K-1)(1-r)}r\|q-q'\|_1
  \le \frac{2(K-1)}r\|q-q'\|_1.
\]
The coordinate $y=0$ is identically zero.
\end{proof}

\begin{proof}[Proof of Lemma~\ref{lem:decision-smoothing}]
Fix $\ell\in\cL$ and a draw of $(x,y)$ and $z$, and write $q=q(x)$ and
$p=(1-r)q+rz$. Applying~\eqref{eq:loss-residual} to the action
$\mathrm{BR}_\ell(p)$ and the modeled distribution $p$ gives
\[
  \ell(\mathrm{BR}_\ell(p),y)
  -\E_{\widetilde y\sim p}\bigl[\ell(\mathrm{BR}_\ell(p),\widetilde y)\bigr]
  =\langle\Delta\ell^{\rm pr}(p),e_y-q\rangle
   +\langle\Delta\ell^{\rm pr}(p),q-p\rangle.
\]
The coordinates of $q-p$ sum to zero, so the second inner product equals
$\langle\ell^{\rm pr}(p,\cdot),q-p\rangle$. The loss vector
$\ell^{\rm pr}(p,\cdot)$ lies in $[-1,1]^K$, so this term has absolute
value at most $\|q-p\|_1=r\|q-z\|_1\le2r$.

The draw $z$ is independent of $(x,y)$, and $q$ depends only on $x$.
Averaging the first inner product over $z$ therefore gives
$\langle w_{\ell,r}(q),e_y-q\rangle$, by~\eqref{eq:averaged-weight}.
Taking expectations over $(x,y)$ and $z$, applying the triangle
inequality, and taking the supremum over $\ell\in\cL$ proves the lemma.
\end{proof}

\begin{proof}[Proof of Lemma~\ref{lem:hypothesis-smoothing}]
Fix $\ell\in\cL$, $h\in\cH$ and a context $x$. The modeled expected
losses of the fixed action $h(x)$ under the two predictions differ by
\[
  \E_{\widetilde y\sim p(x)}\bigl[\ell(h(x),\widetilde y)\bigr]
  -\E_{\widetilde y\sim q(x)}\bigl[\ell(h(x),\widetilde y)\bigr]
  =\langle\ell(h(x),\cdot),p(x)-q(x)\rangle.
\]
Since $\ell(h(x),\cdot)\in[-1,1]^K$, this has absolute value at most
$\|p(x)-q(x)\|_1$. The real-world term $\E[\ell(h(x),y)]$ is the same for
both predictors. Taking expectations, applying the triangle inequality,
and taking the supremum over $\ell$ and $h$ proves the first bound. For
the prediction in~\eqref{eq:uniform-report},
$\|p(x)-q(x)\|_1=r\|q(x)-z\|_1\le2r$.
\end{proof}

%% file: sections/coverappendix.tex
\subsection{\texorpdfstring{Proofs of the covering bounds}{Proofs of the covering bounds}}\label{app:covers}

We prove the reduction of Lemma~\ref{lem:concave-cover} from the
simplex to the cube, and the second bound in Lemma~\ref{lem:weight-cover}.

\subsubsection{Simplex cover}\label{app:simplexconcavecover}
\begin{proof}[Proof of Lemma~\ref{lem:concave-cover}]
Write $\Sigma_d=\{x\in[0,1]^d:\sum_i x_i\le1\}$.
By rescaling, it suffices to consider functions bounded by $1$ in
absolute value and $1$-Lipschitz in $\ell_1$. For each such $f$, define
\[
  \widetilde f(x)
  :=\max_{y\in\Sigma_d}\{f(y)-\|x-y\|_1\},
  \qquad x\in[0,1]^d.
\]
Lipschitzness gives $\widetilde f=f$ on $\Sigma_d$. The extension is also
$1$-Lipschitz and bounded in absolute value by $d+1$. It is concave
because the expression being maximized is jointly concave in $(x,y)$
and $\Sigma_d$ is convex.

Apply the cube covering bound
\citep[Theorem~3.2]{guntuboyinasen2013covering}
to the negatives of these extensions. Negating the cover elements
and restricting them to $\Sigma_d$ gives the required cover.
\end{proof}

\subsubsection{The second covering bound}
\label{app:second-cover-proof}

\begin{proof}[Proof of the second bounds in Lemma~\ref{lem:weight-cover}]
Fix $0<r\le 1/2$ and $0<u\le 1$.
For each coordinate, we keep $O(1/u)$ possible slopes and describe where
they occur by recording the height of the line with each slope.
These heights are concave functions of one fewer variable, and it will
suffice to approximate them to accuracy of order $ru$.

Use the independent coordinates $p_1,\ldots,p_{K-1}$, with
$p_0=1-\sum_{i=1}^{K-1}p_i$. By Lemma~\ref{lem:bayes-risk-delta},
every Bayes risk $f$ is concave, bounded by $1$ in absolute value, and
$2$-Lipschitz in the $\ell_1$ norm on these coordinates. Its coordinate
derivatives lie in $[-2,2]$ almost everywhere and average to the
corresponding coordinates of the smoothed decision weight. Coordinate
$0$ of that weight is identically zero.

\paragraph{The heights are concave and Lipschitz.}
Fix a coordinate $j\ge 1$, write it as $t$, and write $v$ for the
remaining $K-2$ coordinates. The allowed interval on this slice is
$0\le t\le 1-\|v\|_1$. For $s\in[-2,2]$, define
\[
  H_s^f(v)
  :=\max_{0\le t\le 1-\|v\|_1}\{f(t,v)-st\}.
\]
The line $t\mapsto st+H_s^f(v)$ lies above the slice and touches it
somewhere, possibly at an endpoint. The value $H_s^f(v)$ records where
to place the line of slope $s$.

To see that $H_s^f$ is concave, take maximizing points on two slices.
Their convex combination is feasible on the intermediate slice.
Concavity of $f(t,v)-st$ then gives the concavity inequality for the
maximum heights. Also, $-1\le H_s^f\le3$.

For the Lipschitz bound, let $t$ maximize the expression on the slice
$v$ and put $t'=\min\{t,1-\|v'\|_1\}$. This is feasible on the slice
$v'$, and $|t-t'|\le\|v-v'\|_1$. Therefore
\[
\begin{aligned}
  H_s^f(v)-H_s^f(v')
  &\le f(t,v)-st-f(t',v')+st'\\
  &\le 2\|v-v'\|_1+(2+|s|)|t-t'|\\
  &\le 6\|v-v'\|_1.
\end{aligned}
\]
Interchanging $v$ and $v'$ proves the claimed uniform Lipschitz bound.
Thus the height functions satisfy the hypotheses of
Lemma~\ref{lem:concave-cover} in dimension $K-2$ when $K\ge3$.

\paragraph{Keeping finitely many slopes changes derivatives by at most $u/4$.}
Choose an equally spaced grid $S\subset[-2,2]$ containing both endpoints,
with spacing at most $u/4$ and $|S|=O(1/u)$. For the fixed coordinate,
form the lowest of the lines with these slopes,
\[
  f_S(t,v):=\min_{s\in S}\{st+H_s^f(v)\}.
\]
It is a minimum of finitely many lines in $t$ with slopes in $[-2,2]$,
whose heights are $6$-Lipschitz in $v$ by the bound just proved, so it
is Lipschitz. We claim that
\begin{equation}\label{eq:second-cover-slope-error}
  |\partial_t f_S(t,v)-\partial_t f(t,v)|\le u/4
  \qquad\text{almost everywhere}.
\end{equation}
At an interior differentiability point of the slice, observe that
\[
  st+H_s^f(v)
  =\max_{\tilde t}\{f(\tilde t,v)+s(t-\tilde t)\},
\]
where $\tilde t$ ranges over the same slice. As a function of $s$, this is
convex, being a maximum of affine functions. Its value is at least
$f(t,v)$, with equality exactly when $s=\partial_t f(t,v)$, the unique
slope of a line through $(t,f(t,v))$ lying above the slice. Its minimum
over $S$ must therefore occur at one of the two grid slopes bracketing
$\partial_t f(t,v)$, or at that slope itself if it is in $S$. Wherever
$f_S$ is also differentiable in $t$, its derivative is a minimizing grid
slope. This proves~\eqref{eq:second-cover-slope-error}.

\paragraph{Approximating the heights gives a cover of the averaged weights.}
Set
\[
  \kappa:=\frac{ru}{8(K-1)}.
\]
Fix a uniform $\kappa$-cover of the height functions, and record a cover
element for each coordinate and each slope in $S$. Group losses
according to all these choices. If losses $\ell,\ell'$ with Bayes risks
$f,g$ are in the same group, then, for every coordinate and slope,
\[
  \|H_s^f-H_s^g\|_\infty\le 2\kappa.
\]
For the chosen coordinate, taking the minimum of the corresponding
lines gives
\[
  \|f_S-g_S\|_\infty\le2\kappa.
\]

For any base prediction $q$, let $p=(1-r)q+rz$, with
$z\sim\operatorname{Unif}(\Delta_K)$. Integrating along coordinate
slices of this translated simplex gives
\begin{equation}\label{eq:second-cover-average-error}
  \left|\mathbb E_z\bigl[
     \partial_t f_S(p)-\partial_t g_S(p)
  \bigr]\right|
  \le \frac{2(K-1)}{r}\|f_S-g_S\|_\infty.
\end{equation}
Indeed, the integral of $\partial_t(f_S-g_S)$ on each slice is the
difference of its endpoint values, whose absolute value is at most
$2\|f_S-g_S\|_\infty$. In the independent coordinates, the simplex
has volume $r^{K-1}/(K-1)!$ and its projection onto the other coordinates
has volume $r^{K-2}/(K-2)!$. Their ratio gives $(K-1)/r$.
For $K=2$, this is just the endpoint calculation on an interval of
length $r$. This argument requires only Lipschitz continuity, not that
$f_S$ and $g_S$ be Bayes risks.

The reporting distribution is absolutely continuous for every $q$, so
we can also average the almost-everywhere derivative bound
\eqref{eq:second-cover-slope-error}. Combining the two bounds gives
\[
\begin{aligned}
  |(w_{\ell,r}(q))_j-(w_{\ell',r}(q))_j|
  &\le \frac{u}{4}
       +\frac{2(K-1)}r\|f_S-g_S\|_\infty
       +\frac{u}{4}\\
  &\le \frac u2+\frac{4(K-1)\kappa}{r}
   =u.
\end{aligned}
\]
This holds for every coordinate and every $q$. Choosing one original
loss from each nonempty group therefore gives a uniform $u$-cover by
genuine smoothed decision weights.

\paragraph{Counting the height approximations.}
For $K\ge3$, Lemma~\ref{lem:concave-cover} supplies a height cover of
size $N$ satisfying
\[
  \log(2N)=O_K\!\left(\kappa^{-(K-2)/2}\right).
\]
There are $(K-1)|S|=O_K(1/u)$ height functions to record for each loss.
The number of groups is at most $N^{(K-1)|S|}$, and hence
\[
  \log(2M(u))
  =O_K\!\left(\frac1u\,\kappa^{-(K-2)/2}\right)
  =O_K\!\left(\frac1u(ru)^{-(K-2)/2}\right).
\]
For $K=2$, there are no remaining coordinates, so each height is a
number in $[-1,3]$. A uniform $\kappa$-cover of this interval has
$O(1/\kappa)$ elements. The same argument therefore gives
\[
  \log(2M(u))
  =O\!\left(\frac1u\log\frac{2}{ru}\right).
\]
\end{proof}

%% file: sections/online-appendix.tex
\subsection{\texorpdfstring{Online learning tools}{Online learning tools}}\label{app:online-tools}

We prove Lemma~\ref{lem:finite-tests} on signed exponential weights,
and state and prove the high-probability guarantees for the decision
learner and the Lipschitz hypothesis learner used in the proof of
Theorem~\ref{thm:upper}.

\begin{proof}[Proof of Lemma~\ref{lem:finite-tests}]
Apply the exponential-weights potential bound to the
$2M$ signed payoffs $s\rho_t(b)\in[-2a,2a]$.
The regret is at most
\[
 \frac{\log(2M)}{\eta}+2\eta na^2
 =2\sqrt{2}\,a\sqrt{n\log(2M)}.
\]
Maximizing over the two signs gives the absolute value
on the left.
Each output $b_t$ is a convex combination of the
signed tests $s\,b$, so $\|b_t\|_\infty\le a$.

For the confidence bound, the differences
$\rho_t(b)-\bar{\rho}_t(b)$ have conditional mean zero and
absolute value at most $4a$. Since the weights are fixed
under the same conditioning and sum to one, the same is true of
\[
 \sum_{b\in\cB}\sum_{s\in\{-1,1\}}
 \lambda_t(b,s)s\bigl(\rho_t(b)-\bar{\rho}_t(b)\bigr).
\]
Thus Azuma--Hoeffding gives, for every $u>0$,
\[
 \Pr\!\left(
  \left|\sum_{t=1}^n
    \bigl(\rho_t(b)-\bar{\rho}_t(b)\bigr)\right|>u
 \right)
 \le 2\exp\!\left(-\frac{u^2}{32na^2}\right)
\]
for each fixed $b$, and
\[
 \Pr\!\left(
  \sum_{t=1}^n\sum_{b\in\cB}\sum_{s\in\{-1,1\}}
  \lambda_t(b,s)s\bigl(\rho_t(b)-\bar{\rho}_t(b)\bigr)>u
 \right)
 \le \exp\!\left(-\frac{u^2}{32na^2}\right).
\]
Set $u=4a\sqrt{2n\log((2M+1)/\delta)}$.
A union bound over the $M$ fixed tests and the learner has
failure probability at most
\[
 (2M+1)\exp\!\left(-\frac{u^2}{32na^2}\right)=\delta.
\]
On the complementary event, the deterministic regret bound gives
\begin{align*}
 \max_{b\in\cB}
 \left|\sum_{t=1}^n\bar{\rho}_t(b)\right|
 &\le
 \max_{b\in\cB}
 \left|\sum_{t=1}^n\rho_t(b)\right|+u\\
 &\le
 \sum_{t=1}^n\sum_{b\in\cB}\sum_{s\in\{-1,1\}}
 \lambda_t(b,s)s\rho_t(b)
 +2\sqrt{2}\,a\sqrt{n\log(2M)}+u\\
 &\le
 \sum_{t=1}^n\sum_{b\in\cB}\sum_{s\in\{-1,1\}}
 \lambda_t(b,s)s\bar{\rho}_t(b)
 +2\sqrt{2}\,a\sqrt{n\log(2M)}+2u.
\end{align*}
Since $\log((2M+1)/\delta)\le2\log(2M/\delta)$,
the last two terms are at most
$Ca\sqrt{n\log(2M/\delta)}$ for an absolute constant $C$.
\end{proof}

\begin{lemma}[Confidence bounds for the decision and Lipschitz learners]
\label{lem:finite-cover-confidence}
Fix $K\ge2$, $n\ge1$, $0<r\le1/2$, and $0<\delta<1$.
Let $(x_t,y_t)_{t=1}^n$ be independent draws from $\cD$.
On each round, choose the whole rule $q_t:\cX\to\Delta_K$
using preceding examples, the current tests, and randomness independent
of the examples, before observing $(x_t,y_t)$.
Each conclusion below holds with probability at least $1-\delta$.
Each expectation over $\cD$ holds the current prediction and test
functions fixed.

\begin{enumerate}
\item If $w_t$ is produced by Algorithm~\ref{alg:decision-learner}
with horizon $n$, width $r$, and updates $(q_t(x_t),y_t)$, then
\begin{equation}\label{eq:decision-population-confidence}
\begin{aligned}
 &\sup_{\ell\in\cL_{\mathrm{All}}}
 \left|\sum_{t=1}^n\mathbb{E}_{(x,y)\sim \cD}
  [\langle w_{\ell,r}(q_t(x)),e_y-q_t(x)\rangle]\right|\\
 &\quad\le
 \sum_{t=1}^n\mathbb{E}_{(x,y)\sim \cD}
  [\langle w_t(q_t(x)),e_y-q_t(x)\rangle]
 +C \Reg_{\mathrm{dec}}(n,r)
 +C\sqrt{n\log(2/\delta)}.
\end{aligned}
\end{equation}
\item Let $\cH$ be a fixed finite nonempty class of maps
$\cX\to\Delta_K$. If $g_t$ is produced by
Algorithm~\ref{alg:lipschitz-hypothesis} with horizon $n$, accuracy $r$,
and updates $(x_t,q_t(x_t),y_t)$, then
\begin{equation}\label{eq:lipschitz-population-confidence}
\begin{aligned}
 &\sup_{g\in\Delta\cL_{\mathrm{Lip}}\circ\cH}
 \left|\sum_{t=1}^n\mathbb{E}_{(x,y)\sim \cD}
  [\langle g(x),e_y-q_t(x)\rangle]\right|\\
 &\quad\le
 \sum_{t=1}^n\mathbb{E}_{(x,y)\sim \cD}
  [\langle g_t(x),e_y-q_t(x)\rangle]
 +C \Reg_{\Delta\cL_{\mathrm{Lip}}\circ\cH}(n)
 +C\sqrt{n\log(2/\delta)}.
\end{aligned}
\end{equation}
\end{enumerate}
Here $C$ is an absolute constant, $\Reg_{\mathrm{dec}}$ is defined
in~\eqref{eq:decision-regret}, and the hypothesis regret is the
bound in~\eqref{eq:lipschitz-hypothesis-regret}.
\end{lemma}

\begin{proof}
Condition on the preceding examples and the randomness used to choose
the current tests and $q_t$. This fixes the EW weights and the current
functions, while $(x_t,y_t)$ remains an independent draw from $\cD$.
For a decision test $b$, the conditional mean in
Lemma~\ref{lem:finite-tests} is therefore
\[
 \bar{\rho}_t(b)=\mathbb{E}_{(x,y)\sim \cD}
 \bigl[\langle b(q_t(x)),e_y-q_t(x)\rangle\bigr].
\]
For a hypothesis test $b$, replace $b(q_t(x))$ by $b(x)$.

For either learner, apply the confidence bound at level $j$
with failure probability $\delta/2^{j+1}$, whose sum over all
levels is at most $\delta$. Repeat the telescoping argument
in the learner's regret proof. The uniform approximation still
costs $2nu_J$, and the terms involving the cover sizes are the same
up to absolute constants. The additional term is
\[
 C\sqrt{n}\sum_{j=0}^J
 2^{-j}\sqrt{\log(1/\delta)+(j+1)\log2}.
\]
By Cauchy--Schwarz,
\begin{align*}
 &\left(\sum_{j=0}^J
 2^{-j}\sqrt{\log(1/\delta)+(j+1)\log2}\right)^2\\
 &\quad\le
 \left(\sum_{j=0}^J2^{-j}\right)
 \left(\sum_{j=0}^J2^{-j}
       \bigl[\log(1/\delta)+(j+1)\log2\bigr]\right)\\
 &\quad\le 2\bigl[2\log(1/\delta)+4\log2\bigr]
 =4\log(4/\delta).
\end{align*}
Since $\log(4/\delta)\le2\log(2/\delta)$, this adds at most
$C\sqrt{n\log(2/\delta)}$ to the corresponding regret bound.
This proves the asserted inequality for each learner.
\end{proof}

%% file: sections/population-appendix.tex
\subsection{\texorpdfstring{Proof of the population guarantee}{Proof of the population guarantee}}\label{app:population}

We prove Theorem~\ref{thm:general-population}, which converts the
learners' online regret bounds into a bound on the population OI errors of
the output predictor (Section~\ref{sec:population}).

\begin{proof}[Proof of Theorem~\ref{thm:general-population}]
The online regret guarantees already bound the average correlations on the training
examples. We now need to compare these with the population correlations, simultaneously
for all tests. We will show that the difference is also bounded by the learners' regrets
divided by \(n\), up to constant factors.

\paragraph{Comparing training and population correlations.}

With the training run fixed, each fixed test's population correlation is the expected
correlation on a fresh example. We therefore introduce independent examples kept out of
training and compare their correlations with the training correlations. We generate the
training and unused examples together in pairs, randomly choosing which example trains
the algorithm. This random choice will let us express the difference between unused and
training correlations using a fair sign, as in sequential symmetrization
\citep{rakhlin15sequential}.

For each round \(t\), we draw two examples \((x_t,y_t),(x'_t,y'_t)\sim \cD\) and a fair
sign \(\sigma_t\in\{-1,1\}\), with all examples and signs drawn independently. The
algorithm receives \((x_t,y_t)\) when \(\sigma_t=1\) and \((x'_t,y'_t)\) when
\(\sigma_t=-1\). The example not given to the algorithm is kept out of training and
provides the fresh comparison on that round.

The selected examples are independent draws from \(\cD\). The algorithm trains on the
selected examples, and \(q_t\) is its prediction rule after \(t-1\) examples.
We bound expected population omniregret by analyzing the performance of \(q_t\) on the
unused examples.

For each fixed loss \(\ell\), the population average is

\[
\frac{1}{n}\sum_{t=1}^n
\mathbb{E}_{(x,y)\sim \cD}\!\left[
\left\langle w_{\ell,r}(q_t(x)),e_y-q_t(x)\right\rangle
\right],
\]

where the saved rules are fixed in the fresh-example expectation. The training and
unused averages evaluate this correlation at the selected and unused member of each
pair, respectively.

\begin{align*}
&\mathbb{E}\!\left[
\sup_\ell
\left|\text{population average}-\text{training average}\right|
\right]\\
&\overset{(1)}{=}
\mathbb{E}\!\left[
\sup_\ell
\left|
\mathbb{E}\!\left[
\text{unused average}\mid\text{training run}
\right]
-\text{training average}
\right|
\right]\\
&\overset{(2)}{\le}
\mathbb{E}\!\left[
\sup_\ell
\left|\text{unused average}-\text{training average}\right|
\right]\\
&\overset{(3)}{=}
\frac{1}{n}\mathbb{E}\!\left[
\sup_\ell
\left|\sum_{t=1}^n\sigma_t
\bigl(\text{primed correlation}-\text{unprimed correlation}\bigr)
\right|
\right]\\
&\overset{(4)}{\le}
\frac{1}{n}\mathbb{E}\!\left[
\sup_\ell
\left|\sum_{t=1}^n\sigma_t
\langle w_{\ell,r}(q_t(x'_t)),e_{y'_t}-q_t(x'_t)\rangle\right|
\right]\\
&\qquad+
\frac{1}{n}\mathbb{E}\!\left[
\sup_\ell
\left|\sum_{t=1}^n\sigma_t
\langle w_{\ell,r}(q_t(x_t)),e_{y_t}-q_t(x_t)\rangle\right|
\right].
\end{align*}

The comparison also applies to hypothesis tests, with \(g(x_t)\) in place of
\(w_{\ell,r}(q_t(x_t))\) and the supremum over \(g\in\Delta\cL\circ\cH\).

For (1), conditional on the training run, including the original independent randomness
determining the saved rules,
the unused examples are independent draws from \(\cD\) and every saved rule is fixed.
For each fixed loss,

\begin{align*}
&\mathbb{E}\!\left[
\text{unused average}\mid\text{training run}
\right]\\
&\quad=
\frac{1}{n}\sum_{t=1}^n
\mathbb{E}_{(x,y)\sim \cD}\!\left[
\langle w_{\ell,r}(q_t(x)),e_y-q_t(x)\rangle
\right]
=\text{population average}.
\end{align*}

The training average is also fixed under this conditioning.

For (2), we keep the training run fixed and average over unused examples.
For each fixed loss, the absolute value of the expected difference is at most the
expectation of its absolute value. That absolute value is at most the supremum over all
losses. The resulting upper bound no longer depends on the fixed loss, so it also bounds
the supremum on the left. Averaging over the training run gives the corresponding bound
on the expected population--training difference.

For (3), the rule \(q_t\) is
determined by preceding training examples, before the current sign. Thus the sign
decides which correlation is subtracted from which without changing the current
prediction rule. For a fixed loss, $
\text{unused correlation}-\text{training correlation}
=
\sigma_t\bigl(
\text{primed correlation}-\text{unprimed correlation}
\bigr).$

Both correlations on the right use the same rule \(q_t\), evaluated at their respective
contexts. Earlier signs can change later training examples and prediction rules.

For (4), the cumulative difference is the primed sum minus the unprimed sum. Bounding the
absolute value of each sum therefore bounds the difference we need to control. Taking
a separate supremum for each term gives the upper bound.

It remains to bound
\[
\sup_{\ell\in\cL_{\mathrm{All}}}
\left|\sum_{t=1}^n \sigma_t
\left\langle w_{\ell,r}(q_t(x_t)),e_{y_t}-q_t(x_t)\right\rangle\right|.
\]
and correspondingly
\[
\sup_{g\in \Delta\cL \circ \cH}
\left|\sum_{t=1}^n \sigma_t
\left\langle g(x_t),e_{y_t}-q_t(x_t)\right\rangle\right|.
\]

For each fixed test, averaging over the fair signs makes its signed
sum have mean zero. But this does not bound the expected supremum
of the absolute signed sums: we cannot move the expectation through
those two operations. The online learner lets us avoid them.
Its regret guarantee compares the largest absolute correlation with
the accumulated correlation of its own tests, chosen before each sign.
The latter has mean zero. We carry this out directly with signed
feedback for the decision learner, and in expectation using synthetic
labels for the hypothesis learner.

\paragraph{Using the decision learner.}
We need to bound 
\[\mathbb{E}\!\left[
\sup_{\ell\in\cL_{\mathrm{All}}}
\left|\sum_{t=1}^n \sigma_t
\left\langle w_{\ell,r}(q_t(x_t)),e_{y_t}-q_t(x_t)\right\rangle\right|
\right] =\mathbb{E}\!\left[
\sup_{\ell\in\cL_{\mathrm{All}}}
\left|\sum_{t=1}^n 
\left\langle w_{\ell,r}(q_t(x_t)),\sigma_t(e_{y_t}-q_t(x_t))\right\rangle\right|
\right]
\]

Run an auxiliary copy of the decision learner with feedback
$\sigma_t(e_{y_t}-q_t(x_t))$ in place of the residual.
Lemma~\ref{thm:decision-learner} gives
\begin{align*}
 &\mathbb{E}\!\left[
  \sup_{\ell\in\cL_{\mathrm{All}}}
  \left|\sum_{t=1}^n\sigma_t
   \langle w_{\ell,r}(q_t(x_t)),e_{y_t}-q_t(x_t)\rangle\right|
 \right]\\
 &\quad\le
 \sum_{t=1}^n\mathbb{E}\!\left[
  \sigma_t
  \langle\widetilde{w}_t(q_t(x_t)),e_{y_t}-q_t(x_t)\rangle
 \right]+\Reg_{\mathrm{dec}}(n,r)
 =\Reg_{\mathrm{dec}}(n,r).
\end{align*}
For the last equality, condition on the preceding original and
auxiliary rounds, the current example pair, and any randomness
used to choose $q_t$ and $\widetilde{w}_t$. The current sign is
still fair and the inner product is fixed, so each expected
summand is zero.

A second auxiliary copy proposes \(\widetilde{w}'_t\), evaluates tests at \(q_t(x'_t)\),
and uses \(\sigma_t(e_{y'_t}-q_t(x'_t))\) in its updates. The corresponding regret
inequality applies to the primed sum. The same cancellation gives another
\(\Reg_{\mathrm{dec}}(n,r)\).

Applying the two
bounds to the shared comparison gives

\[
\mathbb{E}\!\left[
\sup_{\ell\in\cL_{\mathrm{All}}}
\left|\text{population average}-\text{training average}\right|
\right]
\le\frac{2\Reg_{\mathrm{dec}}(n,r)}{n}.
\]

\paragraph{Using the hypothesis learner in the same comparison.}

A general hypothesis learner need not accept signed residuals.
Instead, run an auxiliary copy on the contexts $x_t$ with
synthetic predictions and labels
\[
 \widetilde{p}_t=\frac{e_{y_t}+q_t(x_t)}{2},
 \qquad
 \widetilde{y}_t=
 \begin{cases}
 y_t,&\sigma_t=1,\\
 \text{a fresh draw from }q_t(x_t),&\sigma_t=-1.
 \end{cases}
\]
Its proposed tests $\widetilde{g}_t$ depend only on preceding
auxiliary rounds and its own independent randomness.

Fix the original example pairs, signs, and original learner's
randomness, and average only over the fresh synthetic draws.
These draws do not affect the original prediction rules, and
\[
 \mathbb{E}_{\widetilde{y}}\!\left[
   e_{\widetilde{y}_t}-\widetilde{p}_t
 \right]
 =\frac{\sigma_t}{2}\bigl(e_{y_t}-q_t(x_t)\bigr).
\]
Moving the synthetic-label expectation outside the absolute
value and the supremum can only increase the expression.
Then applying the auxiliary learner's expected-regret guarantee gives
\begin{equation}\label{eq:hypothesis-signed-correlation}
\begin{aligned}
 &\mathbb{E}\!\left[
  \sup_{g\in\Delta\cL\circ\cH}
  \left|\sum_{t=1}^n\sigma_t
   \langle g(x_t),e_{y_t}-q_t(x_t)\rangle\right|
 \right]\\
 &\quad\le
 2\mathbb{E}\!\left[
  \sup_{g\in\Delta\cL\circ\cH}
  \left|\sum_{t=1}^n
   \langle g(x_t),e_{\widetilde{y}_t}-\widetilde{p}_t\rangle
  \right|
 \right]\\
 &\quad\le
 2\sum_{t=1}^n\mathbb{E}\!\left[
   \langle\widetilde{g}_t(x_t),
               e_{\widetilde{y}_t}-\widetilde{p}_t\rangle
 \right]
 +2\Reg_{\Delta\cL\circ\cH}(n)\\
 &\quad=2\Reg_{\Delta\cL\circ\cH}(n).
\end{aligned}
\end{equation}
For the last equality, condition instead on the preceding
original and auxiliary rounds, the current example pair, and
the randomness used to choose $q_t$ and $\widetilde{g}_t$.
The current sign remains fair. Averaging it and the fresh
synthetic label gives
$\mathbb{E}[e_{\widetilde{y}_t}]=(e_{y_t}+q_t(x_t))/2
=\widetilde{p}_t$ under this conditioning, so the auxiliary
learner's expected payoff is zero.

The primed auxiliary copy uses the corresponding primed context, prediction,
and label and gives the same bound. Averaging over the example pairs and original
training randomness, adding the two bounds, and dividing by \(n\) gives

\[
\mathbb{E}\!\left[
\sup_{g\in\Delta\cL\circ\cH}
\left|\text{population average}-\text{training average}\right|
\right]
\le
\frac{4\Reg_{\Delta\cL\circ\cH}(n)}{n}.
\]

Here the averages are the hypothesis correlations for the same fixed \(g\).

\paragraph{Finishing the guarantee.}

For each test, its absolute population average is at most its absolute training average
plus the absolute difference between the two. 
Lemma~\ref{lem:combined-regret} bounds the expected sum of the two uniform
training-correlation suprema by

\[
\frac{\Reg_{\mathrm{dec}}(n,r)
+\Reg_{\Delta\cL\circ\cH}(n)}{n}.
\]

The decision smoothing lemma relates the averaged decision weights paired with the base
residual to decision OI of this randomized predictor, with an additional error at most
\(2r\). The hypothesis smoothing lemma adds at most \(2r\) to the hypothesis OI bound.
The OI reduction bounds expected omniprediction error by the sum of the two OI errors.
Adding the training bound, the two population--training bounds, and the two smoothing
errors gives

\[
\begin{aligned}
&\mathbb{E}\!\left[
\operatorname{DecOI}_{\cL_{\mathrm{All}}}(p)
+\operatorname{HypOI}_{\cL,\cH}(p)
\right]\\
&\quad\le
\frac{\Reg_{\mathrm{dec}}(n,r)
+\Reg_{\Delta\cL\circ\cH}(n)}{n}
+\frac{2\Reg_{\mathrm{dec}}(n,r)}{n}
+\frac{4\Reg_{\Delta\cL\circ\cH}(n)}{n}
+2r+2r\\
&\quad=
\frac{3\Reg_{\mathrm{dec}}(n,r)
+5\Reg_{\Delta\cL\circ\cH}(n)}{n}+4r\\
&\quad\le
C_K\frac{\Reg_{\mathrm{dec}}(n,r)
+\Reg_{\Delta\cL\circ\cH}(n)}{n}+4r.
\end{aligned}
\]
\end{proof}

%% file: sections/fat-appendix.tex
\subsection{\texorpdfstring{Proof of the empirical-cover lemma}{Proof of the empirical-cover lemma}}\label{app:empirical-cover}

Both parts combine two standard results. For $\cF\subseteq[0,1]^\cX$, a probability measure $\nu$, and $t>0$, let $N(\cF,t,L_p(\nu))$ be the $L_p(\nu)$ covering number of $\cF$ at scale $t$. Requiring the centers to lie in $\cF$ at most halves the scale, and $L_2(\nu)$-covers are $L_1(\nu)$-covers.
\begin{enumerate}
\item[(E)] \citet[Theorem~1]{mendelson2003entropy}: there are absolute constants $c_0,C_0>0$ such that $\log N(\cF,t,L_2(\nu))\le C_0\operatorname{fat}_{c_0t}(\cF)\log(2/t)$ for every $\nu$ and $0<t<1$. (Their shattering dimension uses a gap of $t$ rather than a margin, which only changes $c_0$.)
\item[(U)] \citet[Theorem~17.7]{anthony1999neural}, applied with dummy labels and the identity loss $L(t,0)=t$, whose bound and Lipschitz constant are both $1$: for permissible $\cG\subseteq[0,1]^\cX$ and $m$ i.i.d.\ draws from $\mu$,
$\Pr[\sup_{g\in\cG}|\E_\mu g-\E_Sg|\ge\alpha]\le4\sup_\nu N(\cG,\alpha/8,L_1(\nu))\,e^{-\alpha^2m/32}$, where $\nu$ ranges over uniform distributions on $2m$ points.
\end{enumerate}
The fat-shattering dimension is nonincreasing in the scale. Write $\gamma:=\eps/16$ and $\alpha:=\gamma/K$.

\begin{proof}[Proof of Lemma~\ref{lem:empirical-cover}]
We take $c:=c_0/512$; the constant $C$ absorbs the numerical factors below, using $2K/\eps\ge4$ to compare logarithms.

\emph{Part~1.} Fix $j$ and let $\cG_j:=\{|f-f'|:f,f'\in\cH_j\}\subseteq[0,1]^\cX$. Since $\bigl||f-f'|-|b-b'|\bigr|\le|f-b|+|f'-b'|$, pairs from an $\alpha/16$-cover of $\cH_j$ with centers in $\cH_j$ form an $\alpha/8$-cover of $\cG_j$. By~(E),
$\log N(\cG_j,\alpha/8,L_1(\nu))\le2C_0\operatorname{fat}_{c_0\alpha/32}(\cH)\log(64/\alpha)$ for every $\nu$, and $c_0\alpha/32=c\eps/K$.
By~(U) with $\mu=\cD_\cX$, the event $\sup_{g\in\cG_j}|\E_{\cD_\cX}g-\E_Sg|\ge\alpha$ has probability at most $\delta/K$ under the condition on $m$ in the lemma.
On the complement of these $K$ events, summing over coordinates gives $|d_\cD(h,h')-d_S(h,h')|<K\alpha=\eps/16$ for all $h,h'\in\cH$.

\emph{Part~2.} For each $j$, fix a $\gamma/(2K)$-cover $B_j$ of $\cH_j$ in $L_1$ of the uniform distribution on $S$, of minimal size. Map each $h$ to a tuple $(b_j)_j\in\prod_jB_j$ with $b_j$ within $\gamma/(2K)$ of $h_j$. Two hypotheses with the same tuple are within $\gamma$ in $d_S$, so the map is injective on the $\gamma$-separated set $\widehat\cH$, and by~(E) with $t=\gamma/(2K)$,
$\log(2|\widehat\cH|)\le1+KC_0\operatorname{fat}_{c_0\eps/(32K)}(\cH)\log(64K/\eps)\le1+CK\operatorname{fat}_{c\eps/K}(\cH)\log(2K/\eps)$.
The same bound applies to every $\gamma$-separated subset of $\cH$, so a greedy construction stops and a maximal one exists.
\end{proof}

%% file: sections/glm-appendix.tex
\subsection{Applying the GLM hypothesis learners}\label{app:glm-adaptation}

We prove the statements in Section~\ref{sec:glm-application}
using the learners of \citet[Lemmas~41 and~42]{hutianyang2026}.\footnote{All references to their numbering are to the final COLT version.}

\subsubsection{Normalization and the hypothesis tests}

For every $a\in\R^K$, the gradient condition gives
\[
 \omega(a)-\omega(0)
 =\int_0^1\langle\nabla\omega(ta),a\rangle\,dt,
 \qquad
 |\langle\nabla\omega(ta),a\rangle|\le\|a\|_\infty.
\]
Consequently, $|\omega(a)-\omega(0)|\le\|a\|_\infty$, and
for $a\in[-1,1]^K$,
\[
 |\ell(a,y)|
 \le\frac{|\omega(a)-\omega(0)|+|a_y|}{2}\le1.
\]
Subtracting $\omega(0)$ and dividing by two preserve the minimizers
of expected loss over this cube. The loss is continuous and the cube
is compact, so these minimizers exist.
For $\omega(a)=\log\sum_{j=0}^{K-1}e^{a_j}$, the gradient has
coordinates $e^{a_i}/\sum_j e^{a_j}$, which form a probability
vector. The loss is therefore
\[
 \ell(a,y)
 =\frac{\log\sum_{j=0}^{K-1}e^{a_j}-a_y-\log K}{2},
\]
the stated normalization of multiclass logistic loss on the cube.

Subtracting the loss at label zero removes the potential,
\[
 \Delta_i\ell(Wx)=\ell(Wx,i)-\ell(Wx,0)
 =\frac{(Wx)_0-(Wx)_i}{2}.
\]
Since the coordinates of $e_y-q$ sum to zero,
\[
\begin{aligned}
 \langle\Delta\ell(Wx),e_y-q\rangle
 &=\frac{(Wx)_0}{2}\sum_{i=0}^{K-1}(e_y-q)_i
   -\frac{1}{2}\langle Wx,e_y-q\rangle\\
 &=\frac{1}{2}\langle Wx,q-e_y\rangle.
\end{aligned}
\]
This proves~\eqref{eq:glm-correlation}, including the sign of
the input to the matrix learner and the factor $1/2$.

\subsubsection{Matching the borrowed learners}

The feature normalization in \citet[equation~(36)]{hutianyang2026}
is $\|x\|_2\le1$, as here. Their matrix class in equation~(49)
also agrees with ours, since
\[
 \|W\|_{2\to\infty}=\max_i\|W_i\|_2.
\]
Their label $y$ is a one-hot vector, whereas ours is a label index.
The remaining notation matches as follows.
\begin{center}
\begin{tabular}{ll}
 \toprule
 \textbf{Hu--Tian--Yang} & \textbf{This paper}\\
 \midrule
 $k,\ T$ & $K,\ n$\\
 $C,\ C_t$ & $W,\ W_t$\\
 $y$ & $e_y$\\
 $v_t$ & $q_t-e_{y_t}$ in the online setting\\
 $v_t(x,y)$ & $q_t(x)-e_y$ in the population setting\\
 $v_t\otimes x_t$ & $(q_t-e_{y_t})x_t^\top$ in the online setting\\
 \bottomrule
\end{tabular}
\end{center}
Their equation~(6) removes the common potential from the loss
vector, leaving $-Wx$. Our discrete derivative subtracts the loss
at label zero and includes the normalization by two.
Equation~\eqref{eq:glm-correlation} relates these conventions.
We take all best responses over $[-1,1]^K$ throughout.

For either learner, $W_t$ depends only on preceding updates and
has rows of Euclidean norm at most one. Thus $|(W_tx)_i|\le1$
for every $x\in\cX$, and the tests in~\eqref{eq:glm-selected-test}
have coordinates in $[-1,1]$.
For any prediction $q\in\Delta_K$ and label $y$,
\[
 \|q-e_y\|_2^2=\|q\|_2^2+1-2q_y\le2.
\]
Hence the vector supplied to the matrix learner has Euclidean
norm at most $\sqrt{2}$, within its required bound of $2$.
Its update matrix satisfies
\[
 \|(q-e_y)x^\top\|_{\mathrm{F}}
 =\|q-e_y\|_2\|x\|_2\le\sqrt{2},
\]
where this matrix norm is the square root of the sum of its
squared entries.

\subsubsection{Proof of Lemma~\ref{lem:glm-hypothesis-learners}}

\paragraph{The online guarantee.}
With the inputs $x_t$ and $q_t-e_{y_t}$,
\citet[Lemma~41]{hutianyang2026} gives
\begin{equation}\label{eq:glm-source-online}
 \sup_{W:\,\|W_i\|_2\le1\ \text{for every }i}
 \sum_{t=1}^{n}
 \langle q_t-e_{y_t},(W-W_t)x_t\rangle
 \le2\sqrt{Kn}.
\end{equation}
This bound holds for every sequence of inputs. In particular,
the current prediction may depend on the current matrix $W_t$.

Both $W$ and $-W$ are allowed and give opposite cumulative
correlations. Therefore, by~\eqref{eq:glm-correlation},
\[
\begin{aligned}
 &\sup_{g\in\Delta\cL_{\mathrm{GLM}}\circ\cH_{\mathrm{lin}}}
 \left|\sum_{t=1}^{n}
   \langle g(x_t),e_{y_t}-q_t\rangle\right|\\
 &\quad=\frac{1}{2}
 \sup_{W:\,\|W_i\|_2\le1\ \text{for every }i}
 \left|\sum_{t=1}^{n}
   \langle Wx_t,q_t-e_{y_t}\rangle\right|\\
 &\quad=\frac{1}{2}
 \sup_{W:\,\|W_i\|_2\le1\ \text{for every }i}
 \sum_{t=1}^{n}\langle Wx_t,q_t-e_{y_t}\rangle.
\end{aligned}
\]
The selected tests satisfy
\[
 \sum_{t=1}^{n}\langle g_t(x_t),e_{y_t}-q_t\rangle
 =\frac{1}{2}\sum_{t=1}^{n}
   \langle W_tx_t,q_t-e_{y_t}\rangle.
\]
Subtracting this expression from the preceding supremum and
using~\eqref{eq:glm-source-online} proves
\eqref{eq:glm-online-regret}. Taking expectations also gives
the regret guarantee in Definition~\ref{def:hypothesis-learner}.

\paragraph{The population guarantee.}
Use the statistical learner of
\citet[Lemma~42]{hutianyang2026} with failure probability $\delta$.
Condition on the preceding examples and all randomness used to
choose the current tests and prediction rule. This fixes the
current matrix and the whole rule $q_t$, while $(x_t,y_t)$
remains an independent draw from $\cD$. In the omniprediction
algorithm, this conditioning includes the history of both
learners and the current decision test $w_t$.
The update has conditional mean
\[
\begin{aligned}
 &\E_{(x_t,y_t)\sim\cD}\!\left[
  (q_t(x_t)-e_{y_t})x_t^\top
  \,\middle|\,
  \text{preceding rounds and current choices}
 \right]\\
 &\qquad=\E_{(x,y)\sim\cD}
  [(q_t(x)-e_y)x^\top].
\end{aligned}
\]
Together with the norm bound above, this verifies the
conditional-mean assumption of their Lemma~15, used to prove
Lemma~42. The latter lemma gives, with probability at least $1-\delta$,
\[
 \sup_{W:\,\|W_i\|_2\le1\ \text{for every }i}
 \sum_{t=1}^{n}\E_{(x,y)\sim\cD}
  [\langle q_t(x)-e_y,(W-W_t)x\rangle]
 \le C\sqrt{Kn\log(2/\delta)}.
\]
Applying~\eqref{eq:glm-correlation} inside each expectation
divides both cumulative correlations by two. The matrices
$W$ and $-W$ again give opposite population correlations,
so the same calculation as in the online case proves
\eqref{eq:glm-population-confidence}.

\subsubsection{Combining the learners and proving the corollary}

For the expected guarantee, use the online learner in
Lemma~\ref{lem:glm-hypothesis-learners}.
Theorem~\ref{thm:general-population} gives
\[
 \E[\OmniReg_{\cL_{\mathrm{GLM}},\cH_{\mathrm{lin}}}(p)]
 \le C_K\frac{\Reg_{\mathrm{dec}}(n,r)+\sqrt{Kn}}{n}+4r.
\]
The hypothesis learner has regret $O(\sqrt{Kn})$, so the hypothesis requirement in
Theorem~\ref{thm:general-accuracy} is satisfied once
$n\ge C_K\varepsilon^{-2}$. Since
$\max\{K-1,(K+2)/2\}\ge2$, this requirement is dominated
by the expected sample bound in
Corollary~\ref{cor:glm-omniprediction}.

For confidence, run the prediction procedure of
Algorithm~\ref{alg:omnipredictor} with the statistical learner.
Apply~\eqref{eq:glm-population-confidence} and the decision
bound~\eqref{eq:decision-population-confidence}, each with
failure probability $\delta/2$. Both hold with probability
at least $1-\delta$. Their chosen-test terms have nonpositive
sum, because the prediction rule gives, for every $x,y$,
\[
 \langle w_t(q_t(x)),e_y-q_t(x)\rangle
 +\langle g_t(x),e_y-q_t(x)\rangle\le0.
\]
Adding the two population bounds and dividing by $n$ therefore gives
\[
\begin{aligned}
 &\sup_{\ell\in\cL_{\mathrm{All}}}
  \left|\frac{1}{n}\sum_{t=1}^{n}\E_{(x,y)\sim\cD}
   [\langle w_{\ell,r}(q_t(x)),e_y-q_t(x)\rangle]\right|\\
 &\quad+\sup_{g\in\Delta\cL_{\mathrm{GLM}}\circ\cH_{\mathrm{lin}}}
  \left|\frac{1}{n}\sum_{t=1}^{n}\E_{(x,y)\sim\cD}
   [\langle g(x),e_y-q_t(x)\rangle]\right|\\
 &\qquad\le C\frac{\Reg_{\mathrm{dec}}(n,r)}{n}
   +C\sqrt{\frac{K\log(4/\delta)}{n}}.
\end{aligned}
\]
The two suprema are the averaged decision and hypothesis
correlations when the base predictor chooses uniformly from
$q_1,\ldots,q_n$. Lemmas~\ref{lem:decision-smoothing}
and~\ref{lem:hypothesis-smoothing} each add at most $2r$
for the final randomized prediction.
Theorem~\ref{thm:omni-reduction} then proves
\eqref{eq:glm-confidence-omni}.

To obtain the confidence sample bound, take $r$ to be a
sufficiently small $K$-dependent multiple of $\varepsilon$.
Using~\eqref{eq:decision-regret}, the bound
\[
 n\ge C_K\!\left(
  \varepsilon^{-\max\{K-1,(K+2)/2\}}\log^2(2/\varepsilon)
  +\frac{\log(2/\delta)}{\varepsilon^2}
 \right)
\]
makes $C \Reg_{\mathrm{dec}}(n,r)/n+4r$ at most
$\varepsilon/2$ and the remaining square-root term in
\eqref{eq:glm-confidence-omni} at most $\varepsilon/2$.
This proves the confidence claim in
Corollary~\ref{cor:glm-omniprediction}.

%% file: sections/04blowerappendix.tex
\section{\texorpdfstring{Deferred proofs from Section~\ref{sec:lower-bounds}}{Deferred proofs from Section 4}}\label{app:lower}

This appendix proves Lemma~\ref{lem:sign-recovery-samples}, which
converts recovery of the hidden signs into a sample lower bound for every
construction in Section~\ref{sec:lower-bounds}, and proves the properties of the
losses used for the $(1/\eps)^{(K+2)/2}$ lower bound
(Lemma~\ref{lem:ridge-losses}).

\subsection{Proof of the sign decoding lemma}
\label{subsec:sign-information}

We prove the bounds on samples needed to recover the hidden signs. The noisy case uses the following form of the binary rate--distortion bound \citep{coverthomas2006}. We include the elementary proof for completeness.

\begin{lemma}
\label{lem:hamming-sign-information}
Let \(\sigma\) be uniform on \(\{0,1\}^M\), and let \(\widehat{\sigma}\in\{0,1\}^M\) satisfy
\[
\E[d_{\mathrm{H}}(\widehat{\sigma},\sigma)]\le\delta M,
\qquad 0\le\delta<\tfrac{1}{2}.
\]
Then
\[
I(\sigma;\widehat{\sigma})
\ge M\bigl(\log2-h_2(\delta)\bigr),
\]
where \(d_{\mathrm{H}}\) counts sign disagreements, and \(h_2(t)=-t\log t-(1-t)\log(1-t)\), with natural logarithms and \(0\log0=0\). If a decoder produces \(\widehat{\sigma}\) from the training sample \(s\) using fresh randomness independent of the joint pair \((\sigma,s)\), the same lower bound holds for \(I(\sigma;s)\).

\end{lemma}

\begin{proof}
For each sign, the decoded sign and its mistake indicator determine the true sign. Therefore
\[
\begin{aligned}
H(\sigma\mid\widehat{\sigma})
&\le\sum_{i=1}^M
h_2\!\left(\Pr[\widehat{\sigma}_i\ne\sigma_i]\right)\\
&\le M h_2\!\left(
\frac{\E[d_{\mathrm{H}}(\widehat{\sigma},\sigma)]}{M}
\right)
\le Mh_2(\delta).
\end{aligned}
\]
The second inequality is Jensen's inequality for the concave
function $h_2$. The third holds because the average error probability
$\E[d_{\mathrm{H}}(\widehat{\sigma},\sigma)]/M$ is at most
$\delta<1/2$ and $h_2$ is increasing on $[0,1/2]$.
Subtracting from \(H(\sigma)=M\log2\) proves the first claim. The sample claim follows from
\[
I(\sigma;\widehat{\sigma})\le I(\sigma;s).
\]

\end{proof}

\begin{proof}[Proof of Lemma~\ref{lem:sign-recovery-samples}]
The sample contains at most $n$ distinct contexts. Conditional on the
sample, each hidden choice at an unobserved context is still a fair bit.
A decoder using independent randomness therefore makes an error with
probability $1/2$ at each such context, so
\[
\E[d_{\mathrm{H}}(\widehat{\sigma},\sigma)]
\ge\frac{M-n}{2}.
\]
The assumed error bound $\delta M$ implies $n\ge(1-2\delta)M$.

For the noisy bound, write $p_i^0$ and $p_i^1$ for the two possible
conditional label distributions at $x_i$, and let
$q_i=(p_i^0+p_i^1)/2$. Their distance is at most $\eta$, so
$\|p_i^b-q_i\|_2\le\eta/2$ for $b\in\{0,1\}$.
The inequality $\log t\le t-1$ gives
\[
\begin{aligned}
D_{\mathrm{KL}}(p_i^b\Vert q_i)
&\le\sum_{y=0}^{K-1}\frac{(p_{i,y}^b-q_{i,y})^2}{q_{i,y}}\\
&\le2K\|p_i^b-q_i\|_2^2
\le\frac{K\eta^2}{2}.
\end{aligned}
\]
The context contains no information about $\sigma$, so
\[
\begin{aligned}
I(\sigma;x,y)
&=\sum_{i=1}^M\Pr[x=x_i]\,
  \frac{D_{\mathrm{KL}}(p_i^0\Vert q_i)
       +D_{\mathrm{KL}}(p_i^1\Vert q_i)}{2}\\
&\le\frac{K\eta^2}{2}.
\end{aligned}
\]

The examples in $s$ are independent conditional on $\sigma$, so
\[
\begin{aligned}
I(\sigma;s)
&=H(s)-H(s\mid\sigma)\\
&\le nH(x,y)-nH(x,y\mid\sigma)=nI(\sigma;x,y)\\
&\le\frac{nK\eta^2}{2}.
\end{aligned}
\]
The decoder uses only the sample and independent randomness.
Lemma~\ref{lem:hamming-sign-information} therefore gives
\begin{equation}
M\bigl(\log2-h_2(\delta)\bigr)
\le I(\sigma;s)
\le\frac{nK\eta^2}{2}.
\label{eq:reconstruction-master-inequality}
\end{equation}
Rearranging proves $n=\Omega_{K,\delta}(M/\eta^2)$.
\end{proof}

\paragraph{Proof of Theorem~\ref{thm:lipschitz-omni-lower-bound} $1/\eps^{K-1}$ lower bound}
The following lemma exhibits the required family in $\cL_{\mathrm{Lip}}$.
We state it in terms of a parameter $\beta$, which we later set to $16\eps$.
\begin{lemma}[Hard family of Lipschitz losses]
\label{lem:lipschitz-loss-construction}
Fix $0<\beta\le2/3$, and let $x_1,\ldots,x_M,z_-,z_+\in\Delta_K$ be pairwise $4\beta$-separated in Euclidean distance.
Then there exists a family $\{\ell_\sigma\}_{\sigma\in\{0,1\}^M}\subseteq\cL_{\mathrm{Lip}}$ with the following properties.
\begin{enumerate}
\item[(1)] For every $\sigma$ and $i\in[M]$, the action $x_i$ is a global minimizer of $\ell_\sigma(\cdot,\sigma_i)$, and
\[
\ell_\sigma(x_i,\sigma_i)=\frac{1}{2}-\frac{\beta}{4}.
\]
\item[(2)] For every $\sigma$, $p\in\Delta_K$, and $y\in\cY$,
\[
\ell_\sigma^{\mathrm{pr}}(p,y)
=\frac{1}{2}-\frac{\beta}{4}+\beta\bigl(p_0-\mathbf1_{\{y=0\}}\bigr)^2.
\]
In particular, the properization is independent of $\sigma$.
\end{enumerate}
\end{lemma}

\begin{proof}
Set
\[
  \tau(y)
  :=
  \begin{cases}
    -1,&y=0,\\
    1,&y\ne0.
  \end{cases}
\]
For each $\sigma$, we will construct a map $f_\sigma:\Delta_K\to[-\beta,\beta]$.
Given this map, define
\begin{equation}
  \ell_\sigma(a,y)
  :=
  \frac{1}{2}+\frac{f_\sigma(a)^2}{4\beta}
  -\frac{f_\sigma(a)\tau(y)}{2}.
  \label{eq:lipschitz-loss-definition}
\end{equation}
Completing the square gives
\begin{equation}
  \ell_\sigma(a,y)
  =
  \frac{1}{2}-\frac{\beta}{4}
  +\frac{(f_\sigma(a)-\beta\tau(y))^2}{4\beta}.
  \label{eq:lipschitz-completed-square}
\end{equation}
Thus, for each outcome $y$, the displayed expression is minimized precisely when $f_\sigma(a)=\beta\tau(y)$, and its minimum value is $1/2-\beta/4$.

We therefore prescribe
\[
  f_\sigma(x_i)=\beta\tau(\sigma_i)
  \quad (i\in[M]).
\]
Since $h_{\mathrm{id}}(x_i)=x_i$, these values make the identity hypothesis attain the minimum $1/2-\beta/4$ at every context.

It remains to construct $f_\sigma$ with these prescribed values and whose range is exactly $[-\beta,\beta]$.
The auxiliary points force the two endpoint values: set
\[
  f_\sigma(z_-)=-\beta,
  \qquad
  f_\sigma(z_+)=\beta.
\]
All prescribed values differ by at most $2\beta$, whereas the corresponding points are pairwise $4\beta$-separated.
Thus this partial function is $1/2$-Lipschitz.
The McShane extension theorem, followed by clipping to $[-\beta,\beta]$, gives a $1/2$-Lipschitz function $f_\sigma:\Delta_K\to[-\beta,\beta]$ without changing the prescribed values.
Because $f_\sigma$ is continuous and $\Delta_K$ is connected, $f_\sigma(\Delta_K)$ is an interval.
It is contained in $[-\beta,\beta]$ and contains both endpoints, so
\begin{equation}
  f_\sigma(\Delta_K)=[-\beta,\beta].
  \label{eq:lipschitz-full-range}
\end{equation}
This proves property~(1).

We now prove property~(2).
Fix a prediction $p$.
Since $f_\sigma(\Delta_K)=[-\beta,\beta]$, minimizing expected loss over actions is equivalent to minimizing
\[
\frac{1}{2}+\frac{t^2}{4\beta}-\frac{t(1-2p_0)}{2},
\qquad t\in[-\beta,\beta].
\]
This strictly convex quadratic is uniquely minimized at $t=\beta(1-2p_0)$.
Every best response therefore satisfies $f_\sigma(\mathrm{BR}_{\ell_\sigma}(p))=\beta(1-2p_0)$.
Substituting into \eqref{eq:lipschitz-completed-square} gives
\[
\begin{aligned}
\ell_\sigma^{\mathrm{pr}}(p,y)
&=\frac{1}{2}-\frac{\beta}{4}
 +\frac{\bigl(\beta(1-2p_0)-\beta\tau(y)\bigr)^2}{4\beta}\\
&=\frac{1}{2}-\frac{\beta}{4}
 +\beta\bigl(p_0-\mathbf1_{\{y=0\}}\bigr)^2.
\end{aligned}
\]
This proves property~(2).

It remains to verify that $\ell_\sigma\in\cL_{\mathrm{Lip}}$.
For fixed $y$, regard \eqref{eq:lipschitz-loss-definition} as a function of $t=f_\sigma(a)$.
Its derivative is
\[
  \frac{t}{2\beta}-\frac{\tau(y)}{2},
\]
whose absolute value is at most $1$ on $[-\beta,\beta]$.
Since $f_\sigma$ is $1/2$-Lipschitz, $\ell_\sigma(\cdot,y)$ is $1/2$-Lipschitz.
Moreover, both $f_\sigma(a)$ and $\beta\tau(y)$ lie in $[-\beta,\beta]$, so \eqref{eq:lipschitz-completed-square} gives
\[
  \ell_\sigma(a,y)
  \in
  \left[\frac{1}{2}-\frac{\beta}{4},\frac{1}{2}+\frac{3\beta}{4}\right]
  \subseteq[-1,1],
\]
where the last inclusion uses $\beta\le2/3$.
Thus $\ell_\sigma\in\cL_{\mathrm{Lip}}$.
\end{proof}

\paragraph{Completing the proof.}
\begin{proof}
Set $\beta=16\eps$.
For sufficiently small $\eps$, we have $\beta\le1/16$.
By Lemma~\ref{lem:simplex-grids}, take a grid $\cX=\{x_1,\ldots,x_M\}$ whose distinct points are at least $4\beta$ apart, with $M=\Theta_K(\beta^{-(K-1)})$ and every coordinate at least $1/(2K)$.
Set $z_-=e_0$ and $z_+=e_1$.
For $x\in\cX$ and $j\in\{0,1\}$,
\[
\|x-e_j\|_2\ge1-x_j\ge\frac{K-1}{2K}\ge\frac{1}{4}\ge4\beta.
\]
The two vertices are distance $\sqrt{2}$ apart, so all $M+2$ points are pairwise $4\beta$-separated.
Apply Lemma~\ref{lem:lipschitz-loss-construction} to obtain the family $\{\ell_\sigma\}_{\sigma\in\{0,1\}^M}$.

For each fixed assignment $\sigma\in\{0,1\}^M$, define $\cD_\sigma$ by sampling contexts uniformly and setting $y=\sigma_i$ at $x=x_i$.
Run the learner on $n$ independent examples, and evaluate its output $p$ once at every context, using fresh prediction randomness if needed.
Define
\[
\widehat{\sigma}_i=
\begin{cases}
0,&p_0(x_i)\ge1/2,\\
1,&p_0(x_i)<1/2.
\end{cases}
\]
The true probability of label $0$ is either $1$, when $\sigma_i=0$, or $0$, when $\sigma_i=1$.
The decoder rounds $p_0(x_i)$ to the nearer of these two values and returns the corresponding hidden label.
By property~(2) of Lemma~\ref{lem:lipschitz-loss-construction},
\[
\ell_\sigma^{\mathrm{pr}}(p(x_i),\sigma_i)
-\ell_\sigma(x_i,\sigma_i)
=\beta\bigl(p_0(x_i)-\mathbf1_{\{\sigma_i=0\}}\bigr)^2
\ge\frac{\beta}{4}\mathbf1_{\{\widehat{\sigma}_i\ne\sigma_i\}}.
\]
Average first over the fresh prediction draws and then over the training run.
For every fixed assignment $\sigma$, uniformity of the context distribution gives
\[
\frac{\beta}{4M}\E[d_{\mathrm{H}}(\widehat{\sigma},\sigma)]
\le
\E\!\left[
\OmniReg_{\cL_{\mathrm{Lip}},\{h_{\mathrm{id}}\};\cD_\sigma}(p)
\right]
\le\varepsilon.
\]
Thus $\beta=16\varepsilon$ gives expected Hamming error at most $M/4$.

Averaging over independent fair labels and applying the first bound in Lemma~\ref{lem:sign-recovery-samples} with $\delta=1/4$ yields
\[
n\ge\frac{M}{2}
=\Omega_K\!\left(\varepsilon^{-(K-1)}\right).
\]
\end{proof}

\subsection{\texorpdfstring{Proof of the ridge-loss lemma}{Proof of the ridge-loss lemma}}
\label{app:lipschitz-ridge-proof}

\begin{proof}[Proof of Lemma~\ref{lem:ridge-losses}]
We use the notation of Section~\ref{subsec:lipschitz-ridge}. Item~(i)
holds by definition. The remaining items follow from three claims.
These losses satisfy the following properties.
\begin{enumerate}

\item[(1)]\label{claim:ridge-finite-gap}
Under $p^*(x)$, every action in $A\setminus\{x\}$ has expected loss at least $\beta$ greater than that of $x$.
For any prediction $p$, if label $1$ is more likely than label $0$ under $p^*(x)$ but $p_1\le p_0$, or label $0$ is more likely than label $1$ under $p^*(x)$ but $p_0\le p_1$, then $a(x)$ has expected loss under $p$ at least $\beta$ smaller than that of $x$.

\item[(2)]
For each $a\notin A$, some $a'\in A$ satisfies
$\ell_\sigma(a,y)>\ell_\sigma(a',y)$ for every label $y$.

\item[(3)]
The scaled loss satisfies
\[
\frac{\ell_\sigma}{150K}\in\cL_{\mathrm{Lip}}.
\]

\end{enumerate}

\paragraph{Proof of Claim 1.}

Fix a context $x$. We first compare all actions in $A$ under the
true distribution $p^*(x)$. For every $x'\in\cX$,
\[
\begin{aligned}
\E_{y\sim p^*(x)}
\bigl[\ell_\sigma(x',y)-\ell_\sigma(x,y)\bigr]
&=\frac12\|x'-x\|_2^2
  -\langle x'-x,p^*(x)-x\rangle\\
&=\frac12\|x'-x\|_2^2.
\end{aligned}
\]
The inner product vanishes because $x'-x$ changes coordinates
$0$ and $1$ equally, whereas $p^*(x)-x$ changes them by opposite
amounts. Since $p_1^*(x)-p_0^*(x)=2\sigma(x)\beta$, the added
action at $x'$ satisfies
\[
\E_{y\sim p^*(x)}
\bigl[\ell_\sigma(a(x'),y)-\ell_\sigma(x,y)\bigr]
=
\frac12\|x'-x\|_2^2
+\bigl(2\sigma(x')\sigma(x)-1\bigr)\beta.
\]

The action $a(x)$ has true excess loss $\beta$.
For $x'\ne x$, the grid spacing gives
$\frac12\|x'-x\|_2^2\ge32\beta$, so the true excess losses of
$x'$ and $a(x')$ are at least $32\beta$ and $29\beta$,
respectively. Thus $x$ minimizes true expected loss on $A$,
and every other action in $A$ has true excess loss at least $\beta$.

For any prediction $p$ with $\sigma(x)(p_1-p_0)\le0$,
\[
\E_{y\sim p}
\bigl[\ell_\sigma(a(x),y)-\ell_\sigma(x,y)\bigr]
=
\sigma(x)(p_1-p_0)-\beta
\le-\beta.
\]
Hence $x$ cannot minimize expected loss under $p$ on $A$.
Any minimizer under $p$ in $A$ therefore has expected loss under $p^*(x)$ at least $\beta$ greater than that of $x$.

\paragraph{Proof of Claims 2 and 3.}

For each label $y$, half the squared loss is $2$-Lipschitz on
the simplex. If $\sigma(x)=\sigma(x')$, then
\[
\begin{aligned}
|\ell_\sigma(a(x),y)-\ell_\sigma(a(x'),y)|
&=|\ell_\sigma(x,y)-\ell_\sigma(x',y)|\\
&\le2\|x-x'\|_2
=2\|a(x)-a(x')\|_2.
\end{aligned}
\]

Every action $a\in A$ satisfies
\[
a_1-a_0\in\left\{0,\frac{1}{2K},-\frac{1}{2K}\right\}.
\]
Actions with different values of $a_1-a_0$ are at least $1/(4K)$ apart,
and their losses differ by at most $6$. Thus
$\ell_\sigma(\cdot,y)$ is $24K$-Lipschitz on $A$.

For $a\in A$, this bound gives
\[
\min_{a'\in A}
\bigl\{\ell_\sigma(a',y)+72K\|a-a'\|_2\bigr\}
=\ell_\sigma(a,y),
\]
with the minimum attained at $a'=a$. Hence, on the whole
simplex, $\ell_\sigma(\cdot,y)$ is a minimum of
$72K$-Lipschitz functions and is itself $72K$-Lipschitz.

For $a\notin A$, choose $a_\star\in A$ nearest to $a$.
For every $a'\in A$, the Lipschitz bound and the triangle
inequality give
\[
\begin{aligned}
\ell_\sigma(a',y)+72K\|a-a'\|_2
&\ge
\ell_\sigma(a_\star,y)-24K\|a'-a_\star\|_2
+72K\|a-a'\|_2\\
&\ge
\ell_\sigma(a_\star,y)+48K\|a-a'\|_2
-24K\|a-a_\star\|_2\\
&\ge
\ell_\sigma(a_\star,y)+24K\|a-a_\star\|_2.
\end{aligned}
\]
Taking the minimum over $a'$ yields
\[
\ell_\sigma(a,y)
\ge
\ell_\sigma(a_\star,y)+24K\|a-a_\star\|_2
>
\ell_\sigma(a_\star,y).
\]
Thus every best response belongs to $A$. Since $x$ minimizes
true expected loss on $A$, it also minimizes true expected loss
over the full simplex.

The losses on $A$ lie in $[-3,3]$, and any two points in the
simplex are at distance at most $2$. Therefore
\[
-3\le\ell_\sigma(a,y)\le3+144K\le150K.
\]
Dividing by $150K$ puts the loss values in $[-1,1]$ and makes
the Lipschitz constant at most $72/150<1$. Thus
$\ell_\sigma/(150K)\in\cL_{\mathrm{Lip}}$.

Claims 1 and 2 give items~(ii) and~(iii): every best response lies in
$A$, the action $x$ minimizes true expected loss on $A$, and when
$\sigma(x)(p_1-p_0)\le0$ every minimizer under $p$ in $A$ is at least
$\beta$ worse than $x$ under $p^*(x)$. Claim~3 is item~(iv).
\end{proof}

%% file: sections/06-lowercappendix.tex
\subsection{Lower bound for Lipschitz proper losses}
\label{app:proper-two-comparator-lower}

Section~\ref{subsec:technical-lower-bounds} sketches a lower bound
for proper losses by evaluating the Brier loss at a reference
prediction nearest to the report. The resulting losses are
discontinuous. We extend this construction to $1$-Lipschitz proper
losses, proving Theorem~\ref{thm:proper-two-comparator-lower}.
The extension assigns weights to the references and adds a
quadratic penalty on the distance between their weighted mean
and the report.

We prove the stronger statement in which the learner returns a
decision rule $a_\ell$ for each loss $\ell$, with all these rules
learned from the same sample. The rules may be randomized.
A learned omnipredictor $p$ induces such rules through
$a_\ell(x)=\mathrm{BR}_\ell(p(x))$.

\subsubsection{Hard distributions and the required loss values}

Let $\alpha>0$ be sufficiently small, depending only on $K$.
We will eventually choose $\alpha^2$ to be a constant multiple
of $\eps$.
Take $\cX_{\mathrm{prop}}=\{x_1,\ldots,x_M\}$ to be the grid
in the full simplex from Lemma~\ref{lem:simplex-grids} with
spacing $8\alpha$.
Then $M=\Theta_K(\alpha^{-(K-1)})$, distinct points are at least
$8\alpha$ apart, and every coordinate is at least $1/(2K)$.
Each $x_i$ is also a probability vector, which we use as the
midpoint of the two possible label distributions at that context.
Define the two hypotheses by
\begin{equation}
\label{eq:proper-benchmark-predictions}
  h_+(x_i)=x_i+\frac{\alpha}{2\sqrt2}(e_1-e_0),
  \qquad
  h_-(x_i)=x_i-\frac{\alpha}{2\sqrt2}(e_1-e_0),
\end{equation}
and write $\cH_{\mathrm{prop}}=\{h_+,h_-\}$.
The coordinate lower bound ensures that both predictions belong
to $\Delta_K$ for sufficiently small $\alpha$.
Their midpoint is $x_i$, their distance from each other is
$\alpha$, and each is at distance $\alpha/2$ from $x_i$.
The $8\alpha$ separation between contexts will let us prescribe
the loss values at the two hypotheses' reports separately
for each context.

For each assignment $\sigma\in\{-1,+1\}^M$, define
$\cD_\sigma$ by sampling contexts uniformly and using the true
conditional label distribution
\[
  p^*(x_i)=
  \begin{cases}
    h_+(x_i),&\sigma_i=+1,\\
    h_-(x_i),&\sigma_i=-1.
  \end{cases}
\]
The contexts and the hypotheses are the same for every assignment;
only the choice of the true label distribution at each context
changes.

When the signs are independent and uniform, recovering at least
three quarters of them on average requires
$\Omega_K(M/\alpha^2)$ samples by
Lemma~\ref{lem:sign-recovery-samples}.
We will show that expected regret at most $\eps$ forces this
accuracy when $\alpha^2$ is a sufficiently large constant
multiple of $\eps$.

Each regret compares the learner with a single hypothesis over
the whole context space. We therefore need losses for which one
fixed hypothesis is optimal at every context, so that conditional
excess losses cannot cancel.
For each $J\subseteq[M]$, we construct a loss $\ell_J$ that gives
$h_+(x_i)$ and $h_-(x_i)$ their respective scaled Brier losses
when $i\in J$, and gives both the same loss when $i\notin J$.
For two assignments, choose $J$ to consist of the indices where
the first selects $h_+$ and the second selects $h_-$.
Then $h_+$ will be optimal everywhere under the first assignment,
and $h_-$ under the second.
A second loss handles the contexts with the opposite choices.
The following lemma states the required properties.
We give its construction and proof after completing the sample lower bound.
Write $B(a,y)=\tfrac12\|a-e_y\|_2^2$ for the Brier loss.

\begin{lemma}[Losses for the hidden-sign construction]
\label{lem:proper-selective-losses}
For every $J\subseteq[M]$, there is a loss $\ell_J$, depending
only on the contexts, the two hypotheses, and $J$, with the
following properties.
\begin{enumerate}
\item[(1)] \emph{Properness and boundedness.}
The loss $\ell_J$ is proper and takes values in $[0,1]$.

\item[(2)] \emph{Lipschitz continuity.}
For every label $y$ and reports $a,a'\in\Delta_K$,
$|\ell_J(a,y)-\ell_J(a',y)|\le\|a-a'\|_2$.

\item[(3)] \emph{Loss values at $x_i$, $h_+(x_i)$, and $h_-(x_i)$.}
For every $i\in[M]$ and label $y$,
$\ell_J(x_i,y)=B(x_i,y)/3$.
If $i\in J$, then
\[
  \ell_J(h_+(x_i),y)=\frac13B(h_+(x_i),y),
  \qquad
  \ell_J(h_-(x_i),y)=\frac13B(h_-(x_i),y).
\]
If $i\notin J$, then
\[
  \ell_J(h_+(x_i),y)
  =\ell_J(h_-(x_i),y)
  =\frac13B(x_i,y).
\]
\end{enumerate}
\end{lemma}

The value at $x_i$ will let us use properness under the average
of the two possible true distributions to lower-bound the
learner's combined loss under those distributions.

\subsubsection{Recovering the hidden signs from small regret}

Fix the learner's returned collection of decision rules.
For each candidate assignment $\tau\in\{-1,+1\}^M$, evaluate
these same rules under $\cD_\tau$.
Define their regret against $\cH_{\mathrm{prop}}$ for the loss
$\ell_J$ by
\[
  \Reg_J(\tau):=
  \E_{(x,y)\sim\cD_\tau}[\ell_J(a_{\ell_J}(x),y)]
  -\min_{h\in\cH_{\mathrm{prop}}}
    \E_{(x,y)\sim\cD_\tau}[\ell_J(h(x),y)],
\]
where the first expectation includes the randomness of the
decision rule $a_{\ell_J}$. We hold the learned rules fixed
while varying $\tau$.
Take the largest regret over the constructed losses and choose
the assignment for which it is smallest:
\[
  \Reg(\tau):=\max_{J\subseteq[M]}\Reg_J(\tau),
  \qquad
  \widehat\sigma\in
  \argmin_{\tau\in\{-1,+1\}^M}\Reg(\tau),
\]
using a fixed rule for ties.
This choice of $\widehat\sigma$ uses only the learned rules and
the known candidate distributions.
Because the true assignment $\sigma$ is one of the candidates,
$\Reg(\widehat\sigma)\le\Reg(\sigma)$.
Thus small regret under the true assignment also gives small
regret under the assignment chosen by the decoder.

The next lemma shows why this forces the decoder to recover
most signs: the sum of the regrets under two assignments is
at least $\alpha^2/24$ times the fraction of signs on which
they disagree.
Applied to $\sigma$ and $\widehat\sigma$, it will give
\begin{equation}
\label{eq:proper-decoder-error}
  \frac{\alpha^2}{24M}
  d_{\mathrm H}(\sigma,\widehat\sigma)
  \le\Reg(\sigma)+\Reg(\widehat\sigma)
  \le2\Reg(\sigma).
\end{equation}
Thus $\E_{\mathrm{train}}[\Reg(\sigma)]\le\eps$ will imply
an expected fraction of incorrectly recovered signs at most
$48\eps/\alpha^2$. With $\alpha^2=192\eps$, this fraction
is at most $1/4$.

\begin{lemma}[Separating hidden assignments]
\label{lem:proper-assignment-separation}
For every fixed collection of possibly randomized decision rules
and every two assignments $\sigma,\tau\in\{-1,+1\}^M$,
\begin{equation}
\label{eq:proper-lip-compatibility}
  \Reg(\sigma)+\Reg(\tau)
  \ge\frac{\alpha^2}{24M}\,
       d_{\mathrm H}(\sigma,\tau).
\end{equation}
\end{lemma}

\begin{proof}
We use a separate loss for each direction of disagreement:
\[
  J_+=\{i:\sigma_i=+1,\ \tau_i=-1\},
  \qquad
  J_-=\{i:\sigma_i=-1,\ \tau_i=+1\}.
\]
Consider first the loss $\ell_{J_+}$.
At a context $x_i$ with $i\in J_+$, the true label distribution
is $h_+(x_i)$ under $\cD_\sigma$ and $h_-(x_i)$ under
$\cD_\tau$. Properness makes $h_+(x_i)$ optimal in the first
case and $h_-(x_i)$ optimal in the second.
If $i\notin J_+$, property (3) of
Lemma~\ref{lem:proper-selective-losses} gives the two reports
the same loss for every label.
Under either assignment, one report is the true distribution,
so it is optimal by properness. The equality makes the other
report optimal as well.
Consequently, $h_+$ is optimal at every context under
$\cD_\sigma$ for the loss $\ell_{J_+}$, and $h_-$ is optimal
at every context under $\cD_\tau$ for that same loss.

For $\ell_{J_-}$, the true distribution at each context
indexed by $J_-$ is instead $h_-(x_i)$ under $\cD_\sigma$
and $h_+(x_i)$ under $\cD_\tau$.
At every context $x_i$ with $i\notin J_-$, both reports are again optimal
because their losses are equal.
Thus $h_-$ is optimal at every context under $\cD_\sigma$
for $\ell_{J_-}$, and $h_+$ is optimal at every context under
$\cD_\tau$ for that loss.
For each loss and assignment, we have identified a fixed hypothesis
attaining the minimum in the regret definition. Since it is optimal
at every context, the regret is the uniform average of nonnegative
conditional excess losses against that hypothesis.

We next lower-bound the sum of the conditional excess losses at
a context where the two assignments disagree.
Let $J$ be either $J_+$ or $J_-$ and fix $i\in J$.
For any fixed action $a$, the identity
$h_+(x_i)+h_-(x_i)=2x_i$ gives
\[
  \E_{y\sim h_+(x_i)}[\ell_J(a,y)]
   +\E_{y\sim h_-(x_i)}[\ell_J(a,y)]
   =2\E_{y\sim x_i}[\ell_J(a,y)]
   \ge2\E_{y\sim x_i}[\ell_J(x_i,y)].
\]
The inequality uses properness with true label distribution
$p^*=x_i$.
At each of the reports $x_i$, $h_+(x_i)$, and $h_-(x_i)$,
property (3) identifies $\ell_J$ with one third of the Brier loss.
Using $\E_{y\sim p^*}[B(p^*,y)]=(1-\|p^*\|_2^2)/2$ and
subtracting the expected loss of the truthful report under each
of the two possible distributions, we obtain
\[
\begin{aligned}
  &\E_{y\sim h_+(x_i)}
    [\ell_J(a,y)-\ell_J(h_+(x_i),y)]
  +\E_{y\sim h_-(x_i)}
    [\ell_J(a,y)-\ell_J(h_-(x_i),y)]\\
  &\ge\frac16\left(
    \|h_+(x_i)\|_2^2+\|h_-(x_i)\|_2^2-2\|x_i\|_2^2
    \right)\\
  &=\frac16\left(
    \|h_+(x_i)-x_i\|_2^2+\|h_-(x_i)-x_i\|_2^2
    \right)
   =\frac{\alpha^2}{12}.
\end{aligned}
\]
The first equality uses $h_+(x_i)+h_-(x_i)=2x_i$.
The last uses that both reports are at distance $\alpha/2$
from $x_i$.

For each fixed loss $\ell_J$, its returned rule
$a_{\ell_J}(x_i)$ is evaluated under both assignments.
Even if that rule is randomized, its distribution over actions
at $x_i$ is the same in the two evaluations.
We can therefore average the displayed inequality over that
action distribution.
The rule for $\ell_{J_+}$ and the rule for $\ell_{J_-}$ may
be different; the argument applies to each rule separately.

Every index where $\sigma$ and $\tau$ disagree belongs to
exactly one of $J_+$ and $J_-$.
For the corresponding loss, the sum of the two conditional
excess losses is at least $\alpha^2/12$.
At all other contexts, conditional excess losses are
nonnegative because the fixed comparator for that loss and
assignment is optimal there.
Summing over $i\in J_+$ for $\ell_{J_+}$ and over $i\in J_-$
for $\ell_{J_-}$, and averaging over the uniform context
distribution, gives
\[
\begin{aligned}
  \frac{\alpha^2}{12M}\,d_{\mathrm H}(\sigma,\tau)
  &\le\Reg_{J_+}(\sigma)+\Reg_{J_+}(\tau)
    +\Reg_{J_-}(\sigma)+\Reg_{J_-}(\tau)\\
  &\le2\Reg(\sigma)+2\Reg(\tau).
\end{aligned}
\]
There are two regrets under $\sigma$, each at most $\Reg(\sigma)$,
and two under $\tau$, each at most $\Reg(\tau)$.
Dividing by two proves the lemma.
\end{proof}

\begin{proof}[Proof of Theorem~\ref{thm:proper-two-comparator-lower}]
Use the contexts, hypotheses, and losses above with
$\alpha^2=192\eps$, taking $\eps$ sufficiently small that
the grid and the two hypotheses are well defined.
By properties (1) and (2) of Lemma~\ref{lem:proper-selective-losses},
all these losses belong to
$\cL_{\mathrm{Lip}}\cap\cL_{\mathrm{prop}}$.
Since $\Reg(\sigma)$ maximizes only over this family, the learner's
guarantee gives $\E_{\mathrm{train}}[\Reg(\sigma)]\le\eps$
for every fixed assignment $\sigma$.
Taking expectations in~\eqref{eq:proper-decoder-error} therefore gives
\[
  \E[d_{\mathrm H}(\sigma,\widehat\sigma)]
  \le\frac{48M\eps}{\alpha^2}=\frac M4.
\]

Now draw the signs independently and uniformly from $\{-1,+1\}$.
The same Hamming bound holds after averaging over these signs.
The decoder is a function of the training sample and independent
training randomness.
At each context, the two possible conditional label distributions
$h_+(x_i)$ and $h_-(x_i)$ are distance $\alpha$ apart, and
their midpoint $x_i$ has every coordinate at least $1/(2K)$.
Lemma~\ref{lem:sign-recovery-samples} therefore gives
\[
  n=\Omega_K\!\left(\frac{M}{\alpha^2}\right)
   =\Omega_K\!\left(\alpha^{-(K+1)}\right)
   =\Omega_K\!\left(\eps^{-(K+1)/2}\right).
\]
\end{proof}

\subsubsection{Constructing the loss family}
\label{app:proper-lipschitz-losses}

\begin{proof}[Proof of Lemma~\ref{lem:proper-selective-losses}]
Fix $J\subseteq[M]$. Include every $x_i$ as a reference prediction,
and also include $h_+(x_i)$ and $h_-(x_i)$ whenever $i\in J$:
\[
  A_J=\{x_1,\ldots,x_M\}
    \cup\{h_+(x_i),h_-(x_i):i\in J\}.
\]
In place of choosing a single nearest reference, we allow each
$b\in A_J$ to receive a nonnegative weight $\lambda(b)$, with
$\sum_{b\in A_J}\lambda(b)=1$.
These weights specify how much each reference contributes to
the loss.
We combine the weighted average of the reference Brier losses
with the Brier loss at their weighted mean.
The Brier loss at the weighted mean supplies the squared-distance
bound used below to prove Lipschitz continuity.

For each report $a$, choose weights $\lambda_a$ minimizing
\begin{equation}
\label{eq:proper-mixture-objective}
  \sum_{b\in A_J}\lambda(b)\|b-a\|_2^2
  +\left\|\sum_{b\in A_J}\lambda(b)b-a\right\|_2^2.
\end{equation}
The first term is a weighted average of squared distances from
the individual references to $a$; the second is the squared
distance from their weighted mean to $a$.
A minimizer exists by continuity on the compact simplex of weights.
Write $m_a=\sum_{b\in A_J}\lambda_a(b)b$ and define
\begin{equation}
\label{eq:proper-regularized-loss}
  \ell_J(a,y)=\frac16\left(
    \sum_{b\in A_J}\lambda_a(b)B(b,y)+B(m_a,y)
  \right).
\end{equation}

\paragraph{Property (1): properness and boundedness.}
Fix a true distribution $p^*\in\Delta_K$.
For any weights $\lambda$ with mean
$m=\sum_{b\in A_J}\lambda(b)b$, the Brier identity
$\E_{y\sim p^*}[B(b,y)]
=\tfrac12\|b-p^*\|_2^2+\tfrac12(1-\|p^*\|_2^2)$ gives
\[
\begin{aligned}
  &\frac16\E_{y\sim p^*}\left[
    \sum_{b\in A_J}\lambda(b)B(b,y)+B(m,y)
  \right]\\
  &\qquad=\frac1{12}\left(
    \sum_{b\in A_J}\lambda(b)\|b-p^*\|_2^2+\|m-p^*\|_2^2
  \right)+\frac16(1-\|p^*\|_2^2).
\end{aligned}
\]
The part depending on the weights is precisely
\eqref{eq:proper-mixture-objective} with $a=p^*$, scaled by $1/12$.
Thus $\lambda_{p^*}$ minimizes this expected value over
all choices of weights.
In particular, reporting $p^*$ has expected loss no greater
than reporting any $a$, which selects the weights $\lambda_a$.
This proves properness.
Both Brier terms in~\eqref{eq:proper-regularized-loss} take
values in $[0,1]$, so $\ell_J(a,y)\in[0,1/3]\subseteq[0,1]$.

\paragraph{Property (2): Lipschitz continuity.}
Fix two reports $a,a'$.
For $0<t<1$, the weights
$(1-t)\lambda_a(b)+t\lambda_{a'}(b)$ are nonnegative, sum to one,
and have mean $(1-t)m_a+tm_{a'}$.
Substituting these weights into the right-hand side
of~\eqref{eq:proper-regularized-loss} and expanding the Brier
term at their mean gives
\[
  (1-t)\ell_J(a,y)+t\ell_J(a',y)
  -\frac{t(1-t)}{12}\|m_a-m_{a'}\|_2^2.
\]
When the true distribution is $a$, the weights $\lambda_a$
minimize the expected value over all weights, as just shown.
Thus $\E_{y\sim a}[\ell_J(a,y)]$ cannot exceed the expectation
of the displayed expression.
Subtract this expected loss from both sides, divide by $t$,
and let $t$ decrease to zero. We obtain
\[
  \E_{y\sim a}[\ell_J(a',y)-\ell_J(a,y)]
  \ge\frac1{12}\|m_a-m_{a'}\|_2^2.
\]
To combine this inequality with the one obtained by interchanging
$a$ and $a'$, expand the loss as
\[
  \ell_J(a,y)=\frac1{12}\left(
    \sum_{b\in A_J}\lambda_a(b)\|b\|_2^2+\|m_a\|_2^2+2
  \right)-\frac13(m_a)_y.
\]
Only the last term depends on $y$.
When we add the two inequalities, the other terms cancel, giving
\[
\begin{aligned}
  \frac16\|m_a-m_{a'}\|_2^2
  &\le\E_{y\sim a}[\ell_J(a',y)-\ell_J(a,y)]
    +\E_{y\sim a'}[\ell_J(a,y)-\ell_J(a',y)]\\
  &=\frac13\langle a-a',m_a-m_{a'}\rangle.
\end{aligned}
\]
Cauchy--Schwarz therefore gives
$\|m_a-m_{a'}\|_2\le2\|a-a'\|_2$.

We now bound the loss difference for a fixed label $y$.
The same expansion gives
\[
\begin{aligned}
  \ell_J(a,y)-\ell_J(a',y)
  &=
  \E_{y'\sim a}[\ell_J(a,y')-\ell_J(a',y')]\\
  &\qquad+\frac13\langle a-e_y,m_a-m_{a'}\rangle.
\end{aligned}
\]
The expected difference is nonpositive by properness under
the true distribution $a$.
Since $\|a-e_y\|_2\le\sqrt2$, this bounds the loss difference
above by $(\sqrt2/3)\|m_a-m_{a'}\|_2$.
Interchanging $a$ and $a'$ bounds its negative by the same quantity.
Consequently,
\[
  |\ell_J(a,y)-\ell_J(a',y)|
  \le\frac{\sqrt2}{3}\|m_a-m_{a'}\|_2
  \le\frac{2\sqrt2}{3}\|a-a'\|_2
  \le\|a-a'\|_2.
\]

\paragraph{Property (3): loss values at $x_i$, $h_+(x_i)$, and $h_-(x_i)$.}
For any report $a\in A_J$, putting all weight at $a$ makes
\eqref{eq:proper-mixture-objective} zero.
Both terms are nonnegative, so every minimizing choice must satisfy
$\sum_{b\in A_J}\lambda_a(b)\|b-a\|_2^2=0$.
Hence all its weight is at $a$, and
\eqref{eq:proper-regularized-loss} gives $\ell_J(a,y)=B(a,y)/3$.
This proves the required value at every $x_i$, and at both
$h_+(x_i)$ and $h_-(x_i)$ when $i\in J$.

Fix $i\notin J$ and let $a$ be either $h_+(x_i)$ or $h_-(x_i)$.
We show that every minimizing choice puts all its weight at $x_i$.
Putting all weight there gives the value
$2\|x_i-a\|_2^2=\alpha^2/2$
in~\eqref{eq:proper-mixture-objective}.
For any weights $\lambda$ with mean $m$, the difference from
this value is
\[
\begin{aligned}
  &\sum_{b\in A_J}\lambda(b)\|b-a\|_2^2
    +\|m-a\|_2^2-2\|x_i-a\|_2^2\\
  &\quad=
  \sum_{b\in A_J}\lambda(b)\left(
    \|b-x_i\|_2^2-4\langle a-x_i,b-x_i\rangle
  \right)+\|m-x_i\|_2^2.
\end{aligned}
\]
Every other reference $b\ne x_i$ is either $x_j$, $h_+(x_j)$,
or $h_-(x_j)$ for some $j\ne i$, and is therefore within
distance $\alpha/2$ of $x_j$.
Thus $\|b-x_i\|_2\ge8\alpha-\alpha/2=15\alpha/2$.
Since $\|a-x_i\|_2=\alpha/2$, Cauchy--Schwarz gives
\[
  \|b-x_i\|_2^2-4\langle a-x_i,b-x_i\rangle
  \ge\|b-x_i\|_2(\|b-x_i\|_2-2\alpha)>0.
\]
The expression in parentheses in the sum is zero at $b=x_i$,
and the remaining squared norm is nonnegative.
Thus any positive weight outside $x_i$ strictly increases
\eqref{eq:proper-mixture-objective}.
Every minimizing choice therefore puts all its weight at $x_i$.
Equation~\eqref{eq:proper-regularized-loss} gives
$\ell_J(h_+(x_i),y)=\ell_J(h_-(x_i),y)=B(x_i,y)/3$,
as required.
\end{proof}

%% file: sections/09AI.tex
\section{Acknowledgments and AI Usage}

The project documented in this manuscript was conceived through conversations amongst the three authors, as well as Robert Kleinberg.
We are grateful for Bobby's initial ideas and contributions to the directions studied.

The research process involved AI usage at various levels. The authors verified the correctness and originality of all content, including references.
\begin{itemize}
    \item The algorithmic framework and chaining arguments in
    Section~\ref{sec:upper-bounds} were developed primarily by the
    authors. GPT~6 suggested the symmetrization argument used to
    prove Theorem~\ref{thm:general-population}, presented in
    Section~\ref{sec:population} and Appendix~\ref{app:population}.
    The second covering bound in Lemma~\ref{lem:weight-cover},
    which yields the sharp sample-complexity exponents for
    $K=3,4$, was also suggested in an interaction with GPT.

    \item AI played a larger role in developing and completing
    the lower-bound proofs. The authors provided GPT~5.6 and
    GPT~6 Astra with proof sketches for the
    $\Omega_K(\eps^{-(K-1)})$ Lipschitz-loss lower bound in
    Theorem~\ref{thm:lipschitz-omni-lower-bound} and the lower
    bound for Lipschitz proper losses in
    Theorem~\ref{thm:proper-two-comparator-lower}.
    The models supplied the remaining proof details, which the
    authors verified and revised for exposition.

    The sharp Lipschitz-loss lower bound for $K=3$, obtained
    from Proposition~\ref{prop:ridge-lower-bound}, was developed
    entirely through an interaction with GPT~5.6.
    For proper calibration together with identity multiaccuracy,
    the authors had an alternative construction giving a weaker
    lower bound. GPT~5.6 suggested how to strengthen that
    construction by a factor of $1/\sqrt{\eps}$, yielding the
    bound in Theorem~\ref{thm:iid-lower-draft}.
    The unlearnability result for bounded proper losses
    (Theorem~\ref{thm:proper-unlearnability}) was also suggested
    by GPT, through a modification of an earlier construction
    giving a lower bound exponential in $K$.

    \item Throughout the project, AI models assisted with
    literature searches, proofreading, and comparisons with
    prior work, particularly the results on omniprediction
    for GLM losses of \citet{hutianyang2026}.

    \item The authors used GPT~5 and GPT~6 to help edit
    paragraphs, draft proofs from sketches, and suggest
    alternative formulations. These interactions typically
    involved several rounds of revision, with the authors
    supplying their own edits and feedback before settling
    on the final text.

    \item GPT~6 Astra and Sol were used to convert handwritten
    figure sketches into TikZ. The authors supplied the
    sketches for all figures.
\end{itemize}